\documentclass[10pt,twocolumn,letterpaper]{article}

\usepackage[pagenumbers]{cvpr}

\usepackage{chapterbib}

\definecolor{cvprblue}{rgb}{0.21,0.49,0.74}
\usepackage[breaklinks,colorlinks,allcolors=cvprblue]{hyperref}
\hypersetup{
    pdftitle={PACR: Physics-Aware Constraint Regularization for Bridging the Planning-to-Execution Gap in End-to-End Autonomous Driving},
    pdfauthor={Zhuding Liang, Tianyi Yan, Xingtai Gui, Jikai Wang, Jiahao Gong, Feiyang Tan, Cheng-zhong Xu, Jianbing Shen}
}

\usepackage{amsmath,amssymb,amsfonts}
\usepackage{booktabs}
\usepackage{tikz}
\usetikzlibrary{shapes.geometric, arrows.meta, positioning, fit, backgrounds}

\usepackage{multirow}          %
\usepackage{multicol}          %
\usepackage{xcolor}            %
\usepackage{pifont}            %
\usepackage{microtype}
\usepackage{threeparttable}
\usepackage{float}
\usepackage{placeins}
\usepackage{siunitx}
\usepackage{marvosym}

\makeatletter
\newcommand{\correspondingthanks}[1]{%
    \textsuperscript{\,\Letter}%
    \g@addto@macro\@thanks{%
        \begingroup
        \renewcommand{\thefootnote}{\protect\Letter}%
        \footnotetext{#1}%
        \endgroup
    }%
}
\makeatother

\usepackage{colortbl}   %
\definecolor{impgreen1}{HTML}{E9F5EB}
\definecolor{impgreen2}{HTML}{C8E8CE}
\definecolor{impgreen3}{HTML}{A3D9AC}
\definecolor{impred}{HTML}{F2C4C4}

\title{\textbf{PACR}: Physics-Aware Constraint Regularization for Bridging the Planning-to-Execution Gap in End-to-End Autonomous Driving} 

\author{%
    Zhuding Liang\textsuperscript{1} \quad
    Tianyi Yan\textsuperscript{1}\thanks{Project Lead.} \quad
    Xingtai Gui\textsuperscript{1} \quad
    Jikai Wang\textsuperscript{2} \\
    Jiahao Gong\textsuperscript{2} \quad
    Feiyang Tan\textsuperscript{2} \quad
    Cheng-zhong Xu\textsuperscript{1} \quad
    Jianbing Shen\textsuperscript{1}\correspondingthanks{Corresponding author:
        \textit{Jianbing Shen}.} \\[4pt]
    \textsuperscript{1}State Key Laboratory of Internet of Things for Smart City, University of Macau \\
    \textsuperscript{2}Afari Intelligent Drive
}

\newlength{\figcapgap}     %
\newlength{\figbottomgap}  %
\newlength{\tabcapgap}     %
\newlength{\tabbottomgap}  %
\begin{document}

\maketitle
\begin{abstract}
Imitation learning teaches end-to-end autonomous driving planners where to go, but does not force their predicted motions to stay within vehicle and road capabilities. Consequently, geometrically accurate trajectories can still demand accelerations or steering actions that the execution system cannot realize. 
Existing remedies are typically architecturally intrusive and environment-rigid, altering inference pipelines while overlooking varying vehicle platforms and road friction. 
To bridge this planning-to-execution gap, we propose \textbf{PACR} (\textbf{P}hysics-\textbf{A}ware \textbf{C}onstraint \textbf{R}egularization), a plug-and-play framework that explicitly aligns trajectory demands with vehicle--road capability limits. By normalizing analytically reconstructed motion and actuation demands against target capability limits, PACR establishes a unified feasibility boundary at $\rho=1$. Rather than suppressing motion indiscriminately, PACR selectively penalizes only local violations, preserving full driving agility within the capability while guiding the planner toward physically executable plans. To verify its closed-loop benefits across diverse execution environments, we further build \textbf{Bench2Drive-PACR} across multiple vehicle platforms and road-friction conditions. Experiments on Bench2Drive-PACR and NAVSIM show that PACR reduces physical violations and relieves controller saturation, translating improved planning feasibility into superior trajectory tracking and higher driving scores.
\end{abstract}

\section{Introduction}
\label{sec:intro}

\begin{figure}[t]
    \centering
    \includegraphics[width=1\linewidth]{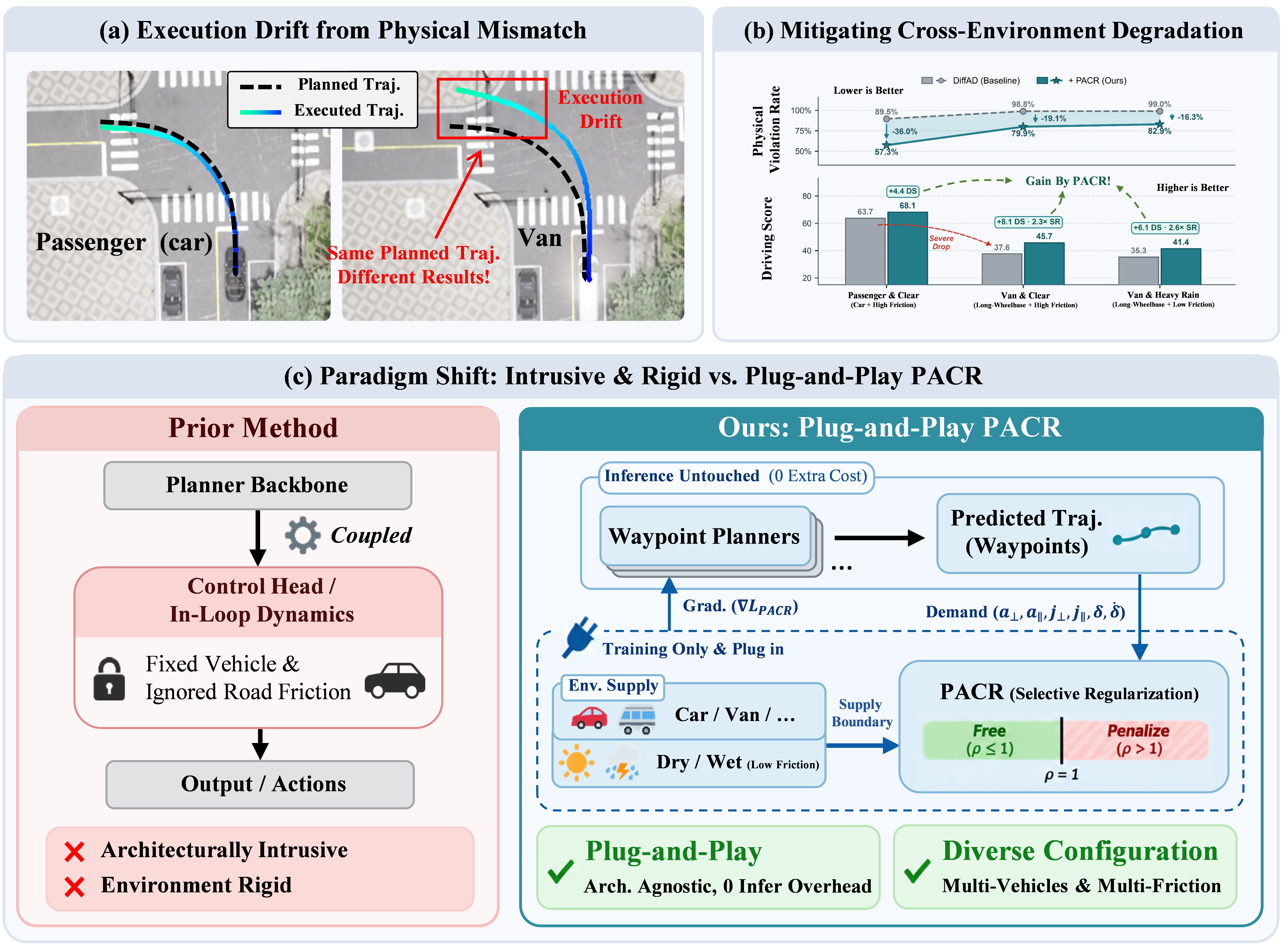}
    \vspace{\figcapgap}
    \caption{
    \textbf{Bridging the planning-to-execution gap with PACR.} 
    \textbf{(a)} Given the same planned turning trajectory, a maneuver faithfully tracked by the \emph{Passenger} car exceeds the physical limits of a longer-wheelbase \emph{Van}, causing severe execution drift onto the road shoulder (\textit{red box}). 
    \textbf{(b)} When transferred from the default setting (\emph{Passenger \& Clear}) to capability constrained environments (\emph{Van} and low-friction \emph{Heavy Rain}), a representative SOTA planner (DiffAD~\cite{diffad__wang2025diffad}, gray) suffers near-total Physical Violation Rates ($\sim\!99\%$ PVR) and a sharp Driving Score (DS) drop. Integrating PACR (teal) substantially cuts physical violations and boosts closed-loop driving, achieving up to \textbf{+8.1 DS} and \textbf{2.3$\times$ Success Rate (SR)}.
    \textbf{(c)} Unlike prior methods that couple \emph{architecturally intrusive} control/dynamics modules with \emph{environment-rigid} assumptions, PACR acts as a training-only, plug-and-play regularizer over various vehicle--road settings, selectively penalizing boundary violations ($\rho>1$) while preserving motion agility ($\rho\leq1$) with zero inference overhead.
    }
    \label{fig:teaser}
    \vspace{\figbottomgap}
\end{figure}

Learning-based planning is advancing end-to-end autonomous driving toward direct trajectory prediction~\cite{WorldDrive__gui2026bridging,ScaleDrive__gui2026scaling,diffusiondrive__liao2025diffusiondrive}, achieving strong performance in standard open-loop and closed-loop evaluations~\cite{nuscenes__caesar2020nuscenes,navsim__cao2025pseudo,bench2drive__jia2024bench2drive}. However, matching expert geometry does not guarantee physical executability~\cite{song2022learning,wang2026feaxdrive,fertig2025hybrid}: a time-parameterized trajectory dictates underlying acceleration, jerk, and steering demands~\cite{kong2015kinematic,werling2010optimal}, whereas the physical capabilities available to realize them vary substantially across vehicle platforms and road conditions~\cite{werner2025gripmap,svensson2019adaptive}. When trajectory-induced demands exceed vehicle--road capability limits, downstream controllers cannot faithfully track the planned motion, exposing a critical \emph{planning-to-execution gap}~\cite{wang2026beyond,zhao2026plans}. For example, a smooth turning maneuver tracked by a \emph{Passenger} car can exceed the physical limits of a longer-wheelbase \emph{Van} and cause severe drift onto the road shoulder (\cref{fig:teaser}(a)), leading to sharp performance degradation on capability constrained vehicles or low-friction wet roads (\cref{fig:teaser}(b)). Reliable cross-environment driving therefore requires planners to account for a fundamental relationship: what physical demands does a planned trajectory impose, and can the execution system supply them?

Despite this necessity, existing planning models and evaluation benchmarks struggle to flexibly account for the execution environment \cite{karnchanachari2024towards}. On the modeling side, learned planners are typically trained on pure geometric imitation \cite{cheng2024rethinking,GeoCoTDrive__gui2026explicit} or generic comfort penalties that suppress motion indiscriminately without accounting for target vehicle dynamics or surface friction \cite{liu2025fully,wang2026ego}. Recent efforts attempt to narrow the planning-to-execution gap, either by altering output interfaces to predict low-level control actions~\cite{tcp__wu2022trajectory,kendall2019learning,jia2023think} or by embedding differentiable motion models into the decoding pipeline~\cite{CorDriver__zhang2025drive,waypoint_gap__rodriguez2026addressing, wang2026feaxdrive}. However, as shown in \cref{fig:teaser}(c), they remain limited in two key aspects. First, they are \emph{architecturally intrusive} and cannot be plugged directly into standard waypoint-based planners. 
Second, they remain \emph{environment rigid}: vehicle parameters are typically fixed without explicitly modeling how road friction reshapes execution limits.
On the evaluation side, popular benchmarks fail to expose these physical mismatches \cite{lambertenghi2026reality}. Open-loop protocols evaluate trajectories purely through geometric displacement and collision metrics, entirely detached from physical realization~\cite{codevilla2018offline,ad-mlp__li2024ego,liang2026worldlens}. 
Even closed-loop benchmarks generally assume a fixed vehicle platform on idealized high-friction roads~\cite{brunner2025mathcal}, and rely on task-level outcomes (e.g., route success rate) \cite{zhu2026score,bulat2026beyond} where low-level controller compensation can mask physically infeasible plans \cite{yin2020optimization,homolla2023ensuring}. 

To bridge this gap, we propose \textbf{PACR} (\textbf{P}hysics-\textbf{A}ware \textbf{C}onstraint \textbf{R}egularization), a plug-and-play regularization method built upon a unified physical demand--supply formulation that makes the relationship between trajectory demands and execution capabilities explicit for planner learning. Specifically, we reconstruct continuous acceleration, jerk, steering-angle, and steering-rate demands from predicted waypoints and normalize them against the target vehicle--road supply limits. This establishes dimensionless demand--supply ratios with a shared feasibility boundary at $\rho=1$, directly pinpointing where and how a plan exceeds physical limits. Rather than indiscriminately suppressing motion, PACR converts only the local violations above the feasibility boundary ($\rho>1$) into training penalties. Combined with imitation objectives in a training-only manner (\cref{fig:teaser}(c)), PACR preserves full motion agility within valid physical limits ($\rho\leq1$) while guiding the planner to generate physically executable trajectories with zero inference overhead. Furthermore, aggregating these demand--supply ratios naturally yields trajectory-level demand--supply scales $s_c$, directly quantifying how a plan's executability shifts across diverse vehicle profiles and road conditions.

To rigorously verify that PACR respects changing physical limits and translates planning feasibility into closed-loop driving benefits, we construct \textbf{Bench2Drive-PACR}, a physics-aware closed-loop evaluation benchmark built upon Bench2Drive~\cite{bench2drive__jia2024bench2drive} across diverse vehicle configurations and road-friction conditions. Alongside standard driving metrics, we introduce three fine-grained metrics: Physical Violation Rate (PVR), Controller Saturation Rate (CSR), and Plan Tracking Residual (PTR), to trace the complete chain from model outputs and control processes to realized vehicle motion.

Extensive experiments on Bench2Drive-PACR and real-world NAVSIM~\cite{navsim__cao2025pseudo} show that PACR consistently improves diverse end-to-end planning architectures across vehicle--friction settings. By selectively suppressing physical violations without the overly conservative behavior of non-selective demand regularization, PACR systematically lowers PVR, relieves CSR, and tightens PTR, translating into substantial closed-loop gains across capability constrained platforms and wet roads (up to +8.1 DS and $2.3\times$ SR; \cref{fig:teaser}(b)).

Our main contributions are summarized as follows: 
\begin{itemize} 
    \item We propose PACR, a plug-and-play physics-aware constraint regularization grounded in a unified demand--supply formulation, which selectively penalizes above feasibility boundary violations to train physically executable planners without restricting motion freedom within the capability limits. 
    \item We construct Bench2Drive-PACR alongside a suite of physics-aware metrics, bringing diverse vehicle platforms and road-friction conditions into closed-loop evaluation to systematically verify the planning-to-execution chain. 
    \item Experiments demonstrate that PACR significantly reduces physical violations and controller saturation, consistently improving plan--motion consistency and driving performance across various execution environments. 
\end{itemize}

\begin{figure*}[!t]
    \centering
    \includegraphics[width=1\linewidth]{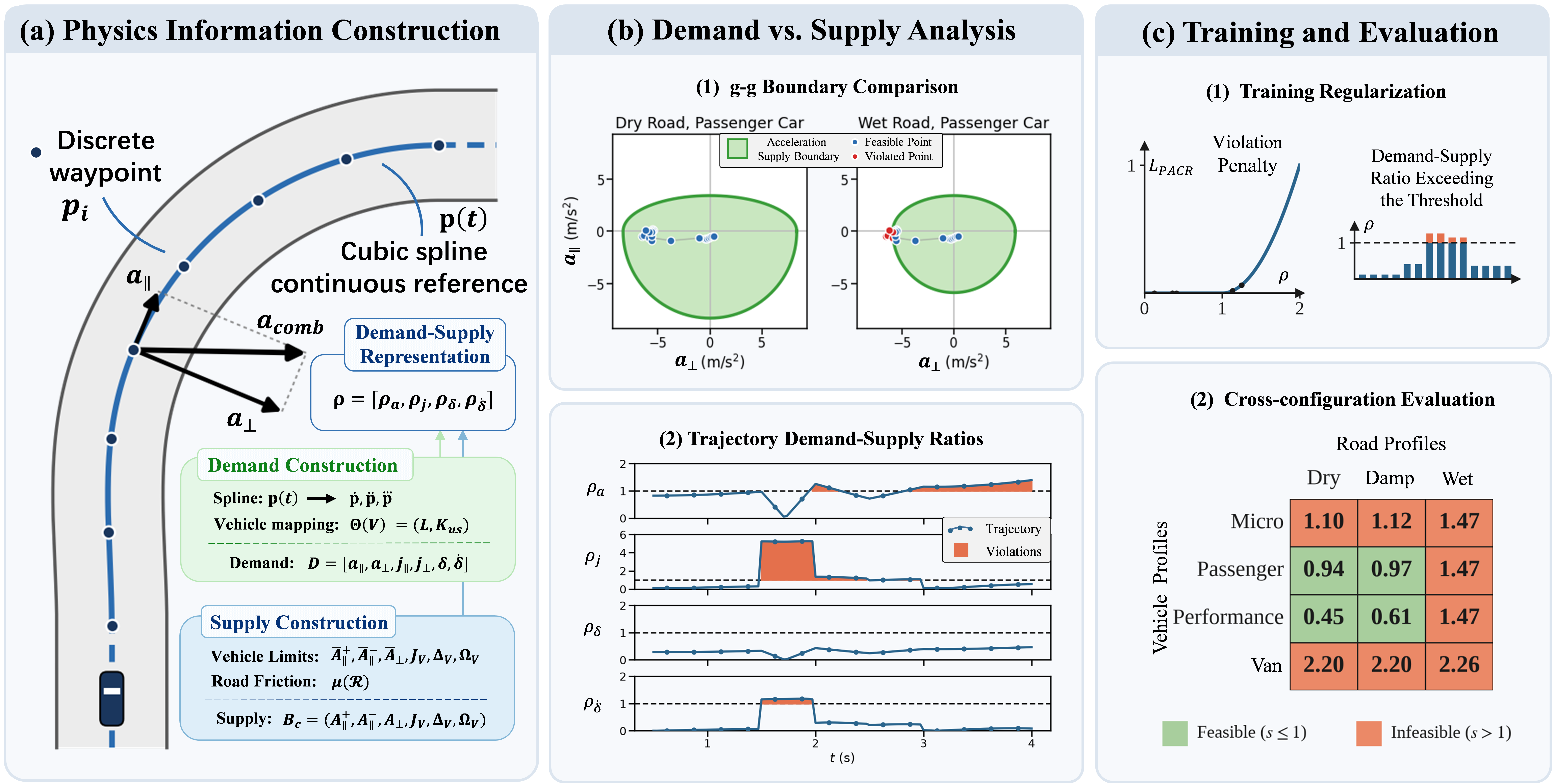}
    \vspace{\figcapgap}
    \caption{
Overview of physics-aware planning through our PACR.
\textbf{(a) Physics information construction:}
Discrete planned waypoints are interpolated into a continuous cubic-spline reference $\mathbf p(t)$. Analytic derivatives and vehicle mapping parameters construct the physics demand $\mathbf D$, while vehicle limits and road friction define the supply boundary $\mathbf B_c$, yielding the unified demand--supply representation $\boldsymbol\rho$.
\textbf{(b) Demand vs. supply analysis:}
(1) The g--g boundary comparison plots lateral and longitudinal acceleration demands against effective supply boundaries~\cite{milliken1995race}, showing that the same trajectory remains fully feasible on a dry road (blue points) but incurs violations on a wet road (red points) as reduced friction shrinks the boundary. 
(2) Demand--supply ratios ($\rho_a, \rho_j, \rho_\delta, \rho_{\dot\delta}$) normalize per channel onto a shared feasibility boundary at $\rho=1$, with orange regions highlighting violations.
\textbf{(c) Training and evaluation:}
(1) \textbf{PACR} converts local boundary violations into training signals, penalizing only demand--supply ratios above $\rho=1$ while preserving motion freedom within valid limits. 
(2) Cross-configuration heatmap aggregates $\boldsymbol\rho$ into trajectory-level demand--supply scales $s_c$, revealing how the same trajectory is feasible under some vehicle--road configuration (green, $s_c\leq1$) yet becomes infeasible under more constrained ones (orange, $s_c>1$).
}
    \label{fig:framework}
    \vspace{\figbottomgap}
\end{figure*}

\section{Related Works}
\label{sec:related_works}

\subsection{Physics-Aware End-to-End Planning}
\label{sec:rw_physics_planning}
Mainstream end-to-end planners predict discrete time-indexed waypoints via geometric imitation alongside spatial safety losses~\cite{ad-mlp__li2024ego,sparsedrive__sun2025sparsedrive,transfuser__chitta2022transfuser,ScaleDrive__gui2026scaling}, often overlooking underlying actuation limits. While auxiliary comfort regularizers penalize large acceleration, jerk, or curvature~\cite{comfort_reg__huang2023differentiable,comfort_reg__patapati2025goal,comfort_reg__sadat2019jointly,comfort_reg__wang2025comdrive}, they lack an explicit capability boundary and suppress motion indiscriminately across the feasible space.

Recent studies have integrated control actions or vehicle dynamics
into the end-to-end architecture to explicitly narrow the planning-to-execution gap. They add low-level actuation heads~\cite{tcp__wu2022trajectory,azam2024multi} or embed differentiable motion models and guided samplers into decoding: Rodr\'{\i}guez-Vidal et al.~\cite{waypoint_gap__rodriguez2026addressing} map predicted controls to waypoints via an analytic motion model, DIVA~\cite{wang2026beyond} and CorDriver~\cite{CorDriver__zhang2025drive} adopt kinematic planning layers, and FeaXDrive~\cite{wang2026feaxdrive} injects curvature and map guidance into trajectory diffusion. 
However, these designs alter the inference pipeline and typically assume fixed vehicle parameters without modeling shifting vehicle--road limits~\cite{oh2026mvadapt,li2025vehicle}. In contrast, PACR acts purely as a training-only regularizer on standard waypoint outputs, selectively penalizing violations beyond target vehicle--road limits without modifying the inference architecture or restricting valid motion agility.

\subsection{Planning Evaluation and Benchmarks}
\label{sec:rw_evaluation}
Open-loop and pseudo-closed-loop benchmarks~\cite{nuscenes__caesar2020nuscenes,waymo__sun2020scalability,nuplan__caesar2021nuplan,navsim__cao2025pseudo} rely on geometric displacement or kinematic scoring without low-level controllers or vehicle--road dynamics, failing to reflect real-time tracking degradation~\cite{li2024choose}. Full closed-loop benchmarks~\cite{carla_leaderboard_v2_0,bench2drive__jia2024bench2drive} incorporate physics engines and feedback control, yet remain largely static in physical execution conditions~\cite{zhu2026scenefactory}, typically evaluating a single passenger car while treating precipitation mainly as visual rendering without altering tire--road friction. Moreover, standard outcome metrics (e.g., DS and SR)~\cite{carla_leaderboard_v2_0,bench2drive__jia2024bench2drive} allow saturated feedback controllers to partially mask infeasible plans until severe tracking drift or collisions occur~\cite{schwarzfischer2026comfortably,zhao2026plans}. 
To address these blind spots, we construct Bench2Drive-PACR by introducing diverse vehicle platforms and weather-coupled road-friction conditions with fine-grained execution metrics (PVR, CSR, PTR) that systematically trace how planning feasibility translates into relieved controller saturation and accurate motion tracking.

\section{PACR: Physics-Aware Constraint Regularization}
\label{sec:method}
As illustrated in \cref{fig:framework}, \textbf{PACR} bridges the planning-to-execution gap via a unified physical demand--supply formulation. Specifically, we interpolate discrete planned waypoints into a continuous reference (\cref{sec:reference_construction}) to reconstruct multi-channel physical demands (\cref{sec:physical_construction}), and normalize them against target vehicle--road supply limits into unified demand--supply ratios with a shared feasibility boundary at $\rho=1$ (\cref{sec:demand_supply}; \cref{fig:framework}(a)--(b)). This representation supports both selective violation regularization ($\rho>1$) during training and cross-configuration executability assessment during evaluation (\cref{sec:constraint_regularization}; \cref{fig:framework}(c)).

\subsection{Problem Formulation}
Given an input representation $\mathbf z$, a learned planner $f_{\mathbf w}$ parameterized by $\mathbf w$ predicts $P$ two-dimensional waypoints $\mathbf P=f_{\mathbf w}(\mathbf z)\in\mathbb R^{P\times2}$, where $\mathbf p_i=(x_i,y_i)^\top$ corresponds to uniform time nodes $t_i=t_0+i\Delta t$ ($i=0,\ldots,P-1$, $\Delta t>0$). Let $c=(V,\mathcal R)$ denote a target vehicle--road configuration, where $V$ specifies vehicle demand-mapping parameters and capability limits, and $\mathcal R$ defines road friction. Our framework serves two coupled goals: (i) for training, constructing a differentiable regularizer $\mathcal L_{\mathrm{PACR}}$ under an anchor configuration $c_\star$ so gradients propagate to $\mathbf w$ to suppress out-of-bound demands without restricting valid motion; and (ii) for evaluation across a configuration set $\mathcal C$, yielding a dimensionless demand--supply scale $s_c$ for any $c\in\mathcal C$, where $s_c\leq 1$ indicates full physical feasibility and $s_c>1$ indicates a violation.

\subsection{Continuous Reference Construction}
\label{sec:reference_construction}

Discrete waypoints fix positions only at isolated times, leaving velocity, acceleration, and jerk ambiguous across different connecting paths. For consistent demand reconstruction, we interpolate waypoints with cubic splines using low-degree polynomials, avoiding the velocity jumps of piecewise-linear paths. In fixed time nodes, natural cubic splines minimize the integrated squared second derivative~\cite{holladay1957smoothest,ahlberg2016theory}. For a time-parameterized trajectory, this directly corresponds to grounding geometric smoothness in minimal acceleration effort.

However, natural splines enforce zero endpoint accelerations, which rarely holds over receding planning windows. To allow nonzero endpoint accelerations, we adopt not-a-knot boundary conditions with continuous third derivatives at the first and last interior nodes:
\begin{equation}
    \dddot{\mathbf p}(t_1^-) = \dddot{\mathbf p}(t_1^+), \qquad \dddot{\mathbf p}(t_{P-2}^-) = \dddot{\mathbf p}(t_{P-2}^+)
\end{equation}
where $(-)$ and $(+)$ denote left- and right-hand limits. Applying the not-a-knot spline operator $\mathcal S_{\mathrm{nak}}$ over $\mathcal I=[t_0,t_{P-1}]$ gives:
\begin{equation}
    \mathbf p(t) = \mathcal S_{\mathrm{nak}} \big(\{(t_i,\mathbf p_i)\}_{i=0}^{P-1}\big), \qquad \mathbf p(t_i)=\mathbf p_i
\end{equation}
The resulting trajectory $\mathbf p(t)=(x(t),y(t))^\top$ maintains continuous position, velocity, and acceleration across $\mathcal I$, with piecewise analytic derivatives up to third order. On a fixed time grid, spline derivatives are differentiable with respect to the input waypoints, enabling analytic demand computation and gradient backpropagation without finite differencing.

\begin{figure*}[t]
    \centering
    \includegraphics[width=1\linewidth]{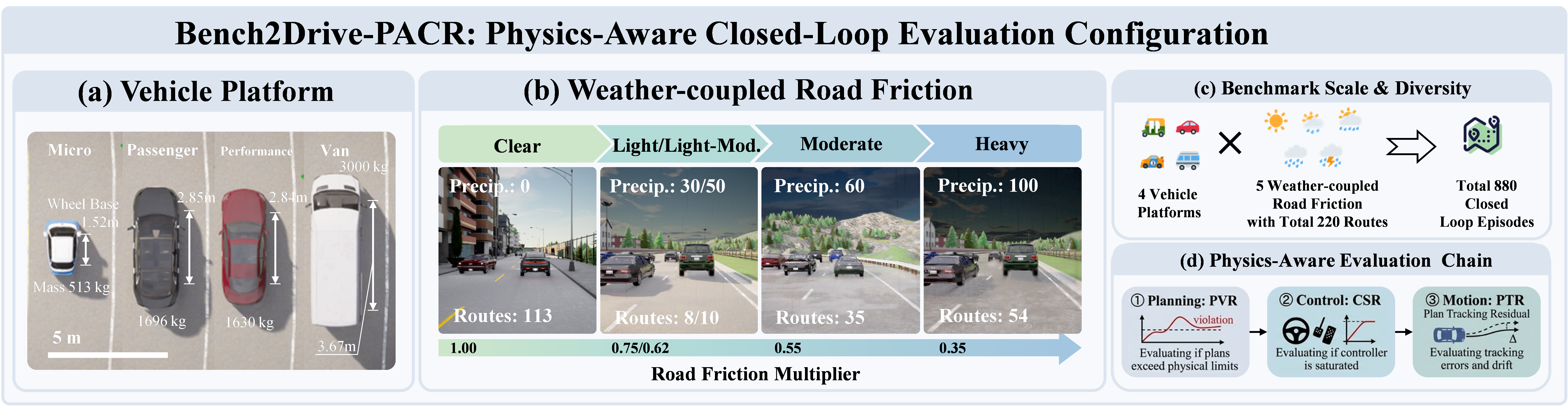}
    \vspace{\figcapgap}
    \caption{
    Bench2Drive-PACR integrates (a) diverse vehicle platforms and (b) weather-coupled road friction multipliers into (c) $880$ closed-loop evaluation episodes, evaluated across (d) a three-stage physics-aware execution chain from planning and control to realized motion.
    In (b), Precip. denotes the CARLA \cite{dosovitskiy2017carla} precipitation parameter and slashes (\texttt{/}) list the respective values for \emph{Light} and \emph{Light-to-Moderate Rain}.
    }
    \label{fig:benchmark_configuration}
    \vspace{\figbottomgap}
\end{figure*}

\subsection{Physics Demand Construction}
\label{sec:physical_construction}

Given $\mathbf p(t)$, we compute physical tracking demands analytically without using road friction or vehicle capability limits. Acceleration and jerk depend solely on $\mathbf p(t)$, whereas steering-angle and steering-rate demands also incorporate vehicle mapping parameters $\boldsymbol\theta_V=(L(V), K_{\mathrm{us}}(V))$ (wheelbase and understeer gradient). Omitting $t$, we define each channel at nonzero speed $v=\|\dot{\mathbf p}\|_2$ as follows.

\textbf{Acceleration demand.} With unit tangent and normal vectors $\mathbf e_\parallel$ and $\mathbf e_\perp$, longitudinal, lateral, and combined accelerations are:
\begin{equation}
    a_\parallel=\ddot{\mathbf p}\cdot\mathbf e_\parallel,
    \quad
    a_\perp=\ddot{\mathbf p}\cdot\mathbf e_\perp,
    \quad
    a_{\mathrm{comb}}=\sqrt{a_\parallel^2+a_\perp^2}
\end{equation}

\textbf{Jerk demand.} Longitudinal and lateral jerk are the time derivatives of acceleration components. Because the frame rotates over time, we need rotating-frame corrections besides projecting the third derivative of the reference:
\begin{equation}
    j_\parallel=\dot a_\parallel
    =\dddot{\mathbf p}\cdot\mathbf e_\parallel+r a_\perp,
    \quad
    j_\perp=\dot a_\perp
    =\dddot{\mathbf p}\cdot\mathbf e_\perp-r a_\parallel
\end{equation}
where \(r=v\kappa\) is the trajectory heading rate and \(\kappa=a_\perp/v^2\) is the signed curvature.

\textbf{Steering actuation demand.} We combine a geometric steering relationship and a linear understeer correction to convert reference motion into vehicle steering requirements \cite{rajamani2006vehicle}:
\begin{equation}
\begin{aligned}
    \delta = \arctan(L(V)\cdot\kappa) + K_{\mathrm{us}}(V)\cdot a_\perp
    \\
    \dot\delta = \frac{L(V)}{1+(L(V)\cdot\kappa)^2}\,\dot\kappa +
    K_{\mathrm{us}}(V)\cdot j_\perp
\end{aligned}
\end{equation}

Finally, the demand vector is
\begin{equation}
    \mathbf D(t;\boldsymbol\theta_V) =
    \big[a_\parallel, a_\perp, j_\parallel, j_\perp, \delta, \dot\delta \big]^\top
\end{equation}
During computation, we clamp speed denominators by $\varepsilon$ and set demands to zero when $v \leq \varepsilon$.

\subsection{Demand--Supply Formulation}
\label{sec:demand_supply}

For a vehicle--road configuration $c=(V,\mathcal R)$, we combine vehicle limits: driving acceleration $\bar A_{\parallel}^{+}(V)$, braking magnitude $\bar A_{\parallel}^{-}(V)$, and lateral acceleration $\bar A_{\perp}(V)$ with road friction $\mu(\mathcal R)$ and gravity $g$:
\begin{equation}
\begin{aligned}
    \label{eq:acceleration_supply}
    A_{\parallel}^{\pm}(c) = \min\left(\bar A_{\parallel}^{\pm}(V), \mu(\mathcal R) \cdot g\right), 
    \\ 
    A_{\perp}(c) = \min\left(\bar A_{\perp}(V), \mu(\mathcal R) \cdot g\right)
\end{aligned}
\end{equation}
Together with vehicle’s jerk, steering-angle, and steering-rate limits $(J_V, \Delta_V, \Omega_V)$, the supply boundary is:
\begin{equation}
    \mathbf B_c = \left( 
    A_{\parallel}^{+}(c), A_{\parallel}^{-}(c), A_{\perp}(c), 
    J_V, \Delta_V, \Omega_V 
    \right)
\end{equation}
Decoupling motion demands from environment supply isolates what the trajectory requires from what the vehicle--road system can provide.

Normalizing demands against supply yields four dimensionless demand--supply ratios. Specifically, the acceleration channel uses an effective acceleration ellipse, selecting driving or braking limits based on the sign of longitudinal acceleration: 
\begin{equation}
\begin{aligned}
    \rho_a(t;c) = \sqrt{ \left(\frac{a_\parallel(t)}{A_{\parallel}(t;c)}\right)^2 + \left(\frac{a_\perp(t)}{A_{\perp}(c)}\right)^2 }, 
    \\ 
    A_{\parallel}(t;c) = \begin{cases} A_{\parallel}^{+}(c), & a_\parallel(t)\geq0, \\ A_{\parallel}^{-}(c), & a_\parallel(t)<0 \end{cases}
\end{aligned}
\end{equation}
The other channels are defined as:
\begin{equation}
\begin{aligned}
    \rho_j(t;c) = \frac{\max\left(|j_\parallel(t)|,|j_\perp(t)|\right)}{J_V}, 
    \\ 
    \rho_\delta(t;c) = \frac{|\delta(t;\boldsymbol\theta_V)|}{\Delta_V}, 
    \\ 
    \rho_{\dot\delta}(t;c) = \frac{|\dot\delta(t;\boldsymbol\theta_V)|}{\Omega_V}
\end{aligned}
\end{equation}
The unified instantaneous demand--supply vector is then:
\begin{equation}
    \boldsymbol\rho(t;c) = \big[ \rho_a(t;c), \rho_j(t;c), \rho_\delta(t;c), \rho_{\dot\delta}(t;c) \big]^\top
\end{equation}
with demand--supply ratios $\rho=1$ serving as a shared feasibility boundary: $\rho\leq 1$ stays within supply limits, whereas $\rho>1$ indicates physical violations.

\subsection{Physics-Aware Training and Evaluation} 
\label{sec:constraint_regularization} 

\textbf{PACR for planner training.} 
During training, we evaluate the instantaneous demand--supply ratios $\boldsymbol\rho(t;c_\star)$ over a discrete set of sampling times $\mathcal T_s=\{\tau_m\}_{m=1}^{S}\subset\mathcal I$ to guide the planner toward physically executable predictions. Rather than suppressing motion globally, PACR selectively penalizes local feasibility boundary violations across all sampling steps: 
\begin{equation} 
    \mathcal L_{\mathrm{PACR}} =
    \frac1S\sum_{m=1}^{S} 
    \left[\max\!\left(0,\,\max(\boldsymbol\rho(\tau_m;c_\star))-1\right)\right]^2
    \label{eq:L_phys} 
\end{equation} 
Because the operator $\max(0, \cdot)$ creates a zero-gradient zone inside the boundary ($\rho\leq1$), $\mathcal L_{\mathrm{PACR}}$ penalizes only demands that exceed the target boundary, preserving the planner's learned driving agility within valid physical limits. The overall training objective is: 
\begin{equation} 
    \mathcal L = \mathcal L_{\mathrm{task}} + \lambda_{\mathrm{PACR}}\mathcal L_{\mathrm{PACR}}, 
    \label{eq:L_training} 
\end{equation} 
where $\mathcal L_{\mathrm{task}}$ is the base imitation planning objective and $\lambda_{\mathrm{PACR}}$ controls the regularization strength.

\textbf{Trajectory-level executability and cross-configuration assessment.} 
Beyond training, the shared representation $\boldsymbol\rho(t;c)$ directly supports executability assessment across diverse vehicle--road combinations $c\in\mathcal C$. To quantify the worst-case relative demand-to-supply level of an entire trajectory under combination $c$, we aggregate the maximum demand--supply ratio across all channels and sampling times: 
\begin{equation} 
    s_c = \max_{m=1,\ldots,S} \max(\boldsymbol\rho(\tau_m;c)) 
\end{equation} 
Here, $s_c\leq1$ means all evaluated demands remain within the target supply boundary, whereas $s_c>1$ indicates a boundary violation. Accordingly, we define trajectory-level executability under combination $c$ as: 
\begin{equation} 
    \operatorname{Feasible}(\mathbf P;c) 
    \iff s_c\leq1
    \label{eq:def_executability} 
\end{equation} 
Evaluating $s_c$ across $c\in\mathcal C$ reveals how a trajectory's feasibility shifts over different vehicle platforms and road conditions, while holding $c_\star$ fixed provides a standardized physical ruler to compare different planners.

\section{Bench2Drive-PACR: Physics-Aware Closed-Loop Evaluation}
\label{sec:benchmark}
To rigorously verify whether PACR respects shifting physical limits and translates planning feasibility into closed-loop driving benefits, we construct \textbf{Bench2Drive-PACR} (\cref{fig:benchmark_configuration}) upon the $220$ multi-ability interactive routes of Bench2Drive~\cite{bench2drive__jia2024bench2drive}. Expanding evaluation across diverse vehicle platforms and weather-coupled road friction, all settings share a single fixed downstream controller without configuration-specific retuning, ensuring that execution quality directly reflects the physical suitability of planned trajectories across the planning-to-execution chain.

\subsection{Vehicle--Road Configurations}
\label{sec:vehicle_road_config}

\textbf{Diverse vehicle platforms.} 
Beyond the default \emph{Passenger} sedan, we introduce three additional platforms spanning distinct actuation and dynamic profiles (\cref{fig:benchmark_configuration}(a)): \emph{Micro} (lower propulsion power, much shorter wheelbase), \emph{Performance} (stronger acceleration/braking, neutral steering response), and \emph{Van} (heavy body, extended wheelbase). All platforms retain the native physics of their CARLA~\cite{dosovitskiy2017carla} blueprints (detailed in the supplementary material), with unchanged camera intrinsics and orientations adapted only in mounting positions. Evaluating all $220$ routes per platform yields $4\times 220 = 880$ closed-loop episodes per model (\cref{fig:benchmark_configuration}(c)).

\textbf{Weather-coupled road friction.} 
Rather than treating rain solely as a visual perturbation as in Bench2Drive~\cite{bench2drive__jia2024bench2drive}, we couple road friction directly to each route's precipitation level (\cref{fig:benchmark_configuration}(b)). Specifically, the $220$ routes are partitioned into five conditions: \emph{Clear}, \emph{Light Rain}, \emph{Light-to-Moderate Rain}, \emph{Moderate Rain}, and \emph{Heavy Rain}, with road-friction multipliers scaling from $1.00$ down to $0.35$. Multipliers are applied to the tire-friction parameters of both the ego and surrounding NPC vehicles for scene-wide physical consistency.

\subsection{Physics-Aware Metrics}
\label{sec:Physics-Aware Metrics}
Alongside standard task-level driving scores, we introduce a three-stage metric chain (\cref{fig:benchmark_configuration}(d)) to trace the complete planning-to-execution chain.

\textbf{Physical Violation Rate (PVR).}
Under the executability criterion in \cref{eq:def_executability}, PVR measures the fraction of valid planning steps $\mathcal N_c$ whose predicted trajectory $\mathbf P_n$ violates any physical channel across the horizon:
\begin{equation}
\begin{aligned}
    \mathrm{PVR}(c)
    =
    \frac{1}{|\mathcal N_{c}|}
    \sum_{n\in\mathcal N_{c}}
    \mathbf 1
    \left[
    \neg\operatorname{Feasible}(\mathbf P_n;c)
    \right]
    \\ =
    \frac{1}{|\mathcal N_{c}|}
    \sum_{n\in\mathcal N_{c}}
    \mathbf 1[s_{n,c}>1]
\end{aligned}
\end{equation}
PVR directly quantifies how effectively a planner constrains its predictions within the target supply boundary.

\textbf{Controller Saturation Rate (CSR).} 
Let $\mathcal I^{\mathrm{ctrl}}_{c}$ be the set of valid control steps and $b_q(u_{n,q})\in\{0,1\}$ indicate whether command $u_{n,q}$ hits the saturation bound on control channel $q\in\mathcal Q$. CSR measures the frequency of actuator saturation:
\begin{equation}
    \mathrm{CSR}(c)
    =
    \frac{1}{|\mathcal I^{\mathrm{ctrl}}_{c}|}
    \sum_{n\in\mathcal I^{\mathrm{ctrl}}_{c}}
    \max_{q\in\mathcal Q} b_q(u_{n,q})
\end{equation}
Under a fixed controller, lower CSR indicates that planned trajectories can be tracked comfortably without forcing extreme actuator compensation.

\textbf{Plan Tracking Residual (PTR).}
For a plan generated at $t_n$ with predicted position $\hat{\mathbf p}_{n}$ at lookahead horizon $h$ and realized vehicle position $\mathbf p_n(t_n+h)$, PTR evaluates closed-loop plan--motion consistency:
\begin{equation}
    \mathrm{PTR}(c)
    =
    \frac{1}{|\mathcal N_{c}|}
    \sum_{n\in\mathcal N_{c}}
    \left\|
    \hat{\mathbf p}_{n}
    -
    \mathbf p_n(t_n+h)
    \right\|_2
\end{equation}
Physically executable plans remain consistent across replanning cycles and yield low tracking residuals, whereas infeasible demands induce severe execution drift and high PTR.

Together, PVR, CSR, and PTR form a closed-loop analysis chain across planning outputs, control processes, and realized motion. Paired with task-level driving scores, they directly verify whether PACR generates physically executable plans and converts them into superior closed-loop driving performance.

\section{Experiments}
\label{sec:experiments}

\subsection{Experimental Setup}
\label{sec:experimental_setup}
We evaluate PACR across representative end-to-end autonomous driving planners. 
For each baseline, we follow its official training settings, including training data splits, base task objectives ($\mathcal L_{\mathrm{task}}$), and other settings. To construct the physics-aware variant (\texttt{+ PACR}), we augment the original objective with our constraint regularization $\mathcal L_{\mathrm{PACR}}$ (\cref{sec:constraint_regularization}). All PACR-regularized models share the same regularization hyperparameters summarized in \cref{tab:physical_regularization_settings}.
Regarding the training configuration $c_\star$, a practical end-to-end planner should reliably drive diverse vehicles across varying road conditions with a single model, rather than requiring costly per-vehicle or per-weather retraining. Meanwhile, Bench2Drive's datasets are collected entirely under a single nominal setting: the default \textit{Passenger} car on high-friction \textit{Clear} roads \cite{bench2drive__jia2024bench2drive}. Accordingly, $c_\star$ naturally aligns with a fixed configuration $(\textit{Passenger}, \textit{Clear})$ during training.
For evaluation, we directly test the trained checkpoint of each model across all vehicle--road configurations to examine its cross-environment generalization. 
All models are trained and evaluated on NVIDIA A800 GPUs. 

\begin{table}[t]
    \centering
    \caption{Shared regularization hyperparameters for all PACR-regularized variants.}
    \label{tab:physical_regularization_settings}
    \vspace{\tabcapgap}
    \small
    \begin{tabular}{lcc}
        \toprule
        Hyperparameter & Symbol & Value \\
        \midrule
        Regularization weight
        & $\lambda_{\mathrm{PACR}}$
        & $1.0$ \\ 
        Low-speed threshold
        & $\varepsilon$
        & $2.0\,\mathrm{m/s}$ \\ 
        \bottomrule
    \end{tabular}
    \vspace{\tabbottomgap}
\end{table}

\subsection{Results on Bench2Drive-PACR}
\label{sec:b2d_results}

\begin{table}[t]
    \centering
    \caption{Bench2Drive-PACR results across vehicle platforms. DT$^\dagger$ denotes DriveTransformer \cite{drivetransformer__jia2025drivetransformer}. Shaded cells mark the relative improvement of \texttt{+ PACR} over each baseline (\textcolor{impgreen1}{\rule[-0.1em]{0.72em}{0.72em}} light green: $<10\%$; \textcolor{impgreen2}{\rule[-0.1em]{0.72em}{0.72em}} medium green: $10\%$--$30\%$; \textcolor{impgreen3}{\rule[-0.1em]{0.72em}{0.72em}} dark green: $>30\%$, with the \texttt{+ PACR} value in bold).}
    \label{tab:cross_configuration_results}
    \vspace{\tabcapgap}
    \small
    \setlength{\tabcolsep}{7pt}
    \resizebox{\columnwidth}{!}{
    \begin{tabular}{llcc|ccc}
        \toprule
        Vehicle & Model 
        & DS $\uparrow$
        & SR $\uparrow$
        & PVR $\downarrow$
        & CSR $\downarrow$
        & PTR $\downarrow$ \\
        \midrule

        \multirow{8}{*}{Micro}
        & VAD \cite{vad__jiang2023vad}
        & \cellcolor{impgreen2} 38.95 & \cellcolor{impgreen3} 15.0 & \cellcolor{impgreen3} 26.0 & 82 & \cellcolor{impgreen1} 0.71 \\
        & \quad + PACR
        & \cellcolor{impgreen2} 49.75 & \cellcolor{impgreen3} \textbf{20.9} & \cellcolor{impgreen3} \textbf{9.7} & 83 & \cellcolor{impgreen1} 0.66 \\
        \addlinespace[2.5pt]

        & UniAD \cite{uniad__hu2023planning}
        & 52.12 & \cellcolor{impgreen1} 17.7 & \cellcolor{impgreen3} 50.8 & 75 & 0.49 \\
        & \quad + PACR
        & 51.36 & \cellcolor{impgreen1} 18.6 & \cellcolor{impgreen3} \textbf{29.3} & 75 & 0.49 \\
        \addlinespace[2.5pt]

        & DT$^\dagger$ \cite{drivetransformer__jia2025drivetransformer}
        & \cellcolor{impgreen1} 24.02 & \cellcolor{impgreen2} 3.2 & \cellcolor{impgreen1} 95.6 & \cellcolor{impgreen1} 85 & 1.64 \\
        & \quad + PACR
        & \cellcolor{impgreen1} 25.83 & \cellcolor{impgreen2} 4.1 & \cellcolor{impgreen1} 94.6 & \cellcolor{impgreen1} 84 & 1.64 \\
        \addlinespace[2.5pt]

        & DiffAD \cite{diffad__wang2025diffad}
        & \cellcolor{impgreen1} 68.09 & \cellcolor{impgreen1} 38.6 & \cellcolor{impgreen2} 95.3 & 89 & \cellcolor{impgreen1} 2.18 \\
        & \quad + PACR
        & \cellcolor{impgreen1} 70.36 & \cellcolor{impgreen1} 42.3 & \cellcolor{impgreen2} 75.6 & 90 & \cellcolor{impgreen1} 2.04 \\
        \midrule

        \multirow{8}{*}{Passenger}
        & VAD \cite{vad__jiang2023vad}
        & \cellcolor{impgreen2} 38.88 & \cellcolor{impgreen1} 15.9 & \cellcolor{impgreen3} 14.1 & 73 & \cellcolor{impgreen1} 0.63 \\
        & \quad + PACR
        & \cellcolor{impgreen2} 44.58 & \cellcolor{impgreen1} 16.8 & \cellcolor{impgreen3} \textbf{7.0} & 73 & \cellcolor{impgreen1} 0.58 \\
        \addlinespace[2.5pt]

        & UniAD \cite{uniad__hu2023planning}
        & \cellcolor{impgreen1} 43.72 & \cellcolor{impgreen1} 14.5 & \cellcolor{impgreen3} 28.2 & \cellcolor{impgreen1} 65 & \cellcolor{impgreen1} 0.51 \\
        & \quad + PACR
        & \cellcolor{impgreen1} 47.82 & \cellcolor{impgreen1} 15.5 & \cellcolor{impgreen3} \textbf{13.0} & \cellcolor{impgreen1} 64 & \cellcolor{impgreen1} 0.49 \\
        \addlinespace[2.5pt]

        & DT$^\dagger$ \cite{drivetransformer__jia2025drivetransformer}
        & \cellcolor{impgreen1} 59.71 & \cellcolor{impgreen1} 30.5 & \cellcolor{impgreen1} 82.3 & \cellcolor{impgreen1} 73 & \cellcolor{impgreen1} 1.42 \\
        & \quad + PACR
        & \cellcolor{impgreen1} 60.65 & \cellcolor{impgreen1} 33.2 & \cellcolor{impgreen1} 81.5 & \cellcolor{impgreen1} 70 & \cellcolor{impgreen1} 1.33 \\
        \addlinespace[2.5pt]

        & DiffAD \cite{diffad__wang2025diffad}
        & \cellcolor{impgreen1} 64.08 & \cellcolor{impgreen1} 29.5 & \cellcolor{impgreen3} 90.0 & \cellcolor{impgreen1} 85 & \cellcolor{impgreen1} 2.45 \\
        & \quad + PACR
        & \cellcolor{impgreen1} 64.99 & \cellcolor{impgreen1} 31.4 & \cellcolor{impgreen3} \textbf{58.0} & \cellcolor{impgreen1} 84 & \cellcolor{impgreen1} 2.35 \\
        \midrule

        \multirow{8}{*}{Performance}
        & VAD \cite{vad__jiang2023vad}
        & \cellcolor{impgreen1} 41.85 & \cellcolor{impgreen1} 18.2 & \cellcolor{impgreen3} 6.7 & 70 & \cellcolor{impgreen2} 0.64 \\
        & \quad + PACR
        & \cellcolor{impgreen1} 44.53 & \cellcolor{impgreen1} 18.6 & \cellcolor{impgreen3} \textbf{3.3} & 71 & \cellcolor{impgreen2} 0.55 \\
        \addlinespace[2.5pt]

        & UniAD \cite{uniad__hu2023planning}
        & \cellcolor{impgreen1} 44.92 & \cellcolor{impgreen2} 13.2 & \cellcolor{impgreen2} 10.9 & 66 & \cellcolor{impgreen1} 0.50 \\
        & \quad + PACR
        & \cellcolor{impgreen1} 47.81 & \cellcolor{impgreen2} 15.0 & \cellcolor{impgreen2} 8.2 & 66 & \cellcolor{impgreen1} 0.49 \\
        \addlinespace[2.5pt]

        & DT$^\dagger$ \cite{drivetransformer__jia2025drivetransformer}
        & \cellcolor{impgreen1} 61.16 & \cellcolor{impgreen1} 32.7 & 51.8 & \cellcolor{impgreen1} 70 & \cellcolor{impgreen1} 1.41 \\
        & \quad + PACR
        & \cellcolor{impgreen1} 61.96 & \cellcolor{impgreen1} 33.6 & 53.5 & \cellcolor{impgreen1} 66 & \cellcolor{impgreen1} 1.31 \\
        \addlinespace[2.5pt]

        & DiffAD \cite{diffad__wang2025diffad}
        & \cellcolor{impgreen1} 61.72 & \cellcolor{impgreen2} 25.0 & \cellcolor{impgreen3} 75.5 & 84 & \cellcolor{impgreen1} 2.45 \\
        & \quad + PACR
        & \cellcolor{impgreen1} 62.25 & \cellcolor{impgreen2} 29.5 & \cellcolor{impgreen3} \textbf{36.0} & 84 & \cellcolor{impgreen1} 2.38 \\
        \midrule

        \multirow{8}{*}{Van}
        & VAD \cite{vad__jiang2023vad}
        & \cellcolor{impgreen3} 27.50 & \cellcolor{impgreen3} 6.8 & \cellcolor{impgreen3} 32.5 & 71 & \cellcolor{impgreen2} 0.55 \\
        & \quad + PACR
        & \cellcolor{impgreen3} \textbf{37.64} & \cellcolor{impgreen3} \textbf{10.0} & \cellcolor{impgreen3} \textbf{13.2} & 71 & \cellcolor{impgreen2} 0.47 \\
        \addlinespace[2.5pt]

        & UniAD \cite{uniad__hu2023planning}
        & \cellcolor{impgreen1} 37.53 & \cellcolor{impgreen2} 9.5 & \cellcolor{impgreen3} 56.2 & \cellcolor{impgreen1} 64 & 0.47 \\
        & \quad + PACR
        & \cellcolor{impgreen1} 40.00 & \cellcolor{impgreen2} 10.9 & \cellcolor{impgreen3} \textbf{26.4} & \cellcolor{impgreen1} 63 & 0.48 \\
        \addlinespace[2.5pt]

        & DT$^\dagger$ \cite{drivetransformer__jia2025drivetransformer}
        & \cellcolor{impgreen1} 45.80 & \cellcolor{impgreen1} 18.2 & \cellcolor{impgreen1} 94.5 & \cellcolor{impgreen1} 62 & \cellcolor{impgreen1} 1.39 \\
        & \quad + PACR
        & \cellcolor{impgreen1} 46.55 & \cellcolor{impgreen1} 19.5 & \cellcolor{impgreen1} 93.3 & \cellcolor{impgreen1} 58 & \cellcolor{impgreen1} 1.31 \\
        \addlinespace[2.5pt]

        & DiffAD \cite{diffad__wang2025diffad}
        & \cellcolor{impgreen2} 38.11 & \cellcolor{impgreen3} 8.2 & \cellcolor{impgreen2} 98.8 & \cellcolor{impgreen1} 94 & \cellcolor{impgreen1} 2.18 \\
        & \quad + PACR
        & \cellcolor{impgreen2} 43.33 & \cellcolor{impgreen3} \textbf{16.4} & \cellcolor{impgreen2} 81.6 & \cellcolor{impgreen1} 88 & \cellcolor{impgreen1} 2.09 \\
        \bottomrule
    \end{tabular}
    }
    \vspace{\tabbottomgap}
\end{table}

\begin{table*}[t]
    \centering
    \caption{Bench2Drive-PACR results of DiffAD \cite{diffad__wang2025diffad} across vehicle platforms and road-friction conditions. \textit{Light Rain} and \textit{Light-to-Moderate Rain} results are merged under \textit{Light / Light-Mod. Rain}. 
    Color coding follows \cref{tab:cross_configuration_results}.
    }
    \label{tab:road_friction_results}
    \vspace{\tabcapgap}
    \small
    \setlength{\tabcolsep}{4pt}
    \resizebox{\textwidth}{!}{
        \begin{tabular}{ll*{4}{cc|ccc}}
        \toprule
        \multirow{2}{*}{Vehicle}
        & \multirow{2}{*}{Model}
        & \multicolumn{5}{c}{Clear}
        & \multicolumn{5}{c}{Light / Light-Mod. Rain}
        & \multicolumn{5}{c}{Moderate Rain}
        & \multicolumn{5}{c}{Heavy Rain} \\
        \cmidrule(lr){3-7}
        \cmidrule(lr){8-12}
        \cmidrule(lr){13-17}
        \cmidrule(lr){18-22}
        & &
        DS $\uparrow$ & SR $\uparrow$ & PVR $\downarrow$ & CSR $\downarrow$ & PTR $\downarrow$ & DS $\uparrow$ & SR $\uparrow$ & PVR $\downarrow$ & CSR $\downarrow$ & PTR $\downarrow$ & DS $\uparrow$ & SR $\uparrow$ & PVR $\downarrow$ & CSR $\downarrow$ & PTR $\downarrow$ & DS $\uparrow$ & SR $\uparrow$ & PVR $\downarrow$ & CSR $\downarrow$ & PTR $\downarrow$ \\
        \midrule

        \multirow{2}{*}{Micro}
        & DiffAD \cite{diffad__wang2025diffad}
        & \cellcolor{impgreen1} 68.5 & \cellcolor{impgreen1} 39.8 & \cellcolor{impgreen2} 95.2 & 90 & \cellcolor{impgreen1} 2.20 & \cellcolor{impgreen1} 76.8 & \cellcolor{impgreen3} 50.0 & \cellcolor{impgreen2} 93.9 & 89 & \cellcolor{impgreen1} 2.21 & 68.3 & \cellcolor{impgreen1} 28.6 & \cellcolor{impgreen2} 96.4 & 88 & \cellcolor{impgreen1} 2.11 & \cellcolor{impgreen1} 64.2 & \cellcolor{impgreen1} 38.9 & \cellcolor{impgreen2} 95.4 & 88 & \cellcolor{impgreen1} 2.17 \\
        & \quad + PACR
        & \cellcolor{impgreen1} 70.4 & \cellcolor{impgreen1} 42.5 & \cellcolor{impgreen2} 75.9 & 91 & \cellcolor{impgreen1} 2.05 & \cellcolor{impgreen1} 84.1 & \cellcolor{impgreen3} \textbf{66.7} & \cellcolor{impgreen2} 69.8 & 90 & \cellcolor{impgreen1} 2.12 & 67.2 & \cellcolor{impgreen1} 31.4 & \cellcolor{impgreen2} 74.6 & 90 & \cellcolor{impgreen1} 2.08 & \cellcolor{impgreen1} 67.7 & \cellcolor{impgreen1} 40.7 & \cellcolor{impgreen2} 77.2 & 90 & \cellcolor{impgreen1} 1.97 \\
        \midrule

        \multirow{2}{*}{Passenger}
        & DiffAD \cite{diffad__wang2025diffad}
        & \cellcolor{impgreen1} 63.7 & \cellcolor{impgreen2} 31.0 & \cellcolor{impgreen3} 89.5 & 84 & \cellcolor{impgreen1} 2.50 & \cellcolor{impgreen2} 63.2 & \cellcolor{impgreen3} 33.3 & \cellcolor{impgreen3} 89.4 & \cellcolor{impgreen1} 85 & \cellcolor{impgreen1} 2.43 & 66.2 & 28.6 & \cellcolor{impgreen3} 90.2 & 85 & \cellcolor{impgreen1} 2.43 & 63.9 & \cellcolor{impgreen1} 25.9 & \cellcolor{impgreen3} 91.6 & \cellcolor{impgreen1} 85 & \cellcolor{impgreen1} 2.36 \\
        & \quad + PACR
        & \cellcolor{impgreen1} 68.1 & \cellcolor{impgreen2} 34.5 & \cellcolor{impgreen3} \textbf{57.3} & 85 & \cellcolor{impgreen1} 2.38 & \cellcolor{impgreen2} 72.6 & \cellcolor{impgreen3} \textbf{44.4} & \cellcolor{impgreen3} \textbf{55.3} & \cellcolor{impgreen1} 83 & \cellcolor{impgreen1} 2.35 & 62.7 & 20.0 & \cellcolor{impgreen3} \textbf{58.8} & 85 & \cellcolor{impgreen1} 2.30 & 57.3 & \cellcolor{impgreen1} 27.8 & \cellcolor{impgreen3} \textbf{59.8} & \cellcolor{impgreen1} 84 & \cellcolor{impgreen1} 2.32 \\
        \midrule

        \multirow{2}{*}{Performance}
        & DiffAD \cite{diffad__wang2025diffad}
        & \cellcolor{impgreen1} 61.0 & \cellcolor{impgreen2} 25.7 & \cellcolor{impgreen3} 70.7 & 84 & \cellcolor{impgreen1} 2.49 & \cellcolor{impgreen1} 65.7 & \cellcolor{impgreen2} 27.8 & \cellcolor{impgreen3} 75.5 & \cellcolor{impgreen1} 89 & 2.37 & 64.9 & 22.9 & \cellcolor{impgreen3} 78.7 & 84 & \cellcolor{impgreen1} 2.42 & 59.8 & \cellcolor{impgreen2} 24.1 & \cellcolor{impgreen3} 84.2 & 83 & \cellcolor{impgreen1} 2.43 \\
        & \quad + PACR
        & \cellcolor{impgreen1} 64.9 & \cellcolor{impgreen2} 31.9 & \cellcolor{impgreen3} \textbf{31.1} & 84 & \cellcolor{impgreen1} 2.40 & \cellcolor{impgreen1} 66.8 & \cellcolor{impgreen2} 33.3 & \cellcolor{impgreen3} \textbf{32.1} & \cellcolor{impgreen1} 84 & 2.44 & 61.5 & 22.9 & \cellcolor{impgreen3} \textbf{37.9} & 85 & \cellcolor{impgreen1} 2.33 & 55.6 & \cellcolor{impgreen2} 27.8 & \cellcolor{impgreen3} \textbf{46.1} & 84 & \cellcolor{impgreen1} 2.36 \\
        \midrule

        \multirow{2}{*}{Van}
        & DiffAD \cite{diffad__wang2025diffad}
        & \cellcolor{impgreen2} 37.6 & \cellcolor{impgreen3} 8.0 & \cellcolor{impgreen2} 98.8 & \cellcolor{impgreen1} 94 & \cellcolor{impgreen1} 2.22 & \cellcolor{impgreen1} 38.2 & \cellcolor{impgreen3} 11.1 & \cellcolor{impgreen2} 99.0 & \cellcolor{impgreen1} 95 & \cellcolor{impgreen1} 2.18 & 44.0 & 8.6 & \cellcolor{impgreen2} 98.8 & \cellcolor{impgreen1} 93 & \cellcolor{impgreen1} 2.20 & \cellcolor{impgreen2} 35.3 & \cellcolor{impgreen3} 7.4 & \cellcolor{impgreen2} 99.0 & \cellcolor{impgreen1} 94 & \cellcolor{impgreen1} 2.06 \\
        & \quad + PACR
        & \cellcolor{impgreen2} 45.7 & \cellcolor{impgreen3} \textbf{18.6} & \cellcolor{impgreen2} 81.7 & \cellcolor{impgreen1} 89 & \cellcolor{impgreen1} 2.13 & \cellcolor{impgreen1} 41.2 & \cellcolor{impgreen3} \textbf{16.7} & \cellcolor{impgreen2} 81.1 & \cellcolor{impgreen1} 89 & \cellcolor{impgreen1} 2.07 & 40.0 & 8.6 & \cellcolor{impgreen2} 79.9 & \cellcolor{impgreen1} 86 & \cellcolor{impgreen1} 2.09 & \cellcolor{impgreen2} 41.4 & \cellcolor{impgreen3} \textbf{16.7} & \cellcolor{impgreen2} 82.9 & \cellcolor{impgreen1} 86 & \cellcolor{impgreen1} 2.02 \\
        \bottomrule
    \end{tabular}
    }
    \vspace{\tabbottomgap}
\end{table*}

We evaluate all baseline planners and their PACR variants on Bench2Drive-PACR across all four vehicle platforms and five road-friction conditions. We report official closed-loop metrics: Driving Score (DS, a composite score in $[0, 100]$) and Success Rate (SR, in $\%$), alongside our physics-aware metrics: Physical Violation Rate (PVR, in $\%$), Controller Saturation Rate (CSR, in $\%$), and Plan Tracking Residual (PTR, in $\mathrm{m}$). 

\textbf{Cross-vehicle evaluation (\cref{tab:cross_configuration_results}).}
Across all four planning paradigms and four vehicle platforms, PACR delivers comprehensive improvements in both task-level driving scores and underlying execution quality:
\textbf{1. Plug-and-play gains across architectures: }
Without any architectural modification, PACR consistently boosts performance across different SOTA planners. Even under the native training anchor (\emph{Passenger}), 
PACR universally improves DS and SR across all baselines, 
demonstrating that enforcing physical feasibility directly enhances standard closed-loop driving.
\textbf{2. Zero-shot generalization to diverse vehicles: }
Trained solely under the data-native $c_\star=(\textit{Passenger}, \textit{Clear})$ configuration, PACR internalizes a generalizable physical motion prior enabling seamless transfer across different vehicle dynamics. On capability constrained platforms where baselines suffer severe performance drops, PACR achieves remarkable gains: boosting DS by $+10.80$ on the low-power \emph{Micro} (VAD), while doubling DiffAD's SR on the long-wheelbase \emph{Van} from $8.2\%$ to $16.4\%$. Meanwhile, on the high-limit \emph{Performance} coupe, PACR continues to improve DS and SR across all models, confirming that our selective penalty ($\rho>1$, \cref{eq:L_phys}) preserves full driving agility within valid physical limits.
\textbf{3. Closed-loop verification via physics-aware metrics: }
The performance gains are directly explained by our analysis chain. First, at the planning level, PACR substantially suppresses physical violations (PVR) across nearly all model--vehicle pairs.
Second, at the control level, these more feasible plans relieve the controller burden by up to 6.4\% CSR on the most demanding \emph{Van} platform. 
Note that Bench2Drive's default PID controller frequently hits saturation bounds even during nominal maneuvers, keeping CSR persistently high and masking reductions in controller burden; we provide further analysis in the supplementary material.
Finally, at the motion execution level, physically executable plans and relieved control saturation directly translate into superior tracking consistency, reducing PTR across almost all settings.

\textbf{Robustness across road-friction conditions (\cref{tab:road_friction_results}).}
Breaking down performance across weather-coupled friction levels further highlights PACR's generalization to unseen, shrinking capability boundaries.
As precipitation intensifies and tire grip drops, the baseline planner suffers from surging physical violations (e.g., PVR rising from $70.7\%$ to $84.2\%$ on \emph{Performance}) and severe execution drift. 
In contrast, PACR reduces PVR by up to 56\% (e.g., \emph{Performance} on \textit{Clear}) across weather conditions, relieving controller saturation across all rainy conditions on the \emph{Van} and maintaining tighter tracking residuals.
Consequently, PACR improves closed-loop driving performance across the vast majority of settings (e.g., +8.1 DS and 2.3× SR on \emph{van} under \textit{Clear}).

\subsection{Generalization to NAVSIM}

\begin{table}[t]
    \centering
    \caption{Generalization of PACR to NAVSIM-v2 \textit{navhard-two-stage}. Shaded cells mark the relative improvement of \texttt{+ PACR} over each baseline.
    Color coding follows \cref{tab:cross_configuration_results}.
    }
    \label{tab:navsim_generalization}
    \vspace{\tabcapgap}
    \small
    \setlength{\tabcolsep}{4pt}
    \resizebox{0.6\linewidth}{!}{
    \begin{tabular}{lc|cc}
        \toprule
        Model
        & EPDMS $\uparrow$
        & PVR $\downarrow$
        & PTR $\downarrow$ \\
        \midrule

        MeanFuser \cite{meanfuser__wang2026meanfuser}
        & \cellcolor{impgreen1} 39.79 & \cellcolor{impgreen2} 23.9 & \cellcolor{impgreen2} 0.18 \\
        \quad + PACR
        & \cellcolor{impgreen1} 41.26 & \cellcolor{impgreen2} 18.1 & \cellcolor{impgreen2} 0.15 \\
        \midrule

        DrivoR \cite{drivoR__kirby2026driving}
        & \cellcolor{impgreen1} 46.91 & \cellcolor{impgreen2} 43.9 & \cellcolor{impgreen2} 0.23 \\
        \quad + PACR
        & \cellcolor{impgreen1} 49.30 & \cellcolor{impgreen2} 35.3 & \cellcolor{impgreen2} 0.18 \\
        \bottomrule
    \end{tabular}
    }
    \vspace{\tabbottomgap}
\end{table}

Beyond full closed-loop simulation, we evaluate the real-world generalization of PACR on the NAVSIM benchmark~\cite{navsim__cao2025pseudo}. Because NAVSIM employs pseudo-simulation without a low-level controller, we report the official Extended Predictive Driver Model Score (EPDMS, a composite score in $[0, 100]$) alongside PVR and PTR. As shown in \cref{tab:navsim_generalization}, integrating PACR consistently strengthens planning performance, physical feasibility, and tracking consistency across representative baselines. More results are provided in the supplementary material.

\subsection{Ablation Studies}
\label{sec:ablation_studies}

\begin{table}[t]
    \centering
    \caption{
    Effect of PACR on DiffAD \cite{diffad__wang2025diffad} across Bench2Drive-PACR (\emph{Van} platform). 
    Changes are computed with respect to the \emph{Original} objective: \textcolor{impgreen1}{\rule[-0.1em]{0.72em}{0.72em}} light green: $<10\%$; \textcolor{impgreen2}{\rule[-0.1em]{0.72em}{0.72em}} medium green: $10\%$--$30\%$; \textcolor{impgreen3}{\rule[-0.1em]{0.72em}{0.72em}} dark green: $>30\%$ with the value in bold; \textcolor{impred}{\rule[-0.1em]{0.72em}{0.72em}} red: severe degradation. }
    \label{tab:constraint_regularization_ablation}
    \vspace{\tabcapgap}
    \small
    \setlength{\tabcolsep}{4pt}
    \resizebox{\linewidth}{!}{
    \begin{tabular}{lcc|ccc}
        \toprule
        Training Objective
        & DS $\uparrow$
        & SR $\uparrow$
        & PVR $\downarrow$
        & CSR $\downarrow$
        & PTR $\downarrow$ \\
        \midrule

        Original
        & 38.11 & 8.2 & 98.8 & 94 & 2.18 \\
        + Non-Selective Demand Reg.
        & \cellcolor{impred} 13.58 & \cellcolor{impred} 0.9 & \cellcolor{impgreen2} 71.7 & \cellcolor{impgreen1} 88 & \cellcolor{impgreen1} 1.97 \\
        + PACR
        & \cellcolor{impgreen2} 43.33 & \cellcolor{impgreen3} \textbf{16.4} & \cellcolor{impgreen2} 81.6 & \cellcolor{impgreen1} 88 & \cellcolor{impgreen1} 2.09 \\
        \bottomrule
    \end{tabular}
    }
    \vspace{\tabbottomgap}
\end{table}

\begin{table}[t]
    \centering
    \caption{
        Contributions of physical constraint channels on DiffAD \cite{diffad__wang2025diffad} under \emph{Van} platform.
        Changes are computed with respect to the \emph{Original} objective and color coding follows \cref{tab:constraint_regularization_ablation}.
    }
    \label{tab:constraint_channel_ablation}
    \vspace{\tabcapgap}
    \small
    \setlength{\tabcolsep}{5pt}
    \resizebox{\linewidth}{!}{
    \begin{tabular}{lcc|ccc|cccc}
        \toprule
        Training Variant
        & DS $\uparrow$
        & SR $\uparrow$
        & PVR $\downarrow$
        & CSR $\downarrow$
        & PTR $\downarrow$
        & $\mathrm{VR}_{a}$ $\downarrow$
        & $\mathrm{VR}_{j}$ $\downarrow$
        & $\mathrm{VR}_{\delta}$ $\downarrow$
        & $\mathrm{VR}_{\dot{\delta}}$ $\downarrow$ \\
        \midrule

        Original
        & 38.11 & 8.2 & 98.8 & 94 & 2.18 & 76.5 & 97.2 & 9.9 & 41.2 \\
        \midrule

        w/o $\rho_a$
        & \cellcolor{impgreen2} 42.36 & \cellcolor{impgreen3} \textbf{15.2} & \cellcolor{impgreen2} 84.8 & \cellcolor{impgreen1} 88 & \cellcolor{impgreen1} 2.17 & \cellcolor{impgreen3} \textbf{40.7} & \cellcolor{impgreen2} 81.3 & \cellcolor{impgreen3} \textbf{6.2} & \cellcolor{impgreen3} \textbf{26.1} \\

        w/o $\rho_j$
        & \cellcolor{impgreen1} 41.68 & \cellcolor{impgreen3} \textbf{13.4} & \cellcolor{impgreen1} 90.2 & \cellcolor{impgreen1} 89 & \cellcolor{impgreen1} 2.11 & \cellcolor{impgreen3} \textbf{47.1} & \cellcolor{impgreen1} 87.8 & \cellcolor{impgreen2} 7.8 & \cellcolor{impgreen2} 29.2 \\

        w/o $\rho_\delta$
        & \cellcolor{impgreen1} 39.62 & \cellcolor{impgreen3} \textbf{12.5} & \cellcolor{impgreen2} 87.9 & \cellcolor{impgreen1} 90 & \cellcolor{impgreen1} 2.15 & \cellcolor{impgreen3} \textbf{42.8} & \cellcolor{impgreen2} 85.1 & \cellcolor{impgreen3} \textbf{6.9} & \cellcolor{impgreen2} 31.3 \\

        w/o $\rho_{\dot\delta}$
        & 35.03 & \cellcolor{impgreen3} \textbf{10.8} & \cellcolor{impgreen2} 85.3 & \cellcolor{impgreen1} 90 & \cellcolor{impgreen1} 2.03 & \cellcolor{impgreen3} \textbf{41.0} & \cellcolor{impgreen2} 80.4 & \cellcolor{impgreen2} 7.3 & \cellcolor{impgreen2} 29.1 \\
        \midrule

        Full PACR
        & \cellcolor{impgreen2} 43.33 & \cellcolor{impgreen3} \textbf{16.4} & \cellcolor{impgreen2} 81.6 & \cellcolor{impgreen1} 88 & \cellcolor{impgreen1} 2.09 & \cellcolor{impgreen3} \textbf{40.7} & \cellcolor{impgreen2} 77.7 & \cellcolor{impgreen3} \textbf{6.7} & \cellcolor{impgreen3} \textbf{24.4} \\
        \bottomrule
    \end{tabular}
    }
    \vspace{\tabbottomgap}
\end{table}

We conduct ablation studies using DiffAD~\cite{diffad__wang2025diffad} on the capability constrained \emph{Van} platform in Bench2Drive-PACR to validate the core design choices of PACR.

\textbf{Selective vs.\ non-selective regularization (\cref{tab:constraint_regularization_ablation}).}
We compare the unregularized baseline (\texttt{Original}), a boundary-free variant that globally penalizes normalized demands without the $\rho=1$ threshold (\texttt{+ Non-Selective Demand Reg.}), and our selective formulation (\texttt{+ PACR}). 
Although removing the $\rho=1$ boundary yields lower PVR, CSR, and PTR, indiscriminately penalizing valid demands suppresses essential maneuverability and induces overly conservative behavior, collapsing DS by $64.4\%$ and SR to $0.9\%$. In contrast, by penalizing only above-boundary violations, PACR reduces PVR by $17.4\%$ and relieves controller saturation while preserving agility within valid limits, boosting DS by $+5.22$ and doubling SR. This confirms that an explicit feasibility boundary is essential for translating physical regularization into closed-loop driving gains.

\textbf{Contributions of physical constraint channels (\cref{tab:constraint_channel_ablation}).}
We perform a leave-one-out ablation by removing each demand--supply channel during training while evaluating across all four channels. \texttt{Full PACR} achieves the best driving performance and lowest overall PVR, confirming the effect of all four channels ($\mathrm{VR}_{a}, \mathrm{VR}_{j}, \mathrm{VR}_{\delta}, \mathrm{VR}_{\dot{\delta}}$). 
Notably, omitting steering-rate regularization (\texttt{w/o $\rho_{\dot\delta}$}) causes the sharpest degradation, dropping DS to $35.03$ and SR to $10.8\%$, while \texttt{w/o $\rho_\delta$} lowers DS to $39.62$. Because an extended wheelbase amplifies steering demands under sharp curvature changes, pure translational smoothing ($\rho_a, \rho_j$) cannot prevent actuator rate saturation and turn-in lag without explicit steering constraints. 
Furthermore, the channels exhibit asymmetric kinematic coupling: omitting $\rho_a$ still cuts $\mathrm{VR}_a$ from $76.5\%$ to $40.7\%$, since bounding higher-order jerk and steering inherently limit acceleration growth over finite horizons.

\section{Conclusion}
\label{sec:conclusion}
We presented \textbf{PACR}, a training-only, plug-and-play constraint regularizer that bridges the planning-to-execution gap in end-to-end autonomous driving with zero inference overhead. Grounded in a unified demand--supply formulation, PACR normalizes analytically reconstructed trajectory demands against vehicle--road capability limits into a shared feasibility boundary, selectively penalizing violations while preserving full driving agility within valid limits. Extensive evaluations on our physics-aware \textbf{Bench2Drive-PACR} benchmark and the real-world NAVSIM benchmark demonstrate that PACR reduces physical violations and relieves controller saturation, consistently improving tracking consistency and closed-loop driving performance across diverse vehicles and road-friction conditions.

Beyond empirical gains, our study offers two broader methodological insights. First, on the \emph{modeling} side, physical executability requires neither intrusive dynamics layers nor indiscriminate smoothing that sacrifices agility; instead, bounding predictions strictly at the capability frontier enables standard waypoint planners to internalize a generalizable motion prior that transfers zero-shot across embodiments and surfaces. Second, on the \emph{evaluation} side, task-level scores alone can mask infeasible plans behind saturated control, underscoring the need for full-chain diagnostics across planning, actuation, and tracking. Together, we hope these perspectives inspire future research to treat physical realizability as a foundational principle alongside geometric and semantic reasoning.

\section*{LLM Usage Statement}
We disclose the use of AI tools (LLM) during the preparation of this work. Specifically, these tools were utilized at the generation level: through interactive prompting followed by manual review and revision as well as implementing auxiliary code and evaluation scripts. Additionally, they were used at the assistance level to refine author-produced content across manuscript prose editing and restructuring, reviewer-style feedback on manuscript drafts, articulation of research claims and conclusions, experimental analysis, and visual/table presentation. All AI-generated or AI-assisted outputs: including text, citations, code, and experimental artifacts, underwent rigorous secondary verification, empirical validation, and editing by the human authors prior to inclusion in the manuscript. The authors take full responsibility for the accuracy, integrity, and originality of all scientific claims and content presented in this paper.
{
    \small
    \bibliographystyle{ieeenat_fullname}
    \bibliography{main}
}

\clearpage

\appendix
\setcounter{section}{0}
\setcounter{figure}{0}
\setcounter{table}{0}
\setcounter{equation}{0}
\setcounter{tocdepth}{2} %

\renewcommand{\thesection}{\Alph{section}}
\renewcommand{\thesubsection}{\Alph{section}.\arabic{subsection}}
\renewcommand{\thefigure}{S\arabic{figure}}
\renewcommand{\thetable}{S\arabic{table}}
\renewcommand{\theequation}{S\arabic{equation}}

\renewcommand{\theHsection}{supp.\Alph{section}}
\renewcommand{\theHsubsection}{supp.\Alph{section}.\arabic{subsection}}
\renewcommand{\theHfigure}{supp.S\arabic{figure}}
\renewcommand{\theHtable}{supp.S\arabic{table}}
\renewcommand{\theHequation}{supp.S\arabic{equation}}

\makeatletter
\let\orig@addtocontents\addtocontents
\renewcommand{\addtocontents}[2]{%
    \def\@tempa{#1}\def\@tempb{toc}%
    \ifx\@tempa\@tempb
        \orig@addtocontents{stoc}{#2}%
    \else
        \orig@addtocontents{#1}{#2}%
    \fi
}

\newcommand{\printsupptoc}{%
    {\large
    \setlength{\parskip}{2pt}%
     \let\orig@l@section\l@section
     \renewcommand*\l@section[2]{\vspace{-0.2em}\orig@l@section{##1}{##2}}%
     \@starttoc{stoc}}%
}

\let\orig@twocolumn\twocolumn
\renewcommand{\twocolumn}[1][]{%
    \orig@twocolumn[%
        \vbox to 0.88\textheight{%
            {#1\par}%
            \normalsize\normalfont
            \vfill %
            {\centering\Large\bfseries Table of Contents\par}%
            \vspace{0.6em}
            \noindent\rule{\textwidth}{0.8pt}\par
            \vspace{0.6em}
            \printsupptoc
            \vspace{0.5em}
            \noindent\rule{\textwidth}{0.8pt}\par
            \vfill %
        }%
    ]%
    \let\twocolumn\orig@twocolumn %
}
\makeatother
\maketitlesupplementary

\clearpage

\section{Implementation Details of PACR}
\label{sec:supp_impl_PACR}

In this section, we detail the continuous reference construction and its boundary condition analysis (\cref{sec:supp_reference_construction}), examine the parameter selection and computational efficiency of PACR (\cref{sec:supp_conditioning_sampling}), and specify the plug-and-play integration across baseline planners on Bench2Drive-PACR and NAVSIM \cite{navsim__cao2025pseudo} (\cref{sec:supp_integration}).

\subsection{Continuous Reference Construction}
\label{sec:supp_reference_construction}

\subsubsection{Linear Operator Reduction}
\label{sec:supp_linear_operator_reduction}

In general, constructing a continuous cubic spline from $P$ discrete waypoints $\mathbf P = [\mathbf p_0, \ldots, \mathbf p_{P-1}]^\top \in \mathbb R^{P\times 2}$ requires solving a boundary-constrained linear system for nodal second derivatives before evaluating piecewise polynomial segments (\cref{sec:reference_construction}). However, in common planning formulation, the horizon length $P$, uniform step size $\Delta t$, and evaluation timestamps $\mathcal T_s = \{\tau_m\}_{m=1}^{S} \subset \mathcal I$ are fixed for a given configuration. 

Because both the interior $\mathcal C^2$ continuity constraints and the not-a-knot boundary conditions depend exclusively on the temporal grid rather than the spatial coordinates of $\mathbf P$, the linear system solve and local polynomial differentiation can be algebraically folded offline. Consequently, evaluating the continuous reference derivatives over all $S$ sampling steps reduces strictly to constant linear projections of the predicted waypoints:
\begin{equation}
    \dot{\mathbf P}_s = \mathbf W_1 \mathbf P, \qquad
    \ddot{\mathbf P}_s = \mathbf W_2 \mathbf P, \qquad
    \dddot{\mathbf P}_s = \mathbf W_3 \mathbf P
    \label{eq:supp_linear_proj}
\end{equation}
where $\dot{\mathbf P}_s, \ddot{\mathbf P}_s, \dddot{\mathbf P}_s \in \mathbb R^{S\times 2}$ stack the evaluated derivatives across $\mathcal T_s$, and $\mathbf W_1, \mathbf W_2, \mathbf W_3 \in \mathbb R^{S\times P}$ are constant weight matrices precomputed once offline. During online training and evaluation, reconstructing kinematic derivatives requires only a single matrix multiplication per order without online linear system solving, while providing exact, noise-free analytical Jacobians ($\mathbf W_k^\top$) for gradient backpropagation.

\subsubsection{Boundary Condition Analysis}
\label{sec:supp_boundary_analysis}

\begin{table}[t]
    \centering
    \caption{Comparison of cubic spline boundary conditions across $12{,}110$ human ground-truth trajectories from NAVSIM \emph{navtest}. All metrics are reported at the 90th percentile.}
    \label{tab:supp_spline_selection}
    \vspace{\tabcapgap}
    \small
    \setlength{\tabcolsep}{10pt}
    \resizebox{1\linewidth}{!}{
    \begin{tabular}{lcc}
        \toprule
        Boundary Condition & Boundary Error ($\mathrm{cm}$) $\downarrow$ & Max Jerk ($\mathrm{m/s^3}$) $\downarrow$ \\
        \midrule
        Natural Cubic & 4.8 & 4.79 \\
        \textbf{Not-a-Knot Cubic} & \textbf{2.4} & \textbf{2.07} \\
        \bottomrule
    \end{tabular}
    }
    \vspace{\tabbottomgap}
\end{table}

To quantify how boundary conditions affect continuous reference construction (\cref{sec:reference_construction}), we compare not-a-knot and natural cubic splines across $12{,}110$ human expert trajectories from NAVSIM \emph{navtest} using two metrics reported at the 90th percentile:
\begin{itemize}
    \item \textbf{Boundary Error:} We hold out the near-boundary interior waypoints at $t_1$ and $t_{P-2}$ in turn, reconstruct the trajectory from the remaining waypoints, and measure the Euclidean position recovery error at the held-out node.
    \item \textbf{Max Jerk:} Fitting all $P$ waypoints over $\mathcal I$, we evaluate the peak jerk magnitude $\max_{m=1,\ldots,S} \sqrt{j_\parallel(\tau_m)^2 + j_\perp(\tau_m)^2}$ along each trajectory.
\end{itemize}

As shown in \cref{tab:supp_spline_selection}, forcing endpoint accelerations to zero in natural splines distorts the interpolated path near the window boundaries, doubling the 90th-percentile Boundary Error from $2.4\,\mathrm{cm}$ to $4.8\,\mathrm{cm}$. More critically, reconciling artificially zeroed endpoint accelerations with non-zero interior accelerations over a single time step $\Delta t$ induces severe acceleration gradients near $t_0$ and $t_{P-1}$. This elevates the 90th-percentile Max Jerk by $2.3\times$ from $2.07\,\mathrm{m/s^3}$ to $4.79\,\mathrm{m/s^3}$, approaching typical human driving comfort thresholds ($\sim 5.0\,\mathrm{m/s^3}$~\cite{de2023standards}) even on smooth expert demonstrations. Adopting not-a-knot boundary conditions eliminates these boundary-induced derivative artifacts, ensuring faithful physical demand reconstruction across the entire planning horizon.

\subsection{Parameter and Computational Efficiency}
\label{sec:supp_conditioning_sampling}

\begin{table}[t]
    \centering
    \caption{Violation rates across speed intervals on NAVSIM \emph{navtest} human ground-truth trajectories.}
    \label{tab:supp_eps_bins}
    \vspace{\tabcapgap}
    \footnotesize
    \setlength{\tabcolsep}{4pt}
    \renewcommand{\arraystretch}{1.08}
    \sisetup{detect-weight=true, mode=text}
    \resizebox{1\linewidth}{!}{
    \begin{tabular}{
          l
          S[table-format=2.1]
          S[table-format=2.2]
          S[table-format=1.2]
          S[table-format=1.2]
          S[table-format=2.2]
          S[table-format=2.2]
        }
        \toprule
        \multirow{2}{*}{Speed $v$ ($\mathrm{m/s}$)}
          & {\multirow{2}{*}{\shortstack{Sample\\Ratio (\%)}}}
          & {\multirow{2}{*}{PVR (\%) $\downarrow$}}
          & \multicolumn{2}{c}{Kinematic (\%)}
          & \multicolumn{2}{c}{Steering (\%)} \\
        \cmidrule(lr){4-5} \cmidrule(lr){6-7}
          & & 
          & {$\mathrm{VR}_{a}$ $\downarrow$} & {$\mathrm{VR}_{j}$ $\downarrow$}
          & {$\mathrm{VR}_{\delta}$ $\downarrow$} & {$\mathrm{VR}_{\dot\delta}$ $\downarrow$} \\
        \midrule
        $[0.0,\,0.25)$      &  5.2 & 99.66 & 0.00 &  2.86 & 97.01 & 26.94 \\
        $[0.25,\,0.5)$      &  1.4 & 90.62 & 0.00 &  0.00 & 58.91 & 78.58 \\
        $[0.5,\,1.0)$       &  3.2 & 51.18 & 0.00 &  0.00 & 11.20 & 48.46 \\
        $[1.0,\,1.5)$       &  3.8 & 14.33 & 0.00 &  0.00 &  1.17 & 13.39 \\
        $[1.5,\,2.0)$       &  4.2 &  2.11 & 0.00 &  0.00 &  0.15 &  1.95 \\
        \midrule
        $[2.0,\,2.5)$       &  4.7 &  0.33 & 0.00 &  0.00 &  0.01 &  0.32 \\
        $[2.5,\,3.0)$       &  5.5 &  0.04 & 0.00 &  0.00 &  0.00 &  0.04 \\
        $[3.0,\,4.0)$       & 12.8 &  0.13 & 0.00 &  0.13 &  0.00 &  0.00 \\
        $[4.0,\,6.0)$       & 23.6 &  0.12 & 0.02 &  0.12 &  0.00 &  0.00 \\
        $[6.0,\,\infty)$    & 35.6 &  0.19 & 0.00 &  0.19 &  0.00 &  0.00 \\
        \bottomrule
    \end{tabular}
    }
    \vspace{\tabbottomgap}
\end{table}

\begin{figure*}[t]
    \centering
    \includegraphics[width=1\linewidth]{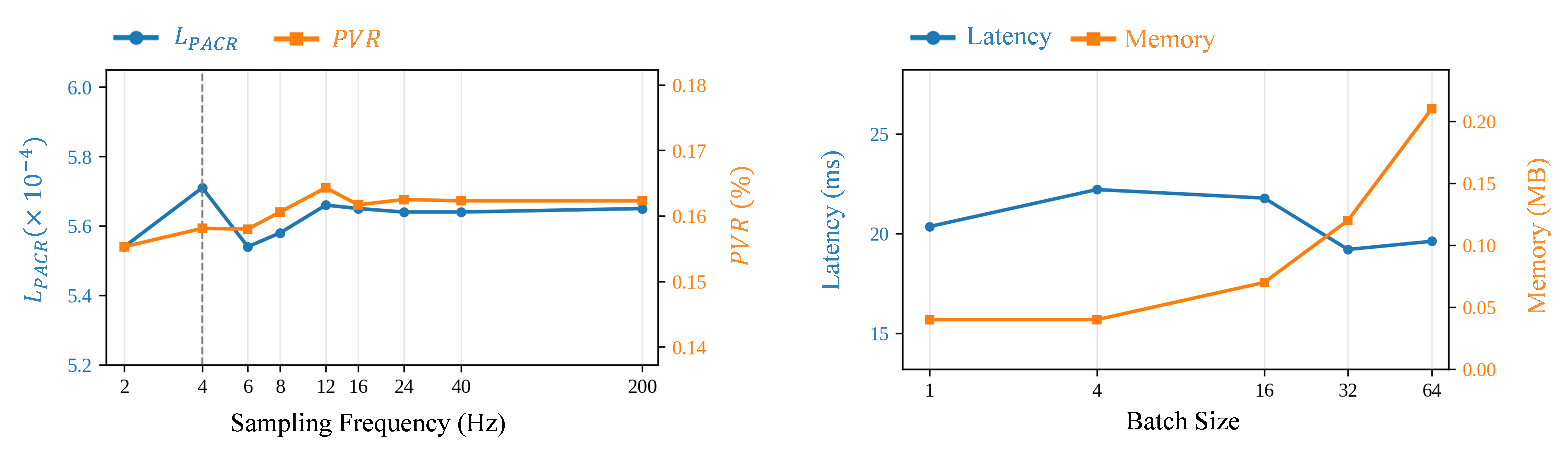}
    \vspace{\figcapgap}
    \caption{
    Sensitivity to sampling frequency and runtime overhead. \textbf{Left:} $\mathcal L_{\mathrm{PACR}}$ and PVR evaluated on \emph{navtest} ground-truth trajectories across sampling frequencies $f_s \in [2, 200]\,\mathrm{Hz}$ (dashed line indicates $f_s = 4\,\mathrm{Hz}$). \textbf{Right:} Computational latency and GPU memory footprint of PACR across varying batch sizes.
    }
    \label{fig:supp_sampling_efficiency}
    \vspace{\figbottomgap}
\end{figure*}

\subsubsection{Speed Threshold $\varepsilon$ and Sampling Resolution $S$}
\label{sec:supp_param_selection}

Evaluating physical tracking demands from continuous spline trajectories (\cref{sec:physical_construction,sec:constraint_regularization}) involves two parameters: the speed threshold $\varepsilon$ and the number of discrete sampling steps $S$.

\textbf{Speed threshold $\varepsilon$.} 
At near-standstill speeds, low kinetic energy keeps actual vehicle motion well within physical tire and actuator limits. However, whereas kinematic demands ($a_\parallel, a_\perp, j_\parallel, j_\perp$) are obtained via projections of spline derivatives, steering demands ($\delta, \dot\delta$) depend on path curvature $\kappa = a_\perp / v^2$ and its time derivative $\dot\kappa = (\dot a_\perp v - 2a_\perp a_\parallel)/v^3$. As $v \to 0$, the $v^{-2}$ and $v^{-3}$ denominators amplify minor coordinate fluctuations into spurious curvature spikes. \cref{tab:supp_eps_bins} reports the violation rates across speed intervals on NAVSIM \emph{navtest} human ground-truth trajectories: below $2.0\,\mathrm{m/s}$, kinematic violations ($\mathrm{VR}_a, \mathrm{VR}_j$) are nearly zero, confirming intrinsic low-speed feasibility, whereas apparent steering violations ($\mathrm{VR}_\delta, \mathrm{VR}_{\dot\delta}$) dominate due to numerical amplification. For speeds above $2.0\,\mathrm{m/s}$, which account for $82.2\%$ of all trajectory samples, steering violations vanish and PVR remains stable at $0.04\%\text{--}0.33\%$. Accordingly, we set $\varepsilon = 2.0\,\mathrm{m/s}$ and zero out demands when $v \leq \varepsilon$ to avoid ill-conditioned gradients without overlooking genuine violations.

\textbf{Sampling resolution $S$.} 
For a planning horizon of $P$ steps with time interval $\Delta t$, evaluating $\boldsymbol\rho(\tau_m;c)$ at a sampling frequency $f_s$ yields $S = f_s (P-1) \Delta t$ discrete evaluation points. Because cubic splines maintain smooth polynomial transitions between nodes without high-frequency oscillations, both $\mathcal L_{\mathrm{PACR}}$ and PVR remain stable across $f_s \in [2, 200]\,\mathrm{Hz}$, with $\mathcal L_{\mathrm{PACR}} \in [5.54, 5.71]\times 10^{-4}$ and PVR varying within $0.15\%\text{--}0.17\%$ (\cref{fig:supp_sampling_efficiency}, left). We set $f_s = 4\,\mathrm{Hz}$, resulting in $S = 4(P-1)\Delta t$.

\cref{tab:supp_param_summary} summarizes the parameter settings.

\begin{table}[t]
    \centering
    \caption{Summary of evaluation parameters for PACR.}
    \label{tab:supp_param_summary}
    \vspace{\tabcapgap}
    \small
    \setlength{\tabcolsep}{8pt}
    \resizebox{1\linewidth}{!}{
    \begin{tabular}{lcl}
        \toprule
        Parameter & Symbol & Value \\
        \midrule
        Speed threshold & $\varepsilon$ & $2.0\,\mathrm{m/s}$ \\
        Sampling resolution ($f_s = 4\,\mathrm{Hz}$) & $S$ & $4(P-1)\Delta t$ \\
        \bottomrule
    \end{tabular}
    }
    \vspace{\tabbottomgap}
\end{table}

\subsubsection{Runtime and Memory Overhead}
\label{sec:supp_runtime_overhead}

With the offline linear operator reduction (\cref{eq:supp_linear_proj}), online demand evaluation requires only matrix multiplications and element-wise tensor operations. As shown in \cref{fig:supp_sampling_efficiency} (right), across batch sizes from $1$ to $64$, PACR maintains a nearly constant execution latency of $\sim 20\,\mathrm{ms}$ and consumes less than $0.25\,\mathrm{MB}$ of GPU memory, introducing minimal overhead to end-to-end planner training.

\subsection{Baseline Integration of PACR}
\label{sec:supp_integration}

\subsubsection{Integration Across Baseline Planners}
\label{sec:supp_baseline_attachment}

\begin{table}[t]
    \centering
    \caption{
    Planner horizon and sampling settings for PACR integration across Bench2Drive-PACR and NAVSIM baselines.
    }
    \label{tab:supp_baseline_integration}
    \vspace{\tabcapgap}
    \small
    \setlength{\tabcolsep}{8pt}
    \resizebox{0.85\linewidth}{!}{
    \begin{tabular}{lccc}
        \toprule
        Planner & $P$ & $\Delta t$ ($\mathrm{s}$) & $S$ \\
        \midrule
        \multicolumn{4}{l}{\footnotesize\emph{Bench2Drive-PACR}} \\
        VAD~\cite{vad__jiang2023vad} & $6$ & $0.5$ & $10$ \\
        UniAD~\cite{uniad__hu2023planning} & $6$ & $0.5$ & $10$ \\
        DriveTransformer~\cite{drivetransformer__jia2025drivetransformer} & $5\times 6$ & $0.1$ & $5\times 10$ \\
        DiffAD~\cite{diffad__wang2025diffad} & $6$ & $0.5$ & $10$ \\
        \midrule
        \multicolumn{4}{l}{\footnotesize\emph{NAVSIM}} \\
        MeanFuser~\cite{meanfuser__wang2026meanfuser} & $8$ & $0.5$ & $14$ \\
        DrivoR~\cite{drivoR__kirby2026driving} & $8$ & $0.5$ & $14$ \\
        \bottomrule
    \end{tabular}
    }
    \vspace{\tabbottomgap}
\end{table}

To instantiate the joint training objective $\mathcal L = \mathcal L_{\mathrm{task}} + \lambda_{\mathrm{PACR}}\mathcal L_{\mathrm{PACR}}$ (\cref{eq:L_training}) across heterogeneous end-to-end architectures, we keep each baseline's native objective $\mathcal L_{\mathrm{task}}$ and official loss weights intact, and apply $\mathcal L_{\mathrm{PACR}}$ (with $\lambda_{\mathrm{PACR}} = 1.0$) to the predicted future trajectory $\mathbf P \in \mathbb R^{P\times 2}$ supervised by the planning head. \cref{tab:supp_baseline_integration} summarizes the temporal horizon and sampling settings across six baseline planners spanning Bench2Drive ($3.0\,\mathrm{s}$ horizon) and NAVSIM ($4.0\,\mathrm{s}$ horizon). Below, leaving the unchanged upstream perception, prediction, and latent generation losses implicit, we detail the trajectory extraction and the explicit formulation of the planning objective $\mathcal L$ for each model.

\textbf{VAD~\cite{vad__jiang2023vad}.} 
VAD queries vectorized scene representations to decode $6$ command-conditioned trajectory modes, where each mode predicts $P=6$ relative step displacements at $\Delta t = 0.5\,\mathrm{s}$. We select the trajectory branch corresponding to the ground-truth driving command and accumulate the predicted displacements via a prefix sum into future positions $\mathbf P \in \mathbb R^{6\times 2}$ ($t_i \in [0.5, 3.0]\,\mathrm{s}$), evaluating $\mathcal L_{\mathrm{PACR}}(\mathbf P)$ over $S = 10$ sampling steps. In VAD, the native planning objective $\mathcal L_{\mathrm{task}}$ on the target command branch combines an $\ell_1$ imitation regression loss $\mathcal L_{\mathrm{reg}}$ (weight $1.0$), a map lane-boundary distance loss $\mathcal L_{\mathrm{bound}}$ (weight $1.0$), an obstacle collision-avoidance loss $\mathcal L_{\mathrm{col}}$ (weight $1.0$), and a lane direction consistency loss $\mathcal L_{\mathrm{dir}}$ (weight $0.5$). The overall planning objective is formulated as:
\begin{equation}
\begin{aligned}
    \mathcal{L}_{\mathrm{VAD}} = \underbrace{1.0\,\mathcal{L}_{\mathrm{reg}} + 1.0\,\mathcal{L}_{\mathrm{bound}} + 1.0\,\mathcal{L}_{\mathrm{col}} + 0.5\,\mathcal{L}_{\mathrm{dir}}}_{\mathcal{L}_{\mathrm{task}}} \\ 
    + \lambda_{\mathrm{PACR}}\mathcal{L}_{\mathrm{PACR}}(\mathbf{P})
\end{aligned}
\label{eq:supp_loss_vad}
\end{equation}

\textbf{UniAD~\cite{uniad__hu2023planning}.} 
In its end-to-end planning stage, UniAD employs a single-mode plan query to attend to bird's-eye-view (BEV) features and decode $P=6$ cumulative future positions $\mathbf P \in \mathbb R^{6\times 2}$ at $\Delta t = 0.5\,\mathrm{s}$ ($t_i \in [0.5, 3.0]\,\mathrm{s}$), on which $\mathcal L_{\mathrm{PACR}}(\mathbf P)$ is evaluated with $S = 10$. Its native planning objective $\mathcal L_{\mathrm{task}}$ consists of a point-wise $\ell_2$ imitation loss $\mathcal L_{\mathrm{ADE}}$ (weight $1.0$) and a multi-margin collision-avoidance loss $\mathcal L_{\mathrm{col}}^{(\delta)}$ evaluated at safety distance thresholds $\delta \in \{0.0, 0.5, 1.0\}\,\mathrm{m}$ with weights $2.5$, $1.0$, and $0.25$, respectively. The joint planning objective is given by:
\begin{equation}
\begin{aligned}
    \mathcal L_{\mathrm{UniAD}} = \underbrace{1.0\,\mathcal L_{\mathrm{ADE}} + \sum_{\delta \in \{0.0, 0.5, 1.0\}} w_{\delta}\mathcal L_{\mathrm{col}}^{(\delta)}}_{\mathcal L_{\mathrm{task}}} \\
    + \lambda_{\mathrm{PACR}}\mathcal L_{\mathrm{PACR}}(\mathbf P)
    \label{eq:supp_loss_uniad}
\end{aligned}
\end{equation}

\textbf{DriveTransformer~\cite{drivetransformer__jia2025drivetransformer}.} 
DriveTransformer decodes ego trajectories through parallel distance-indexed ($20$ points at $1.0\,\mathrm{m}$ intervals) and time-indexed ($30$ points at $0.1\,\mathrm{s}$ intervals) branches. Its native planning objective $\mathcal L_{\mathrm{task}}$ applies deep supervision across all $D$ decoder layers, combining time-indexed $\ell_1$ regression $\mathcal L_{\ell_1}^{\mathrm{time},(d)}$ (weight $3.5$) and distance-indexed $\ell_1$ regression $\mathcal L_{\ell_1}^{\mathrm{dist},(d)}$ (weight $10.0$) at each layer $d$. Since physical demand reconstruction requires temporal parameterization and is intended to regularize the final planned output, we attach $\mathcal L_{\mathrm{PACR}}$ exclusively to the final decoder layer's time-indexed predictions $\hat{\mathbf P}_{\mathrm{raw}} = [\hat{\mathbf p}_0, \ldots, \hat{\mathbf p}_{29}]^\top \in \mathbb R^{30\times 2}$ ($t \in [0.1, 3.0]\,\mathrm{s}$). However, directly interpolating dense $10\,\mathrm{Hz}$ waypoints with cubic splines amplifies minor high-frequency coordinate jitter by $\mathcal O(\Delta t^{-2})$ and $\mathcal O(\Delta t^{-3})$ in second- and third-order derivatives (\cref{eq:supp_linear_proj}), distorting jerk and steering-rate demands. Therefore, we partition $\hat{\mathbf P}_{\mathrm{raw}}$ with a stride of $5$ into $5$ phase-shifted sub-trajectories:
\begin{equation}
\begin{aligned}
    \mathbf P^{(k)} = \big[\hat{\mathbf p}_{k},\, \hat{\mathbf p}_{k+5},\, \ldots,\, \hat{\mathbf p}_{k+25}\big]^\top \in \mathbb R^{6\times 2}, 
    \\
    \qquad k \in \{0, 1, 2, 3, 4\}
    \label{eq:supp_dt_strided}
\end{aligned}
\end{equation}
where each sub-trajectory $\mathbf P^{(k)}$ contains $P=6$ waypoints spaced at $\Delta t = 0.5\,\mathrm{s}$ starting at $t_0^{(k)} = 0.1(k+1)\,\mathrm{s}$, yielding $S = 10$ evaluation samples per phase ($5\times 10 = 50$ distinct sampling timestamps in total) while covering all $30$ predicted nodes without overlap. Averaging $\mathcal L_{\mathrm{PACR}}$ across the $5$ phase windows yields the complete planning objective:
\begin{equation}
\begin{aligned}
    \mathcal L_{\mathrm{DT}} = \underbrace{\sum_{d=1}^{D} \left( 3.5\,\mathcal L_{\ell_1}^{\mathrm{time},(d)} + 10.0\,\mathcal L_{\ell_1}^{\mathrm{dist},(d)} \right)}_{\mathcal L_{\mathrm{task}}} \\
    + \frac{\lambda_{\mathrm{PACR}}}{5}\sum_{k=0}^{4}\mathcal L_{\mathrm{PACR}}\big(\mathbf P^{(k)}\big)
    \label{eq:supp_loss_dt}
\end{aligned}
\end{equation}

\textbf{DiffAD~\cite{diffad__wang2025diffad}.} 
DiffAD encodes multi-task BEV representations into a latent world model and decodes planning trajectories via a transformer post-processing network using $7$ queries (corresponding to the current ego position at $t=0$ and $6$ future positions at $\Delta t = 0.5\,\mathrm{s}$). In the trajectory decoding branch, the native planning objective $\mathcal L_{\mathrm{task}}$ employs a point-wise mean squared error (MSE) regression loss $\mathcal L_{\mathrm{MSE}}$ (weight $1.0$) over the decoded trajectory. Excluding the initial $t=0$ node, we feed the $P=6$ future waypoints $\mathbf P \in \mathbb R^{6\times 2}$ ($t_i \in [0.5, 3.0]\,\mathrm{s}$) into $\mathcal L_{\mathrm{PACR}}(\mathbf P)$ with $S = 10$, yielding the joint planning objective:
\begin{equation}
    \mathcal L_{\mathrm{DiffAD}} = \underbrace{1.0\,\mathcal L_{\mathrm{MSE}}}_{\mathcal L_{\mathrm{task}}} + \lambda_{\mathrm{PACR}}\mathcal L_{\mathrm{PACR}}(\mathbf P)
    \label{eq:supp_loss_diffad}
\end{equation}

\textbf{MeanFuser~\cite{meanfuser__wang2026meanfuser}.} 
MeanFuser integrates a flow-matching trajectory generator (MeanFlow head) with an autoregressive refinement and fusion module (ARM head) to predict $P=8$ future ego poses at $\Delta t = 0.5\,\mathrm{s}$ over a $4.0\,\mathrm{s}$ horizon. We obtain the position sequence $\mathbf P \in \mathbb R^{8\times 2}$ ($t_i \in [0.5, 4.0]\,\mathrm{s}$) from the fused output and evaluate $\mathcal L_{\mathrm{PACR}}(\mathbf P)$ across $S = 14$ sampling steps. The native planning objective $\mathcal L_{\mathrm{task}}$ combines the flow-matching imitation loss $\mathcal L_{\mathrm{flow}}$ (weight $7.0$) and the ARM fusion trajectory regression loss $\mathcal L_{\mathrm{arm}}$ (weight $2.0$). The resulting planning objective is:
\begin{equation}
    \mathcal L_{\mathrm{MeanFuser}} = \underbrace{7.0\,\mathcal L_{\mathrm{flow}} + 2.0\,\mathcal L_{\mathrm{arm}}}_{\mathcal L_{\mathrm{task}}} + \lambda_{\mathrm{PACR}}\mathcal L_{\mathrm{PACR}}(\mathbf P)
    \label{eq:supp_loss_meanfuser}
\end{equation}

\textbf{DrivoR~\cite{drivoR__kirby2026driving}.} 
DrivoR adopts a proposal-and-refine paradigm that maintains $N=64$ candidate trajectory proposals and iteratively refines them across $L=5$ decoding stages, where each proposal predicts $P=8$ future poses at $\Delta t = 0.5\,\mathrm{s}$ ($t_i \in [0.5, 4.0]\,\mathrm{s}$). Its native planning objective $\mathcal L_{\mathrm{task}}$ sums a stage-wise winner-take-all $\ell_1$ imitation and diversity loss $\mathcal L_{\mathrm{traj}}$ (weight $1.0$) with a multi-channel PDM score prediction binary cross-entropy loss $\mathcal L_{\mathrm{score}}$ (weight $1.0$). Rather than regularizing only the winning mode, we apply $\mathcal L_{\mathrm{PACR}}$ across all $N=64$ proposals at every refinement stage $l \in \{1, \ldots, L\}$ so that the entire candidate pool is guided toward physical feasibility. Extracting the position sequence $\mathbf P^{(l,n)} \in \mathbb R^{8\times 2}$ for the $n$-th proposal at stage $l$ and evaluating $\mathcal L_{\mathrm{PACR}}\big(\mathbf P^{(l,n)}\big)$ over $S = 14$ samples, the overall planning objective is formulated as:
\begin{equation}
\begin{aligned}
    \mathcal L_{\mathrm{DrivoR}} = \underbrace{1.0\,\mathcal L_{\mathrm{traj}} + 1.0\,\mathcal L_{\mathrm{score}}}_{\mathcal L_{\mathrm{task}}} \\
    + \frac{\lambda_{\mathrm{PACR}}}{L \cdot N}\sum_{l=1}^{L}\sum_{n=1}^{N}\mathcal L_{\mathrm{PACR}}\big(\mathbf P^{(l,n)}\big)
    \label{eq:supp_loss_drivor}
\end{aligned}
\end{equation}

\subsubsection{Non-Selective Regularization Variant}
\label{sec:supp_non_selective}

In \cref{tab:constraint_regularization_ablation} (\cref{sec:ablation_studies}, Ablation Studies), we compare PACR against \texttt{+ Non-Selective Demand Reg.} to isolate the necessity of the explicit feasibility boundary at $\rho = 1$. Specifically, removing the boundary threshold $\max(0, \cdot - 1)$ in \cref{eq:L_phys} while keeping all other components identical yields the non-selective objective:
\begin{equation}
\mathcal L_{\mathrm{non\text{-}sel}} = \frac{1}{S}\sum_{m=1}^{S} \left[\max\!\big(\boldsymbol\rho(\tau_m; c_\star)\big)\right]^2
\label{eq:supp_non_selective}
\end{equation}
which directly replaces $\mathcal L_{\mathrm{PACR}}$ in the baseline integration formulations (\cref{sec:supp_baseline_attachment}) while keeping $\mathcal L_{\mathrm{task}}$, the regularization weight $\lambda_{\mathrm{PACR}} = 1.0$, and all trajectory sampling settings unchanged.

\section{Implementation Details of Bench2Drive-PACR}
\label{sec:supp_benchmark}

In this section, we provide implementation details for the \textbf{Bench2Drive-PACR} benchmark introduced in \cref{sec:benchmark}. Specifically, \cref{sec:supp_vehicle_road_configurations} elaborates on the instantiation of the vehicle--road configurations, including vehicle platform parameters, sensor mounting adaptation, and weather-coupled road friction. \cref{sec:supp_controllers} formulates the low-level vehicle control interface and specifies both the default PID controller and the Model Predictive Controller (MPC) variant implemented for diagnostic control analysis. Finally, \cref{sec:supp_ptr} details the evaluation protocols of the Plan Tracking Residual (PTR) across full closed-loop simulation in Bench2Drive-PACR and pseudo-simulation in NAVSIM~\cite{navsim__cao2025pseudo}.

\subsection{Vehicle--Road Configurations}
\label{sec:supp_vehicle_road_configurations}

\subsubsection{Vehicle platform parameters}
As summarized in \cref{tab:supp_vehicle_params}, the four evaluation platforms (\emph{Micro}, \emph{Passenger}, \emph{Performance}, and \emph{Van}) are instantiated using native vehicle blueprints in CARLA~\cite{dosovitskiy2017carla}. For each platform $V$, the wheelbase $L(V)$ is directly queried from the physical geometry of its CARLA blueprint. For the remaining vehicle-level parameters: including the understeer gradient $K_{\mathrm{us}}(V)$ in $\boldsymbol\theta_V$ and the physical capability limits $\big(\bar A_{\parallel}^{+}(V), \bar A_{\parallel}^{-}(V), \bar A_{\perp}(V), J_V, \Delta_V, \Omega_V\big)$, CARLA's physics engine does not expose direct query interfaces for vehicle-level capability ceilings. We therefore calibrate these parameters based on the physical capability envelopes of representative production vehicles in each category.

\begin{table*}[t]
    \centering
    \caption{Vehicle platform parameters in Bench2Drive-PACR.}
    \vspace{\tabcapgap}
    \label{tab:supp_vehicle_params}
    \small
    \setlength{\tabcolsep}{5pt}
    \resizebox{1\linewidth}{!}{
    \begin{tabular}{llcccccccc}
        \toprule
        \multirow{2.5}{*}{Platform $V$} & \multirow{2.5}{*}{CARLA Blueprint} & \multicolumn{2}{c}{Demand Mapping $\boldsymbol\theta_V$} & \multicolumn{6}{c}{Vehicle Supply Limits} \\
        \cmidrule(lr){3-4} \cmidrule(lr){5-10}
         & & $L(V)$ & $K_{\mathrm{us}}(V)$ & $\bar A_{\parallel}^{+}(V)$ & $\bar A_{\parallel}^{-}(V)$ & $\bar A_{\perp}(V)$ & $J_V$ & $\Delta_V$ & $\Omega_V$ \\
         & & $[\mathrm{m}]$ & $[\mathrm{rad/(m/s^2)}]$ & $[g\ (\mathrm{m/s^2})]$ & $[g\ (\mathrm{m/s^2})]$ & $[g\ (\mathrm{m/s^2})]$ & $[\mathrm{m/s^3}]$ & $[\mathrm{rad}]$ & $[\mathrm{rad/s}]$ \\
        \midrule
        \emph{Micro}       & \texttt{micro.microlino}     & 1.52 & 0.005 & 0.30 & 0.85 & 0.80  & 3.0  & 0.65 & 0.6 \\
        \emph{Passenger}   & \texttt{lincoln.mkz\_2020}   & 2.86 & 0.005 & 0.35 & 0.90 & 0.90  & 5.0  & 0.61 & 0.8 \\
        \emph{Performance} & \texttt{mercedes.coupe\_2020} & 2.83 & 0.000 & 0.80 & 1.00 & 1.10 & 10.0 & 0.60 & 1.2 \\
        \emph{Van}         & \texttt{mercedes.sprinter}   & 3.66 & 0.007 & 0.25 & 0.85 & 0.65  & 3.0  & 0.61 & 0.6 \\
        \bottomrule
    \end{tabular}
    }
    \vspace{\tabbottomgap}
\end{table*}

\subsubsection{Sensor mounting adaptation}
\begin{figure*}[t]
    \centering
    \includegraphics[width=1\linewidth]{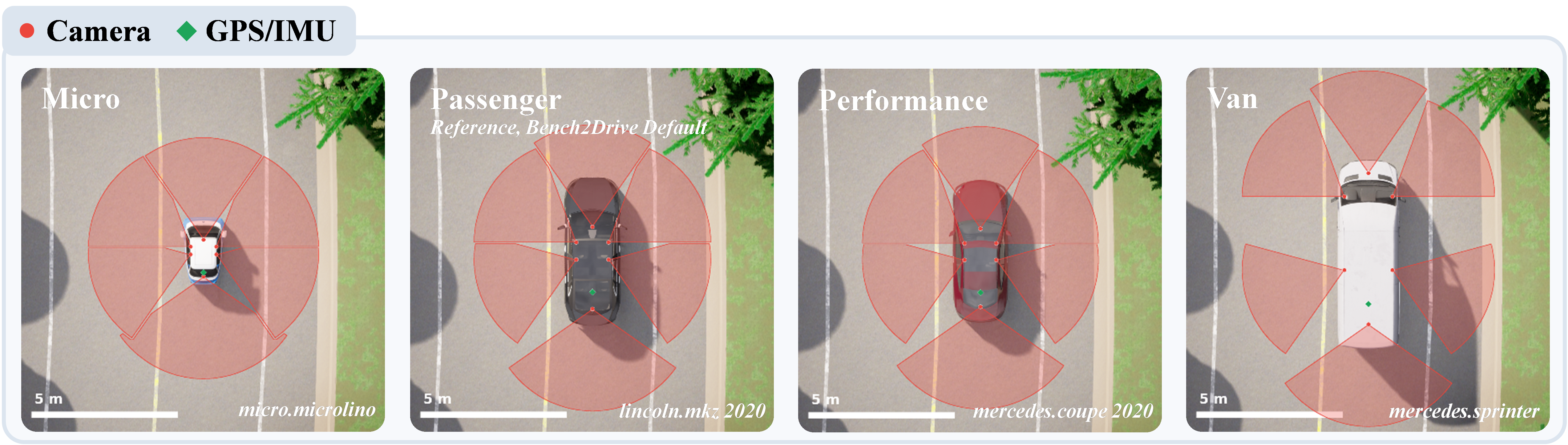}
    \vspace{\figcapgap}
    \caption{Illustration of sensor mounting adaptation across the four vehicle platforms.}
    \label{fig:supp_sensor_mounting}
    \vspace{\figbottomgap}
\end{figure*}

To evaluate planners across platforms with substantially different body dimensions while avoiding self-occlusion by the ego vehicle mesh, we adapt the mounting coordinates of the sensor suite proportionally to each vehicle's geometry while keeping all camera intrinsics, fields of view (FOV), and orientations identical to the default \emph{Passenger} (\texttt{mkz\_2020}) setup. Specifically, let $(x_{\mathrm{ref}}, y_{\mathrm{ref}}, z_{\mathrm{ref}})$ denote the default camera mounting coordinates on the reference \emph{Passenger} vehicle with wheelbase $L_{\mathrm{ref}}$ and body width $W_{\mathrm{ref}}$. For a target platform $V$ with wheelbase $L(V)$, width $W(V)$, and roof height $H_{\mathrm{roof}}(V)$, the adapted camera positions $(x', y', z'_{\mathrm{cam}})$ and the rear-axle-centered IMU/GPS position $(x'_{\mathrm{imu}}, y'_{\mathrm{imu}}, z'_{\mathrm{imu}})$ are derived as:
\begin{equation}
\begin{aligned}
    &x' = x_{\mathrm{ref}} \cdot \frac{L(V)}{L_{\mathrm{ref}}}, \qquad
    y' = y_{\mathrm{ref}} \cdot \frac{W(V)}{W_{\mathrm{ref}}}, \\
    &z'_{\mathrm{cam}} = H_{\mathrm{roof}}(V) + \Delta z_{\mathrm{roof}}, \\
    &(x'_{\mathrm{imu}},\, y'_{\mathrm{imu}},\, z'_{\mathrm{imu}}) = \left(-\frac{L(V)}{2},\, 0,\, 0\right)
\end{aligned}
\label{eq:supp_sensor_scaling}
\end{equation}
where $\Delta z_{\mathrm{roof}} = 0.106\,\mathrm{m}$ is the standard roof clearance offset (with $\Delta z_{\mathrm{roof}} = 0.40\,\mathrm{m}$ for the rear camera on the flat-roofed \emph{Van} to preserve rear visibility). The resulting sensor mounting layouts across the four platforms are illustrated in \cref{fig:supp_sensor_mounting}. 

\subsubsection{Weather-coupled road friction}
As shown in \cref{fig:benchmark_configuration}(b), the $220$ evaluation routes are grouped into five precipitation levels, each associated with a road-friction multiplier $\alpha(\mathcal R) \in \{1.00, 0.75, 0.62, 0.55, 0.35\}$ from \emph{Clear} to \emph{Heavy Rain}. In our demand--supply formulation (\cref{sec:demand_supply}), the effective road friction coefficient $\mu(\mathcal R)$ is instantiated by scaling CARLA's default dry-road friction coefficient $\mu_{\mathrm{dry}}$ with the corresponding weather multiplier:
\begin{equation}
    \mu(\mathcal R) = \alpha(\mathcal R) \cdot \mu_{\mathrm{dry}}
    \label{eq:supp_effective_mu}
\end{equation}
During closed-loop simulation in CARLA, the same multiplier $\alpha(\mathcal R)$ is simultaneously applied to scale the tire friction parameters of both the ego vehicle and surrounding background traffic.

\subsection{Downstream Tracking Controllers}
\label{sec:supp_controllers}

\subsubsection{Control Interface and Formulation}
\label{sec:supp_control_interface}

During closed-loop evaluation in CARLA~\cite{dosovitskiy2017carla}, vehicle dynamics are updated synchronously at $20\,\mathrm{Hz}$ ($\delta t = 0.05\,\mathrm{s}$). At each simulation tick, a downstream tracking controller $\mathcal K$ translates the planner's predicted waypoints $\mathbf P = [\mathbf p_0, \ldots, \mathbf p_{P-1}]^\top \in \mathbb R^{P\times 2}$ and current speed $v$ into a three-channel normalized actuation command:
\begin{equation}
\begin{aligned}
    \mathbf u = \mathcal K(\mathbf P, v) = \big[u_{\mathrm{steer}},\, u_{\mathrm{thr}},\, u_{\mathrm{brk}}\big]^\top, \\
    \begin{aligned}
        u_{\mathrm{steer}} &\in [-u_{\mathrm{steer}}^{\max},\, u_{\mathrm{steer}}^{\max}], \\
        u_{\mathrm{thr}} &\in [0,\, u_{\mathrm{thr}}^{\max}], \\
        u_{\mathrm{brk}} &\in [0,\, u_{\mathrm{brk}}^{\max}]
    \end{aligned}
    \label{eq:supp_control_interface}
\end{aligned}
\end{equation}
corresponding to front-wheel steering, throttle, and brake pedals, respectively. Across all configurations $c=(V,\mathcal R)$, $\mathcal K$ operates strictly on $(\mathbf P, v)$ without access to privileged environment states such as the road friction multiplier $\alpha(\mathcal R)$.

\subsubsection{Default PID Controller}
\label{sec:supp_pid_controller}

\begin{table}[t]
    \centering
    \caption{Default parameters of the baseline PID controller.}
    \label{tab:supp_pid_params}
    \vspace{\tabcapgap}
    \small
    \setlength{\tabcolsep}{6pt}
    \resizebox{1\linewidth}{!}{
    \begin{tabular}{lcl}
        \toprule
        Parameter & Symbol & Value \\
        \midrule
        Lateral PID gains \& window ($d_{\mathrm{aim}} = 4.0\,\mathrm{m}$) & $K_P^{\mathrm{lat}}, K_I^{\mathrm{lat}}, K_D^{\mathrm{lat}}, N_{\mathrm{lat}}$ & $0.75,\, 0.75,\, 0.30,\, 40$ \\
        Longitudinal PID gains \& window & $K_P^{\mathrm{lon}}, K_I^{\mathrm{lon}}, K_D^{\mathrm{lon}}, N_{\mathrm{lon}}$ & $5.0,\, 0.5,\, 1.0,\, 40$ \\
        Speed error cap / Braking thresholds & $\Delta v_{\max},\, v_{\mathrm{brk}},\, \gamma_{\mathrm{brk}}$ & $0.25\,\mathrm{m/s},\, 0.4\,\mathrm{m/s},\, 1.1$ \\
        Actuation caps (Steer / Throttle / Brake) & $u_{\mathrm{steer}}^{\max}, u_{\mathrm{thr}}^{\max}, u_{\mathrm{brk}}^{\max}$ & $1.0,\, 0.75,\, 1.0$ \\
        \bottomrule
    \end{tabular}
    }
    \vspace{\tabbottomgap}
\end{table}

Following the standard Bench2Drive protocol~\cite{bench2drive__jia2024bench2drive}, the default controller decouples lateral and longitudinal tracking using two discrete-time windowed PID loops (\cref{tab:supp_pid_params}). For a scalar tracking error $e_k$ at tick $k$, the PID response over an $N_w$-step sliding window is given by $\operatorname{PID}(e_k) = K_P e_k + \frac{K_I}{N_w}\sum_{i=0}^{N_w-1} e_{k-i} + K_D(e_k - e_{k-1})$. Specifically, the lateral loop tracks the normalized heading angle $e_k^{\mathrm{lat}}$ toward a lookahead aim point at distance $d_{\mathrm{aim}}$, while the longitudinal loop regulates the clipped speed error $e_k^{\mathrm{lon}} = \operatorname{clip}(v_{\mathrm{des}} - v,\, 0,\, \Delta v_{\max})$ relative to the mean planned speed $v_{\mathrm{des}}$:
\begin{equation}
\begin{aligned}
    u_{\mathrm{steer}} &= \operatorname{clip}\!\big(\operatorname{PID}(e_k^{\mathrm{lat}}), -u_{\mathrm{steer}}^{\max}, u_{\mathrm{steer}}^{\max}\big), \\
    (u_{\mathrm{thr}}, u_{\mathrm{brk}}) &= 
    \begin{cases}
        (0, u_{\mathrm{brk}}^{\max}), & \text{if } v_{\mathrm{des}} < v_{\mathrm{brk}} \lor v > \gamma_{\mathrm{brk}} v_{\mathrm{des}}, \\
        (\hat{u}_{\mathrm{thr}}, 0), & \text{otherwise}
    \end{cases}
\end{aligned}
\label{eq:supp_pid_law}
\end{equation}
where $\hat{u}_{\mathrm{thr}} = \operatorname{clip}(\operatorname{PID}(e_k^{\mathrm{lon}}), 0, u_{\mathrm{thr}}^{\max})$.

Because of this heuristic structure, the default PID controller is inherently prone to hitting its actuation caps even during mild, nominal driving: (i) \emph{binary braking} ($u_{\mathrm{brk}} \in \{0, 1.0\}$) forces full brake saturation whenever speed exceeds $v_{\mathrm{des}}$ by just $10\%$ ($\gamma_{\mathrm{brk}} = 1.1$); and (ii) \emph{high-gain proportional throttle} ($K_P^{\mathrm{lon}} = 5.0$) reaches the throttle cap whenever $v_{\mathrm{des}} - v \ge 0.15\,\mathrm{m/s}$.

\subsubsection{Model Predictive Controller (MPC)}
\label{sec:supp_mpc_controller}

\begin{table}[t]
    \centering
    \caption{Parameters of the Model Predictive Controller (MPC).}
    \label{tab:supp_mpc_params}
    \vspace{\tabcapgap}
    \small
    \setlength{\tabcolsep}{6pt}
    \resizebox{1\linewidth}{!}{
    \begin{tabular}{lcl}
        \toprule
        Parameter & Symbol & Value \\
        \midrule
        Horizon steps \& time step & $N_{\mathrm{mpc}},\, \delta t$ & $20$ ($1.0\,\mathrm{s}$),\, $0.05\,\mathrm{s}$ \\
        Tracking weights (Lateral / Speed / Progress) & $w_{ey},\, w_{dv},\, w_{xy}$ & $40.0,\, 20.0,\, 10.0$ \\
        Control rate weights (Steering / Accel.) & $w_{\Delta\delta},\, w_{\Delta a}$ & $100.0,\, 1.0$ \\
        Actuation caps (Steer / Throttle / Brake) & $u_{\mathrm{steer}}^{\max}, u_{\mathrm{thr}}^{\max}, u_{\mathrm{brk}}^{\max}$ & $0.80,\, 0.75,\, 0.30$ \\
        Normalized steering slew-rate limit & $\Delta u_{\mathrm{steer}}^{\max}$ & $0.10\,\mathrm{tick^{-1}}$ \\
        \bottomrule
    \end{tabular}
    }
    \vspace{\tabbottomgap}
\end{table}

To provide a smooth, model-based control baseline free from bang-bang heuristics, we also implement a Linear Time-Varying Model Predictive Controller (LTV-MPC) governed by the kinematic bicycle model \cite{mpc__falcone2007predictive} (\cref{tab:supp_mpc_params}). 

At each tick, $\mathbf P$ is resampled at $\delta t$ into an arc-length reference trajectory. Define the tracking error state $\mathbf x_j = [e_{y,j},\, e_{\psi,j},\, \Delta v_j,\, \Delta s_j]^\top$ (cross-track, heading, speed, and along-track progress errors) and physical control input $\tilde{\mathbf u}_j = [\delta_j,\, a_j]^\top$ (front-wheel steering angle and longitudinal acceleration). Linearizing the bicycle dynamics with wheelbase $L(V)$ around the current speed yields a convex quadratic program (QP) over horizon $N_{\mathrm{mpc}}$:
\begin{equation}
\begin{aligned}
    \min_{\{\mathbf x_j, \tilde{\mathbf u}_j\}} \quad & \sum_{j=1}^{N_{\mathrm{mpc}}} \mathbf x_j^\top \mathbf Q\,\mathbf x_j + \sum_{j=0}^{N_{\mathrm{mpc}}-1} \Delta\tilde{\mathbf u}_j^\top \mathbf R_{\Delta}\,\Delta\tilde{\mathbf u}_j \\
    \text{s.t.} \quad & \mathbf x_{j+1} = \mathbf A_j \mathbf x_j + \mathbf B_j \tilde{\mathbf u}_j + \mathbf c_j, \\
    & |\delta_j| \le u_{\mathrm{steer}}^{\max}\Delta_V, \qquad |\Delta\delta_j| \le \Delta u_{\mathrm{steer}}^{\max}\Delta_V, \\
    & -u_{\mathrm{brk}}^{\max}\bar A_{\parallel}^-(V) \le a_j \le u_{\mathrm{thr}}^{\max}\bar A_{\parallel}^+(V)
\end{aligned}
\label{eq:supp_mpc_qp}
\end{equation}
where
\begin{align*}
    \Delta\tilde{\mathbf u}_j &= \tilde{\mathbf u}_j - \tilde{\mathbf u}_{j-1}, \\
    \mathbf Q &= \operatorname{diag}(w_{ey}+w_{xy},\, 0,\, w_{dv},\, w_{xy}), \\
    \mathbf R_{\Delta} &= \operatorname{diag}(w_{\Delta\delta},\, w_{\Delta a})
\end{align*}
and $(\Delta_V, \bar A_{\parallel}^\pm(V))$ are the platform supply limits from \cref{tab:supp_vehicle_params}. Solving \cref{eq:supp_mpc_qp} yields the optimal initial physical command $(\delta_0^\star, a_0^\star)$, which is linearly normalized by $(\Delta_V, \bar A_{\parallel}^+(V), \bar A_{\parallel}^-(V))$ into continuous pedal commands $(u_{\mathrm{steer}}, u_{\mathrm{thr}}, u_{\mathrm{brk}})$, eliminating binary braking jumps and unbounded steering rates.

\subsection{Details of PTR Across Benchmarks}
\label{sec:supp_ptr}

While both Bench2Drive-PACR and NAVSIM evaluate the Plan Tracking Residual (PTR, \cref{sec:Physics-Aware Metrics}) as the Euclidean deviation between planned waypoints and realized vehicle positions, their specific evaluation protocols reflect the fundamental structural differences between full closed-loop simulation and log-replay pseudo-simulation.

\textbf{Closed-loop replanning consistency in Bench2Drive-PACR.}
In Bench2Drive-PACR, closed-loop evaluation operates synchronously at $20\,\mathrm{Hz}$, where the end-to-end planner updates its predicted trajectory $\mathbf P$ and the downstream controller issues actuation commands every $\delta t = 0.05\,\mathrm{s}$. Because the reference trajectory is continuously overwritten at $0.05\,\mathrm{s}$ intervals, evaluating tracking residuals at distant lookahead horizons would predominantly capture long-term scene-adaptive replanning drift rather than the physical trackability of the current plan. Consequently, we set the lookahead horizon to the first planned waypoint at $h = \Delta t = 0.5\,\mathrm{s}$, measuring the immediate closed-loop consistency between the predicted waypoint and the realized CARLA vehicle position $\mathbf p_n(t_n + 0.5\,\mathrm{s})$ evolved through $10$ closed-loop replanning and control steps.

\textbf{Pseudo-simulation trackability in NAVSIM.}
In contrast, NAVSIM~\cite{navsim__cao2025pseudo} conducts single-stage pseudo-simulation without reactive scene rollout or an online actuator control loop. Because NAVSIM does not involve a low-level controller issuing bounded pedal and steering commands (\cref{eq:supp_control_interface}), the Controller Saturation Rate (CSR) is not applicable and therefore omitted in \cref{tab:navsim_generalization}. For each evaluation scene, the planner outputs a single $4.0\,\mathrm{s}$ trajectory ($P=8$ poses at $\Delta t = 0.5\,\mathrm{s}$) without subsequent replanning. To obtain the realized positions for PTR, we follow NAVSIM's official simulation pipeline: the predicted poses are resampled onto a $0.1\,\mathrm{s}$ grid to derive kinematic reference profiles via least-squares inverse dynamics, and then tracked over the full $4.0\,\mathrm{s}$ horizon in a single pass using a deterministic Linear Quadratic Regulator (LQR) coupled with a kinematic bicycle model. Since the entire rollout tracks a single static plan without replanning intervention, PTR on NAVSIM is computed by averaging the position residuals across all $P=8$ lookahead nodes ($h \in \{0.5, 1.0, \ldots, 4.0\}\,\mathrm{s}$).

\section{Additional Quantitative Results}

In this section, we provide fine-grained metric breakdowns and extended ablation studies to complement the main experimental results in \cref{sec:experiments}. 
Specifically, \cref{sec:supp_b2d_results} expands the Bench2Drive-PACR evaluation across vehicle platforms (\cref{sec:supp_b2d_cross_vehicle_results}) and road-friction conditions (\cref{sec:supp_b2d_road_friction_results}) with complete official closed-loop metrics, multi-ability scenario metrics, and per-channel metrics of PVR and CSR. \cref{sec:supp_navsim_results} presents the full two-stage sub-metric breakdown and per-channel violation analysis on real-world NAVSIM~\cite{navsim__cao2025pseudo}. Finally, \cref{sec:supp_ablations} investigates the synergy between PACR and model-based tracking control (LTV-MPC), as well as the impact of training anchor $c_\star$ selection on cross-environment generalization.

\subsection{Results on Bench2Drive-PACR}
\label{sec:supp_b2d_results}

\begin{table*}[t]
    \centering
    \caption{
    Full Bench2Drive-PACR results across vehicle platforms. 
    (i) Closed-loop metrics: DS, SR, Eff.~=~Efficiency, Cmf.~=~Comfort. 
    (ii) Multi-ability metrics: Ovt.~=~Overtaking, Mrg.~=~Merging, EB~=~Emergency Braking, GW~=~Give~Way, TS~=~Traffic~Signs and their Mean.
    (iii) Our physics-aware metrics: Per-channel PVR violation rates, per-channel CSR saturation rates (Str./Thr./Brk.~=~steer/throttle/brake), and PTR. 
    DT$^\dagger$ denotes DriveTransformer \cite{drivetransformer__jia2025drivetransformer}.
    Shaded cells mark the relative improvement of \texttt{+ PACR} over each baseline (\textcolor{impgreen1}{\rule[-0.1em]{0.72em}{0.72em}} light green: $<10\%$; \textcolor{impgreen2}{\rule[-0.1em]{0.72em}{0.72em}} medium green: $10\%$--$30\%$; \textcolor{impgreen3}{\rule[-0.1em]{0.72em}{0.72em}} dark green: $>30\%$, with the \texttt{+ PACR} value in bold).
    }
    \label{tab:official_full_metrics}
    \vspace{\tabcapgap}
    \small
    \setlength{\tabcolsep}{3pt}
    \resizebox{\textwidth}{!}{
        \begin{tabular}{llcccc|cccccc|ccccc|cccc|c}
        \toprule
        Vehicle & Model
        & \multicolumn{4}{c}{Closed-loop Metrics}
        & \multicolumn{6}{c}{Multi-Ability Metrics}
        & \multicolumn{10}{c}{Physics-Aware Metrics} \\
        \cmidrule(lr){3-6} \cmidrule(lr){7-12} \cmidrule(lr){13-22}
        & & DS $\uparrow$ & SR $\uparrow$ & Eff. $\uparrow$ & Cmf. $\uparrow$
        & Ovt. $\uparrow$ & Mrg. $\uparrow$ & EB $\uparrow$ & GW $\uparrow$
        & TS $\uparrow$ & Mean $\uparrow$
        & VR$_a$ $\downarrow$ & VR$_j$ $\downarrow$ & VR$_\delta$ $\downarrow$ & VR$_{\dot\delta}$ $\downarrow$ & PVR $\downarrow$
        & Str. $\downarrow$ & Thr. $\downarrow$ & Brk. $\downarrow$ & CSR $\downarrow$ & PTR $\downarrow$ \\
        \midrule

        \multirow{8}{*}{Micro}
        & VAD \cite{vad__jiang2023vad}
        & \cellcolor{impgreen2} 38.95 & \cellcolor{impgreen3} 15.0 & \cellcolor{impgreen2} 129.95 & 63.01 & \cellcolor{impgreen3} 13.33 & \cellcolor{impgreen3} 13.75 & 21.67 & \cellcolor{impgreen3} 30.00 & \cellcolor{impgreen3} 16.84 & \cellcolor{impgreen3} 19.12 & \cellcolor{impgreen3} 6.34 & \cellcolor{impgreen3} 20.75 & 0.71 & \cellcolor{impgreen3} 5.30 & \cellcolor{impgreen3} 26.0 & \cellcolor{impgreen2} 0.33 & 76.14 & 5.52 & 82 & \cellcolor{impgreen1} 0.71 \\
        & \quad + PACR
        & \cellcolor{impgreen2} 49.75 & \cellcolor{impgreen3} \textbf{20.9} & \cellcolor{impgreen2} 146.13 & 54.84 & \cellcolor{impgreen3} \textbf{26.67} & \cellcolor{impgreen3} \textbf{18.75} & 21.67 & \cellcolor{impgreen3} \textbf{50.00} & \cellcolor{impgreen3} \textbf{41.05} & \cellcolor{impgreen3} \textbf{31.63} & \cellcolor{impgreen3} \textbf{2.20} & \cellcolor{impgreen3} \textbf{7.27} & 0.81 & \cellcolor{impgreen3} \textbf{2.52} & \cellcolor{impgreen3} \textbf{9.7} & \cellcolor{impgreen2} 0.25 & 77.25 & 6.82 & 83 & \cellcolor{impgreen1} 0.66 \\
        \addlinespace[2.5pt]

        & UniAD \cite{uniad__hu2023planning}
        & 52.12 & \cellcolor{impgreen1} 17.7 & \cellcolor{impgreen1} 129.12 & 38.29 & \cellcolor{impgreen3} 13.33 & \cellcolor{impgreen1} 18.75 & 23.33 & \cellcolor{impgreen3} 20.00 & \cellcolor{impgreen2} 37.89 & \cellcolor{impgreen2} 22.66 & \cellcolor{impgreen2} 12.27 & \cellcolor{impgreen3} 44.47 & \cellcolor{impgreen1} 0.85 & \cellcolor{impgreen3} 9.41 & \cellcolor{impgreen3} 50.8 & 0.25 & 70.80 & 3.82 & 75 & 0.49 \\
        & \quad + PACR
        & 51.36 & \cellcolor{impgreen1} 18.6 & \cellcolor{impgreen1} 130.17 & 37.50 & \cellcolor{impgreen3} \textbf{17.78} & \cellcolor{impgreen1} 20.00 & 20.00 & \cellcolor{impgreen3} \textbf{30.00} & \cellcolor{impgreen2} 42.11 & \cellcolor{impgreen2} 25.98 & \cellcolor{impgreen2} 10.01 & \cellcolor{impgreen3} \textbf{24.71} & \cellcolor{impgreen1} 0.82 & \cellcolor{impgreen3} \textbf{5.19} & \cellcolor{impgreen3} \textbf{29.3} & 0.26 & 71.96 & 3.94 & 75 & 0.49 \\
        \addlinespace[2.5pt]

        & DT$^\dagger$ \cite{drivetransformer__jia2025drivetransformer}
        & \cellcolor{impgreen1} 24.02 & \cellcolor{impgreen2} 3.2 & 141.01 & \cellcolor{impgreen1} 37.49 & \cellcolor{impgreen3} 0.00 & \cellcolor{impgreen3} 1.25 & 8.33 & 10.00 & 53.68 & 14.65 & 44.31 & \cellcolor{impgreen1} 94.46 & 12.09 & 46.76 & \cellcolor{impgreen1} 95.6 & \cellcolor{impgreen2} 0.82 & \cellcolor{impgreen1} 83.73 & 1.05 & \cellcolor{impgreen1} 85 & 1.64 \\
        & \quad + PACR
        & \cellcolor{impgreen1} 25.83 & \cellcolor{impgreen2} 4.1 & 138.34 & \cellcolor{impgreen1} 40.80 & \cellcolor{impgreen3} \textbf{2.22} & \cellcolor{impgreen3} \textbf{2.50} & 8.33 & 10.00 & 48.42 & 14.30 & 45.53 & \cellcolor{impgreen1} 93.24 & 12.82 & 47.53 & \cellcolor{impgreen1} 94.6 & \cellcolor{impgreen2} 0.62 & \cellcolor{impgreen1} 83.52 & 1.80 & \cellcolor{impgreen1} 84 & 1.64 \\
        \addlinespace[2.5pt]

        & DiffAD \cite{diffad__wang2025diffad}
        & \cellcolor{impgreen1} 68.09 & \cellcolor{impgreen1} 38.6 & 137.53 & \cellcolor{impgreen3} 11.86 & \cellcolor{impgreen2} 40.00 & \cellcolor{impgreen1} 35.00 & \cellcolor{impgreen2} 38.33 & 50.00 & \cellcolor{impgreen1} 52.63 & \cellcolor{impgreen1} 43.19 & \cellcolor{impgreen3} 60.38 & \cellcolor{impgreen2} 92.30 & \cellcolor{impgreen3} 3.58 & \cellcolor{impgreen3} 23.23 & \cellcolor{impgreen2} 95.3 & 0.32 & 79.47 & \cellcolor{impgreen1} 9.52 & 89 & \cellcolor{impgreen1} 2.18 \\
        & \quad + PACR
        & \cellcolor{impgreen1} 70.36 & \cellcolor{impgreen1} 42.3 & 133.75 & \cellcolor{impgreen3} \textbf{18.99} & \cellcolor{impgreen2} 44.44 & \cellcolor{impgreen1} 36.25 & \cellcolor{impgreen2} 46.67 & 50.00 & \cellcolor{impgreen1} 53.68 & \cellcolor{impgreen1} 46.21 & \cellcolor{impgreen3} \textbf{30.80} & \cellcolor{impgreen2} 72.71 & \cellcolor{impgreen3} \textbf{1.48} & \cellcolor{impgreen3} \textbf{11.20} & \cellcolor{impgreen2} 75.6 & 0.64 & 82.67 & \cellcolor{impgreen1} 8.88 & 90 & \cellcolor{impgreen1} 2.04 \\
        \midrule

        \multirow{8}{*}{Passenger}
        & VAD \cite{vad__jiang2023vad}
        & \cellcolor{impgreen2} 38.88 & \cellcolor{impgreen1} 15.9 & \cellcolor{impgreen1} 140.44 & 57.61 & \cellcolor{impgreen2} 17.78 & 10.00 & 26.67 & \cellcolor{impgreen3} 20.00 & \cellcolor{impgreen3} 17.89 & \cellcolor{impgreen3} 18.47 & \cellcolor{impgreen3} 5.29 & \cellcolor{impgreen3} 7.07 & 1.48 & \cellcolor{impgreen3} 4.27 & \cellcolor{impgreen3} 14.1 & \cellcolor{impgreen2} 0.22 & \cellcolor{impgreen1} 59.23 & 13.59 & 73 & \cellcolor{impgreen1} 0.63 \\
        & \quad + PACR
        & \cellcolor{impgreen2} 44.58 & \cellcolor{impgreen1} 16.8 & \cellcolor{impgreen1} 153.24 & 52.01 & \cellcolor{impgreen2} 22.22 & 7.50 & 26.67 & \cellcolor{impgreen3} \textbf{40.00} & \cellcolor{impgreen3} \textbf{37.89} & \cellcolor{impgreen3} \textbf{26.86} & \cellcolor{impgreen3} \textbf{2.06} & \cellcolor{impgreen3} \textbf{2.64} & 2.74 & \cellcolor{impgreen3} \textbf{2.09} & \cellcolor{impgreen3} \textbf{7.0} & \cellcolor{impgreen2} 0.16 & \cellcolor{impgreen1} 55.43 & 18.67 & 73 & \cellcolor{impgreen1} 0.58 \\
        \addlinespace[2.5pt]

        & UniAD \cite{uniad__hu2023planning}
        & \cellcolor{impgreen1} 43.72 & \cellcolor{impgreen1} 14.5 & \cellcolor{impgreen1} 131.00 & 45.46 & 13.33 & 15.00 & \cellcolor{impgreen3} 15.00 & 10.00 & \cellcolor{impgreen1} 33.68 & \cellcolor{impgreen1} 17.40 & \cellcolor{impgreen3} 9.19 & \cellcolor{impgreen3} 18.71 & \cellcolor{impgreen3} 1.71 & \cellcolor{impgreen3} 10.50 & \cellcolor{impgreen3} 28.2 & 0.04 & \cellcolor{impgreen1} 57.61 & 7.51 & \cellcolor{impgreen1} 65 & \cellcolor{impgreen1} 0.51 \\
        & \quad + PACR
        & \cellcolor{impgreen1} 47.82 & \cellcolor{impgreen1} 15.5 & \cellcolor{impgreen1} 131.78 & 39.80 & 13.33 & 12.50 & \cellcolor{impgreen3} \textbf{20.00} & 10.00 & \cellcolor{impgreen1} 34.74 & \cellcolor{impgreen1} 18.11 & \cellcolor{impgreen3} \textbf{6.42} & \cellcolor{impgreen3} \textbf{8.83} & \cellcolor{impgreen3} \textbf{1.05} & \cellcolor{impgreen3} \textbf{4.29} & \cellcolor{impgreen3} \textbf{13.0} & 0.16 & \cellcolor{impgreen1} 57.04 & 7.90 & \cellcolor{impgreen1} 64 & \cellcolor{impgreen1} 0.49 \\
        \addlinespace[2.5pt]

        & DT$^\dagger$ \cite{drivetransformer__jia2025drivetransformer}
        & \cellcolor{impgreen1} 59.71 & \cellcolor{impgreen1} 30.5 & \cellcolor{impgreen1} 167.10 & 20.16 & 31.11 & \cellcolor{impgreen2} 31.25 & 28.33 & 40.00 & 53.68 & 36.88 & 29.40 & \cellcolor{impgreen1} 78.60 & 7.38 & \cellcolor{impgreen1} 25.08 & \cellcolor{impgreen1} 82.3 & 0.00 & 61.07 & \cellcolor{impgreen2} 12.23 & \cellcolor{impgreen1} 73 & \cellcolor{impgreen1} 1.42 \\
        & \quad + PACR
        & \cellcolor{impgreen1} 60.65 & \cellcolor{impgreen1} 33.2 & \cellcolor{impgreen1} 173.24 & 18.84 & 28.89 & \cellcolor{impgreen2} 36.25 & 28.33 & 30.00 & 52.63 & 35.22 & 30.78 & \cellcolor{impgreen1} 76.99 & 7.71 & \cellcolor{impgreen1} 24.25 & \cellcolor{impgreen1} 81.5 & 0.02 & 61.10 & \cellcolor{impgreen2} 9.98 & \cellcolor{impgreen1} 70 & \cellcolor{impgreen1} 1.33 \\
        \addlinespace[2.5pt]

        & DiffAD \cite{diffad__wang2025diffad}
        & \cellcolor{impgreen1} 64.08 & \cellcolor{impgreen1} 29.5 & \cellcolor{impgreen1} 151.10 & 20.62 & 26.67 & \cellcolor{impgreen3} 22.50 & 40.00 & 40.00 & \cellcolor{impgreen2} 45.26 & \cellcolor{impgreen1} 34.89 & \cellcolor{impgreen3} 57.19 & \cellcolor{impgreen3} 83.81 & \cellcolor{impgreen3} 4.05 & \cellcolor{impgreen3} 18.93 & \cellcolor{impgreen3} 90.0 & 0.09 & 64.16 & 20.63 & \cellcolor{impgreen1} 85 & \cellcolor{impgreen1} 2.45 \\
        & \quad + PACR
        & \cellcolor{impgreen1} 64.99 & \cellcolor{impgreen1} 31.4 & \cellcolor{impgreen1} 159.80 & 14.92 & 22.22 & \cellcolor{impgreen3} \textbf{36.25} & 36.67 & 30.00 & \cellcolor{impgreen2} 52.63 & \cellcolor{impgreen1} 35.55 & \cellcolor{impgreen3} \textbf{26.84} & \cellcolor{impgreen3} \textbf{52.49} & \cellcolor{impgreen3} \textbf{1.82} & \cellcolor{impgreen3} \textbf{8.64} & \cellcolor{impgreen3} \textbf{58.0} & 0.39 & 64.41 & 21.01 & \cellcolor{impgreen1} 84 & \cellcolor{impgreen1} 2.35 \\
        \midrule

        \multirow{8}{*}{Performance}
        & VAD \cite{vad__jiang2023vad}
        & \cellcolor{impgreen1} 41.85 & \cellcolor{impgreen1} 18.2 & \cellcolor{impgreen1} 143.37 & 56.94 & \cellcolor{impgreen2} 22.22 & 11.25 & 30.00 & 20.00 & \cellcolor{impgreen3} 16.84 & \cellcolor{impgreen2} 20.06 & \cellcolor{impgreen3} 4.11 & \cellcolor{impgreen3} 1.53 & 0.66 & \cellcolor{impgreen3} 1.18 & \cellcolor{impgreen3} 6.7 & \cellcolor{impgreen3} 0.14 & \cellcolor{impgreen1} 57.35 & 12.72 & 70 & \cellcolor{impgreen2} 0.64 \\
        & \quad + PACR
        & \cellcolor{impgreen1} 44.53 & \cellcolor{impgreen1} 18.6 & \cellcolor{impgreen1} 156.64 & 49.71 & \cellcolor{impgreen2} 26.67 & 10.00 & 30.00 & 20.00 & \cellcolor{impgreen3} \textbf{41.05} & \cellcolor{impgreen2} 25.54 & \cellcolor{impgreen3} \textbf{2.03} & \cellcolor{impgreen3} \textbf{0.25} & 1.11 & \cellcolor{impgreen3} \textbf{0.37} & \cellcolor{impgreen3} \textbf{3.3} & \cellcolor{impgreen3} \textbf{0.07} & \cellcolor{impgreen1} 53.60 & 18.21 & 71 & \cellcolor{impgreen2} 0.55 \\
        \addlinespace[2.5pt]

        & UniAD \cite{uniad__hu2023planning}
        & \cellcolor{impgreen1} 44.92 & \cellcolor{impgreen2} 13.2 & \cellcolor{impgreen1} 132.30 & 46.05 & 13.33 & 12.50 & \cellcolor{impgreen3} 11.67 & \cellcolor{impgreen3} 20.00 & \cellcolor{impgreen2} 31.58 & \cellcolor{impgreen2} 17.82 & \cellcolor{impgreen2} 6.23 & \cellcolor{impgreen1} 5.12 & \cellcolor{impgreen1} 0.81 & \cellcolor{impgreen3} 3.50 & \cellcolor{impgreen2} 10.9 & 0.03 & 57.80 & 8.20 & 66 & \cellcolor{impgreen1} 0.50 \\
        & \quad + PACR
        & \cellcolor{impgreen1} 47.81 & \cellcolor{impgreen2} 15.0 & \cellcolor{impgreen1} 133.77 & 41.78 & 13.33 & 11.25 & \cellcolor{impgreen3} \textbf{20.00} & \cellcolor{impgreen3} \textbf{30.00} & \cellcolor{impgreen2} 35.79 & \cellcolor{impgreen2} 22.07 & \cellcolor{impgreen2} 5.08 & \cellcolor{impgreen1} 4.96 & \cellcolor{impgreen1} 0.78 & \cellcolor{impgreen3} \textbf{2.11} & \cellcolor{impgreen2} 8.2 & 0.08 & 58.28 & 8.66 & 66 & \cellcolor{impgreen1} 0.49 \\
        \addlinespace[2.5pt]

        & DT$^\dagger$ \cite{drivetransformer__jia2025drivetransformer}
        & \cellcolor{impgreen1} 61.16 & \cellcolor{impgreen1} 32.7 & \cellcolor{impgreen1} 165.69 & \cellcolor{impgreen2} 16.35 & 35.56 & 36.25 & \cellcolor{impgreen3} 26.67 & 30.00 & \cellcolor{impgreen2} 51.58 & 36.01 & 22.78 & 42.78 & \cellcolor{impgreen2} 5.40 & \cellcolor{impgreen1} 13.33 & 51.8 & 0.00 & 58.72 & \cellcolor{impgreen2} 10.97 & \cellcolor{impgreen1} 70 & \cellcolor{impgreen1} 1.41 \\
        & \quad + PACR
        & \cellcolor{impgreen1} 61.96 & \cellcolor{impgreen1} 33.6 & \cellcolor{impgreen1} 169.44 & \cellcolor{impgreen2} 18.64 & 31.11 & 33.75 & \cellcolor{impgreen3} \textbf{35.00} & 20.00 & \cellcolor{impgreen2} 56.84 & 35.34 & 23.54 & 43.91 & \cellcolor{impgreen2} 4.65 & \cellcolor{impgreen1} 12.26 & 53.5 & 0.00 & 58.85 & \cellcolor{impgreen2} 8.63 & \cellcolor{impgreen1} 66 & \cellcolor{impgreen1} 1.31 \\
        \addlinespace[2.5pt]

        & DiffAD \cite{diffad__wang2025diffad}
        & \cellcolor{impgreen1} 61.72 & \cellcolor{impgreen2} 25.0 & \cellcolor{impgreen1} 151.55 & 20.15 & \cellcolor{impgreen3} 17.78 & \cellcolor{impgreen3} 17.50 & 41.67 & 40.00 & \cellcolor{impgreen2} 44.21 & \cellcolor{impgreen1} 32.23 & \cellcolor{impgreen3} 46.11 & \cellcolor{impgreen3} 68.75 & \cellcolor{impgreen3} 3.01 & \cellcolor{impgreen3} 11.89 & \cellcolor{impgreen3} 75.5 & 0.11 & 62.36 & \cellcolor{impgreen1} 21.43 & 84 & \cellcolor{impgreen1} 2.45 \\
        & \quad + PACR
        & \cellcolor{impgreen1} 62.25 & \cellcolor{impgreen2} 29.5 & \cellcolor{impgreen1} 158.91 & 16.14 & \cellcolor{impgreen3} \textbf{26.67} & \cellcolor{impgreen3} \textbf{32.50} & 31.67 & 30.00 & \cellcolor{impgreen2} 51.58 & \cellcolor{impgreen1} 34.48 & \cellcolor{impgreen3} \textbf{19.78} & \cellcolor{impgreen3} \textbf{29.13} & \cellcolor{impgreen3} \textbf{1.41} & \cellcolor{impgreen3} \textbf{4.69} & \cellcolor{impgreen3} \textbf{36.0} & 0.40 & 64.01 & \cellcolor{impgreen1} 21.17 & 84 & \cellcolor{impgreen1} 2.38 \\
        \midrule

        \multirow{8}{*}{Van}
        & VAD \cite{vad__jiang2023vad}
        & \cellcolor{impgreen3} 27.50 & \cellcolor{impgreen3} 6.8 & \cellcolor{impgreen2} 120.98 & 61.98 & 6.67 & 6.25 & \cellcolor{impgreen3} 5.00 & \cellcolor{impgreen3} 30.00 & \cellcolor{impgreen3} 14.74 & \cellcolor{impgreen3} 12.53 & \cellcolor{impgreen3} 14.15 & \cellcolor{impgreen3} 18.25 & 2.17 & \cellcolor{impgreen3} 8.27 & \cellcolor{impgreen3} 32.5 & 0.18 & \cellcolor{impgreen1} 60.24 & 10.44 & 71 & \cellcolor{impgreen2} 0.55 \\
        & \quad + PACR
        & \cellcolor{impgreen3} \textbf{37.64} & \cellcolor{impgreen3} \textbf{10.0} & \cellcolor{impgreen2} 148.12 & 52.64 & 6.67 & 5.00 & \cellcolor{impgreen3} \textbf{10.00} & \cellcolor{impgreen3} \textbf{40.00} & \cellcolor{impgreen3} \textbf{40.00} & \cellcolor{impgreen3} \textbf{20.33} & \cellcolor{impgreen3} \textbf{4.86} & \cellcolor{impgreen3} \textbf{4.13} & 2.27 & \cellcolor{impgreen3} \textbf{3.66} & \cellcolor{impgreen3} \textbf{13.2} & 0.21 & \cellcolor{impgreen1} 57.09 & 14.63 & 71 & \cellcolor{impgreen2} 0.47 \\
        \addlinespace[2.5pt]

        & UniAD \cite{uniad__hu2023planning}
        & \cellcolor{impgreen1} 37.53 & \cellcolor{impgreen2} 9.5 & \cellcolor{impgreen1} 120.51 & 51.43 & 15.56 & \cellcolor{impgreen3} 7.50 & \cellcolor{impgreen3} 10.00 & \cellcolor{impgreen3} 0.00 & 23.16 & \cellcolor{impgreen3} 11.24 & \cellcolor{impgreen2} 14.64 & \cellcolor{impgreen3} 41.02 & \cellcolor{impgreen2} 1.76 & \cellcolor{impgreen3} 20.04 & \cellcolor{impgreen3} 56.2 & 0.02 & \cellcolor{impgreen1} 53.37 & 10.55 & \cellcolor{impgreen1} 64 & 0.47 \\
        & \quad + PACR
        & \cellcolor{impgreen1} 40.00 & \cellcolor{impgreen2} 10.9 & \cellcolor{impgreen1} 122.81 & 49.20 & 6.67 & \cellcolor{impgreen3} \textbf{10.00} & \cellcolor{impgreen3} \textbf{13.33} & \cellcolor{impgreen3} \textbf{20.00} & 23.16 & \cellcolor{impgreen3} \textbf{14.63} & \cellcolor{impgreen2} 11.87 & \cellcolor{impgreen3} \textbf{17.08} & \cellcolor{impgreen2} 1.32 & \cellcolor{impgreen3} \textbf{6.38} & \cellcolor{impgreen3} \textbf{26.4} & 0.02 & \cellcolor{impgreen1} 51.53 & 12.58 & \cellcolor{impgreen1} 63 & 0.48 \\
        \addlinespace[2.5pt]

        & DT$^\dagger$ \cite{drivetransformer__jia2025drivetransformer}
        & \cellcolor{impgreen1} 45.80 & \cellcolor{impgreen1} 18.2 & \cellcolor{impgreen1} 162.69 & 27.70 & \cellcolor{impgreen3} 20.00 & 23.75 & \cellcolor{impgreen3} 8.33 & 10.00 & \cellcolor{impgreen1} 40.00 & \cellcolor{impgreen1} 20.42 & 36.61 & 90.76 & \cellcolor{impgreen1} 7.87 & \cellcolor{impgreen1} 39.60 & \cellcolor{impgreen1} 94.5 & 0.00 & \cellcolor{impgreen1} 58.01 & \cellcolor{impgreen3} 4.01 & \cellcolor{impgreen1} 62 & \cellcolor{impgreen1} 1.39 \\
        & \quad + PACR
        & \cellcolor{impgreen1} 46.55 & \cellcolor{impgreen1} 19.5 & \cellcolor{impgreen1} 163.35 & 26.83 & \cellcolor{impgreen3} \textbf{26.67} & 22.50 & \cellcolor{impgreen3} \textbf{11.67} & 10.00 & \cellcolor{impgreen1} 41.05 & \cellcolor{impgreen1} 22.38 & 38.97 & 91.63 & \cellcolor{impgreen1} 7.81 & \cellcolor{impgreen1} 36.30 & \cellcolor{impgreen1} 93.3 & 0.00 & \cellcolor{impgreen1} 56.30 & \cellcolor{impgreen3} \textbf{2.44} & \cellcolor{impgreen1} 58 & \cellcolor{impgreen1} 1.31 \\
        \addlinespace[2.5pt]

        & DiffAD \cite{diffad__wang2025diffad}
        & \cellcolor{impgreen2} 38.11 & \cellcolor{impgreen3} 8.2 & \cellcolor{impgreen2} 116.62 & 50.79 & \cellcolor{impgreen3} 4.44 & \cellcolor{impgreen3} 6.25 & \cellcolor{impgreen3} 8.33 & \cellcolor{impgreen3} 0.00 & \cellcolor{impgreen3} 33.68 & \cellcolor{impgreen3} 10.54 & \cellcolor{impgreen3} 76.50 & \cellcolor{impgreen2} 97.22 & \cellcolor{impgreen3} 9.91 & \cellcolor{impgreen3} 41.18 & \cellcolor{impgreen2} 98.8 & \cellcolor{impgreen3} 0.10 & 59.43 & \cellcolor{impgreen3} 34.69 & \cellcolor{impgreen1} 94 & \cellcolor{impgreen1} 2.18 \\
        & \quad + PACR
        & \cellcolor{impgreen2} 43.33 & \cellcolor{impgreen3} \textbf{16.4} & \cellcolor{impgreen2} 139.71 & 27.66 & \cellcolor{impgreen3} \textbf{6.67} & \cellcolor{impgreen3} \textbf{20.00} & \cellcolor{impgreen3} \textbf{11.67} & \cellcolor{impgreen3} \textbf{20.00} & \cellcolor{impgreen3} \textbf{51.58} & \cellcolor{impgreen3} \textbf{21.98} & \cellcolor{impgreen3} \textbf{40.69} & \cellcolor{impgreen2} 77.68 & \cellcolor{impgreen3} \textbf{6.69} & \cellcolor{impgreen3} \textbf{24.41} & \cellcolor{impgreen2} 81.6 & \cellcolor{impgreen3} \textbf{0.05} & 66.15 & \cellcolor{impgreen3} \textbf{22.93} & \cellcolor{impgreen1} 88 & \cellcolor{impgreen1} 2.09 \\
        \bottomrule
    \end{tabular}
    }
    \vspace{\tabbottomgap}
\end{table*}

\begin{table*}[t]
    \centering
    \caption{
    Full Bench2Drive-PACR results of DiffAD \cite{diffad__wang2025diffad} across vehicle platforms and road-friction conditions, with the same column definitions as \cref{tab:official_full_metrics}. Rows are grouped by road-friction condition (group header at each rule; \textit{Light / Light-Mod.\ Rain} merges the two light-rain buckets). 
    Shaded cells mark the relative improvement of \texttt{+ PACR} over each baseline. Color coding follows \cref{tab:official_full_metrics}.
    }
    \label{tab:weather_full_metrics}
    \vspace{\tabcapgap}
    \small
    \setlength{\tabcolsep}{3pt}
    \resizebox{\textwidth}{!}{
    \begin{tabular}{llcccc|cccccc|ccccc|cccc|c}
        \toprule
        Vehicle & Model
        & \multicolumn{4}{c}{Closed-loop Metrics}
        & \multicolumn{6}{c}{Multi-Ability Metrics}
        & \multicolumn{10}{c}{Physics-Aware Metrics $\downarrow$} \\
        \cmidrule(lr){3-6} \cmidrule(lr){7-12} \cmidrule(lr){13-22}
        & & DS $\uparrow$ & SR $\uparrow$ & Eff. $\uparrow$ & Cmf. $\uparrow$
        & Ovt. $\uparrow$ & Mrg. $\uparrow$ & EB $\uparrow$ & GW $\uparrow$
        & TS $\uparrow$ & Mean $\uparrow$
        & VR$_a$ $\downarrow$ & VR$_j$ $\downarrow$ & VR$_\delta$ $\downarrow$ & VR$_{\dot\delta}$ $\downarrow$ & PVR $\downarrow$
        & Str. $\downarrow$ & Thr. $\downarrow$ & Brk. $\downarrow$ & CSR $\downarrow$ & PTR $\downarrow$ \\
        \midrule

        \multicolumn{22}{l}{\footnotesize\emph{Clear}} \\

        & Micro
        & \cellcolor{impgreen1} 68.49 & \cellcolor{impgreen1} 39.8 & 142.57 & \cellcolor{impgreen3} 12.26 & 43.48 & 35.56 & \cellcolor{impgreen3} 41.38 & 33.33 & 57.14 & \cellcolor{impgreen1} 42.18 & \cellcolor{impgreen3} 54.81 & \cellcolor{impgreen2} 92.30 & \cellcolor{impgreen3} 3.58 & \cellcolor{impgreen3} 23.38 & \cellcolor{impgreen2} 95.2 & 0.32 & 80.90 & \cellcolor{impgreen1} 8.87 & 90 & \cellcolor{impgreen1} 2.20 \\
        & \quad + PACR
        & \cellcolor{impgreen1} 70.41 & \cellcolor{impgreen1} 42.5 & 138.49 & \cellcolor{impgreen3} \textbf{16.90} & 43.48 & 35.56 & \cellcolor{impgreen3} \textbf{55.17} & 33.33 & 53.06 & \cellcolor{impgreen1} 44.12 & \cellcolor{impgreen3} \textbf{27.46} & \cellcolor{impgreen2} 73.42 & \cellcolor{impgreen3} \textbf{1.48} & \cellcolor{impgreen3} \textbf{11.54} & \cellcolor{impgreen2} 75.9 & 0.53 & 84.13 & \cellcolor{impgreen1} 8.12 & 91 & \cellcolor{impgreen1} 2.05 \\
        \addlinespace[2.5pt]

        & Passenger
        & \cellcolor{impgreen1} 63.66 & \cellcolor{impgreen2} 31.0 & \cellcolor{impgreen1} 156.65 & 20.45 & 26.09 & \cellcolor{impgreen3} 26.67 & 48.28 & 33.33 & \cellcolor{impgreen1} 51.02 & \cellcolor{impgreen1} 37.08 & \cellcolor{impgreen3} 51.08 & \cellcolor{impgreen3} 83.92 & \cellcolor{impgreen3} 3.97 & \cellcolor{impgreen3} 19.22 & \cellcolor{impgreen3} 89.5 & 0.10 & 64.75 & 19.67 & 84 & \cellcolor{impgreen1} 2.50 \\
        & \quad + PACR
        & \cellcolor{impgreen1} 68.14 & \cellcolor{impgreen2} 34.5 & \cellcolor{impgreen1} 163.05 & 13.72 & 26.09 & \cellcolor{impgreen3} \textbf{35.56} & 48.28 & 33.33 & \cellcolor{impgreen1} 55.10 & \cellcolor{impgreen1} 39.67 & \cellcolor{impgreen3} \textbf{22.47} & \cellcolor{impgreen3} \textbf{53.26} & \cellcolor{impgreen3} \textbf{1.91} & \cellcolor{impgreen3} \textbf{9.05} & \cellcolor{impgreen3} \textbf{57.3} & 0.36 & 65.28 & 20.75 & 85 & \cellcolor{impgreen1} 2.38 \\
        \addlinespace[2.5pt]

        & Performance
        & \cellcolor{impgreen1} 61.04 & \cellcolor{impgreen2} 25.7 & \cellcolor{impgreen1} 153.88 & 17.73 & \cellcolor{impgreen3} 17.39 & \cellcolor{impgreen3} 17.78 & 51.72 & 33.33 & \cellcolor{impgreen2} 46.94 & \cellcolor{impgreen2} 33.43 & \cellcolor{impgreen3} 32.13 & \cellcolor{impgreen3} 68.38 & \cellcolor{impgreen3} 2.99 & \cellcolor{impgreen3} 11.73 & \cellcolor{impgreen3} 70.7 & 0.07 & 63.07 & \cellcolor{impgreen1} 21.10 & 84 & \cellcolor{impgreen1} 2.49 \\
        & \quad + PACR
        & \cellcolor{impgreen1} 64.93 & \cellcolor{impgreen2} 31.9 & \cellcolor{impgreen1} 165.87 & 13.25 & \cellcolor{impgreen3} \textbf{34.78} & \cellcolor{impgreen3} \textbf{31.11} & 37.93 & 33.33 & \cellcolor{impgreen2} 55.10 & \cellcolor{impgreen2} 38.45 & \cellcolor{impgreen3} \textbf{10.40} & \cellcolor{impgreen3} \textbf{29.52} & \cellcolor{impgreen3} \textbf{1.47} & \cellcolor{impgreen3} \textbf{4.68} & \cellcolor{impgreen3} \textbf{31.1} & 0.36 & 63.95 & \cellcolor{impgreen1} 20.91 & 84 & \cellcolor{impgreen1} 2.40 \\
        \addlinespace[2.5pt]

        & Van
        & \cellcolor{impgreen2} 37.63 & \cellcolor{impgreen3} 8.0 & \cellcolor{impgreen2} 115.01 & 48.46 & 8.70 & \cellcolor{impgreen3} 4.44 & \cellcolor{impgreen3} 10.34 & \cellcolor{impgreen3} 0.00 & \cellcolor{impgreen3} 34.69 & \cellcolor{impgreen3} 11.64 & \cellcolor{impgreen3} 71.53 & \cellcolor{impgreen2} 97.32 & \cellcolor{impgreen3} 9.97 & \cellcolor{impgreen3} 41.60 & \cellcolor{impgreen2} 98.8 & \cellcolor{impgreen3} 0.16 & 59.14 & \cellcolor{impgreen3} 35.34 & \cellcolor{impgreen1} 94 & \cellcolor{impgreen1} 2.22 \\
        & \quad + PACR
        & \cellcolor{impgreen2} 45.65 & \cellcolor{impgreen3} \textbf{18.6} & \cellcolor{impgreen2} 143.33 & 25.10 & 8.70 & \cellcolor{impgreen3} \textbf{22.22} & \cellcolor{impgreen3} \textbf{13.79} & \cellcolor{impgreen3} \textbf{33.33} & \cellcolor{impgreen3} \textbf{57.14} & \cellcolor{impgreen3} \textbf{27.04} & \cellcolor{impgreen3} \textbf{35.37} & \cellcolor{impgreen2} 78.27 & \cellcolor{impgreen3} \textbf{6.83} & \cellcolor{impgreen3} \textbf{24.71} & \cellcolor{impgreen2} 81.7 & \cellcolor{impgreen3} \textbf{0.04} & 67.28 & \cellcolor{impgreen3} \textbf{22.24} & \cellcolor{impgreen1} 89 & \cellcolor{impgreen1} 2.13 \\
        \midrule

        \multicolumn{22}{l}{\footnotesize\emph{Light / Light-Mod. Rain}} \\

        & Micro
        & \cellcolor{impgreen1} 76.76 & \cellcolor{impgreen3} 50.0 & \cellcolor{impgreen1} 121.47 & \cellcolor{impgreen3} 4.00 & \cellcolor{impgreen3} 33.33 & \cellcolor{impgreen3} 50.00 & \cellcolor{impgreen2} 57.14 & 100.00 & \cellcolor{impgreen3} 33.33 & \cellcolor{impgreen3} 54.76 & \cellcolor{impgreen3} 58.91 & \cellcolor{impgreen2} 90.55 & \cellcolor{impgreen3} 2.44 & \cellcolor{impgreen3} 18.67 & \cellcolor{impgreen2} 93.9 & 0.54 & 78.08 & \cellcolor{impgreen2} 10.65 & 89 & \cellcolor{impgreen1} 2.21 \\
        & \quad + PACR
        & \cellcolor{impgreen1} 84.11 & \cellcolor{impgreen3} \textbf{66.7} & \cellcolor{impgreen1} 122.06 & \cellcolor{impgreen3} \textbf{11.80} & \cellcolor{impgreen3} \textbf{66.67} & \cellcolor{impgreen3} \textbf{66.67} & \cellcolor{impgreen2} 71.43 & 100.00 & \cellcolor{impgreen3} \textbf{66.67} & \cellcolor{impgreen3} \textbf{74.29} & \cellcolor{impgreen3} \textbf{24.47} & \cellcolor{impgreen2} 67.89 & \cellcolor{impgreen3} \textbf{1.02} & \cellcolor{impgreen3} \textbf{7.77} & \cellcolor{impgreen2} 69.8 & 0.85 & 81.50 & \cellcolor{impgreen2} 9.23 & 90 & \cellcolor{impgreen1} 2.12 \\
        \addlinespace[2.5pt]

        & Passenger
        & \cellcolor{impgreen2} 63.21 & \cellcolor{impgreen3} 33.3 & \cellcolor{impgreen1} 138.31 & 22.84 & 66.67 & \cellcolor{impgreen3} 33.33 & \cellcolor{impgreen3} 28.57 & \cellcolor{impgreen3} 0.00 & 16.67 & \cellcolor{impgreen3} 29.05 & \cellcolor{impgreen3} 56.01 & \cellcolor{impgreen3} 83.41 & \cellcolor{impgreen3} 3.31 & \cellcolor{impgreen3} 16.74 & \cellcolor{impgreen3} 89.4 & 0.00 & 62.25 & \cellcolor{impgreen2} 22.61 & \cellcolor{impgreen1} 85 & \cellcolor{impgreen1} 2.43 \\
        & \quad + PACR
        & \cellcolor{impgreen2} 72.64 & \cellcolor{impgreen3} \textbf{44.4} & \cellcolor{impgreen1} 146.55 & 5.73 & 33.33 & \cellcolor{impgreen3} \textbf{50.00} & \cellcolor{impgreen3} \textbf{42.86} & \cellcolor{impgreen3} \textbf{100.00} & 16.67 & \cellcolor{impgreen3} \textbf{48.57} & \cellcolor{impgreen3} \textbf{25.09} & \cellcolor{impgreen3} \textbf{51.19} & \cellcolor{impgreen3} \textbf{1.71} & \cellcolor{impgreen3} \textbf{7.63} & \cellcolor{impgreen3} \textbf{55.3} & 0.63 & 63.78 & \cellcolor{impgreen2} 19.71 & \cellcolor{impgreen1} 83 & \cellcolor{impgreen1} 2.35 \\
        \addlinespace[2.5pt]

        & Performance
        & \cellcolor{impgreen1} 65.77 & \cellcolor{impgreen2} 27.8 & \cellcolor{impgreen1} 129.82 & 24.07 & 33.33 & \cellcolor{impgreen3} 16.67 & 42.86 & \cellcolor{impgreen3} 0.00 & \cellcolor{impgreen3} 0.00 & \cellcolor{impgreen3} 18.57 & \cellcolor{impgreen3} 47.60 & \cellcolor{impgreen3} 69.79 & \cellcolor{impgreen3} 3.86 & \cellcolor{impgreen3} 13.46 & \cellcolor{impgreen3} 75.5 & \cellcolor{impgreen3} 0.19 & 60.85 & \cellcolor{impgreen1} 21.92 & \cellcolor{impgreen1} 89 & 2.37 \\
        & \quad + PACR
        & \cellcolor{impgreen1} 66.82 & \cellcolor{impgreen2} 33.3 & \cellcolor{impgreen1} 140.10 & 10.72 & 33.33 & \cellcolor{impgreen3} \textbf{33.33} & 28.57 & \cellcolor{impgreen3} \textbf{100.00} & \cellcolor{impgreen3} \textbf{50.00} & \cellcolor{impgreen3} \textbf{49.05} & \cellcolor{impgreen3} \textbf{17.15} & \cellcolor{impgreen3} \textbf{28.50} & \cellcolor{impgreen3} \textbf{1.27} & \cellcolor{impgreen3} \textbf{4.41} & \cellcolor{impgreen3} \textbf{32.1} & \cellcolor{impgreen3} \textbf{0.09} & 63.92 & \cellcolor{impgreen1} 21.35 & \cellcolor{impgreen1} 84 & 2.44 \\
        \addlinespace[2.5pt]

        & Van
        & \cellcolor{impgreen1} 38.22 & \cellcolor{impgreen3} 11.1 & \cellcolor{impgreen2} 96.50 & 53.81 & 0.00 & \cellcolor{impgreen3} 16.67 & 14.29 & 0.00 & \cellcolor{impgreen3} 0.00 & \cellcolor{impgreen3} 6.19 & \cellcolor{impgreen3} 77.88 & \cellcolor{impgreen2} 97.21 & \cellcolor{impgreen3} 9.53 & \cellcolor{impgreen3} 39.17 & \cellcolor{impgreen2} 99.0 & 0.00 & 52.39 & \cellcolor{impgreen3} 42.64 & \cellcolor{impgreen1} 95 & \cellcolor{impgreen1} 2.18 \\
        & \quad + PACR
        & \cellcolor{impgreen1} 41.18 & \cellcolor{impgreen3} \textbf{16.7} & \cellcolor{impgreen2} 117.29 & 24.80 & 0.00 & \cellcolor{impgreen3} \textbf{33.33} & 14.29 & 0.00 & \cellcolor{impgreen3} \textbf{16.67} & \cellcolor{impgreen3} \textbf{12.86} & \cellcolor{impgreen3} \textbf{38.93} & \cellcolor{impgreen2} 78.13 & \cellcolor{impgreen3} \textbf{6.36} & \cellcolor{impgreen3} \textbf{24.13} & \cellcolor{impgreen2} 81.1 & 0.00 & 65.09 & \cellcolor{impgreen3} \textbf{24.83} & \cellcolor{impgreen1} 89 & \cellcolor{impgreen1} 2.07 \\
        \midrule

        \multicolumn{22}{l}{\footnotesize\emph{Moderate Rain}} \\

        & Micro
        & 68.30 & \cellcolor{impgreen1} 28.6 & 145.86 & \cellcolor{impgreen3} 8.64 & 33.33 & \cellcolor{impgreen3} 16.67 & \cellcolor{impgreen3} 25.00 & 50.00 & \cellcolor{impgreen2} 44.44 & \cellcolor{impgreen2} 33.89 & \cellcolor{impgreen3} 64.52 & \cellcolor{impgreen2} 93.60 & \cellcolor{impgreen3} 4.45 & \cellcolor{impgreen3} 25.15 & \cellcolor{impgreen2} 96.4 & 0.28 & 79.02 & 9.38 & 88 & \cellcolor{impgreen1} 2.11 \\
        & \quad + PACR
        & 67.21 & \cellcolor{impgreen1} 31.4 & 131.21 & \cellcolor{impgreen3} \textbf{23.96} & 33.33 & \cellcolor{impgreen3} \textbf{25.00} & \cellcolor{impgreen3} \textbf{37.50} & 50.00 & \cellcolor{impgreen2} 50.00 & \cellcolor{impgreen2} 39.17 & \cellcolor{impgreen3} \textbf{30.71} & \cellcolor{impgreen2} 72.22 & \cellcolor{impgreen3} \textbf{1.51} & \cellcolor{impgreen3} \textbf{10.77} & \cellcolor{impgreen2} 74.6 & 0.53 & 80.99 & 9.52 & 90 & \cellcolor{impgreen1} 2.08 \\
        \addlinespace[2.5pt]

        & Passenger
        & 66.20 & 28.6 & \cellcolor{impgreen2} 153.63 & 20.34 & 11.11 & \cellcolor{impgreen3} 25.00 & 37.50 & 50.00 & \cellcolor{impgreen2} 38.89 & 32.50 & \cellcolor{impgreen3} 60.63 & \cellcolor{impgreen3} 84.01 & \cellcolor{impgreen3} 4.18 & \cellcolor{impgreen3} 19.54 & \cellcolor{impgreen3} 90.2 & 0.10 & 61.68 & \cellcolor{impgreen2} 23.65 & 85 & \cellcolor{impgreen1} 2.43 \\
        & \quad + PACR
        & 62.71 & 20.0 & \cellcolor{impgreen2} 170.73 & 15.98 & 11.11 & \cellcolor{impgreen3} \textbf{41.67} & 12.50 & 0.00 & \cellcolor{impgreen2} 44.44 & 21.94 & \cellcolor{impgreen3} \textbf{28.49} & \cellcolor{impgreen3} \textbf{53.86} & \cellcolor{impgreen3} \textbf{1.93} & \cellcolor{impgreen3} \textbf{9.71} & \cellcolor{impgreen3} \textbf{58.8} & 0.46 & 64.41 & \cellcolor{impgreen2} 21.12 & 85 & \cellcolor{impgreen1} 2.30 \\
        \addlinespace[2.5pt]

        & Performance
        & 64.86 & 22.9 & \cellcolor{impgreen1} 159.92 & 20.44 & \cellcolor{impgreen3} 11.11 & \cellcolor{impgreen3} 16.67 & 37.50 & 50.00 & 38.89 & 30.83 & \cellcolor{impgreen3} 54.98 & \cellcolor{impgreen3} 70.29 & \cellcolor{impgreen3} 3.30 & \cellcolor{impgreen3} 13.13 & \cellcolor{impgreen3} 78.7 & 0.09 & 61.09 & \cellcolor{impgreen1} 23.31 & 84 & \cellcolor{impgreen1} 2.42 \\
        & \quad + PACR
        & 61.54 & 22.9 & \cellcolor{impgreen1} 167.59 & 18.59 & \cellcolor{impgreen3} \textbf{33.33} & \cellcolor{impgreen3} \textbf{25.00} & 12.50 & 0.00 & 33.33 & 20.83 & \cellcolor{impgreen3} \textbf{23.91} & \cellcolor{impgreen3} \textbf{30.25} & \cellcolor{impgreen3} \textbf{1.48} & \cellcolor{impgreen3} \textbf{5.23} & \cellcolor{impgreen3} \textbf{37.9} & 0.43 & 63.82 & \cellcolor{impgreen1} 21.99 & 85 & \cellcolor{impgreen1} 2.33 \\
        \addlinespace[2.5pt]

        & Van
        & 43.98 & 8.6 & \cellcolor{impgreen2} 125.56 & 48.55 & \cellcolor{impgreen3} 0.00 & 16.67 & 12.50 & 0.00 & \cellcolor{impgreen2} 33.33 & 12.50 & \cellcolor{impgreen3} 78.51 & \cellcolor{impgreen2} 97.12 & \cellcolor{impgreen3} 10.45 & \cellcolor{impgreen3} 41.70 & \cellcolor{impgreen2} 98.8 & \cellcolor{impgreen2} 0.11 & 62.23 & \cellcolor{impgreen2} 31.15 & \cellcolor{impgreen1} 93 & \cellcolor{impgreen1} 2.20 \\
        & \quad + PACR
        & 39.97 & 8.6 & \cellcolor{impgreen2} 147.28 & 27.49 & \cellcolor{impgreen3} \textbf{11.11} & 8.33 & 0.00 & 0.00 & \cellcolor{impgreen2} 38.89 & 11.67 & \cellcolor{impgreen3} \textbf{39.80} & \cellcolor{impgreen2} 75.95 & \cellcolor{impgreen3} \textbf{5.79} & \cellcolor{impgreen3} \textbf{22.39} & \cellcolor{impgreen2} 79.9 & \cellcolor{impgreen2} 0.08 & 64.07 & \cellcolor{impgreen2} 23.26 & \cellcolor{impgreen1} 86 & \cellcolor{impgreen1} 2.09 \\
        \midrule

        \multicolumn{22}{l}{\footnotesize\emph{Heavy Rain}} \\

        & Micro
        & \cellcolor{impgreen1} 64.23 & \cellcolor{impgreen1} 38.9 & \cellcolor{impgreen1} 126.92 & \cellcolor{impgreen3} 15.75 & \cellcolor{impgreen2} 40.00 & 41.18 & 31.25 & 50.00 & 54.55 & 43.39 & \cellcolor{impgreen3} 69.82 & \cellcolor{impgreen2} 92.06 & \cellcolor{impgreen3} 3.37 & \cellcolor{impgreen3} 23.20 & \cellcolor{impgreen2} 95.4 & 0.28 & 77.24 & \cellcolor{impgreen1} 10.58 & 88 & \cellcolor{impgreen1} 2.17 \\
        & \quad + PACR
        & \cellcolor{impgreen1} 67.71 & \cellcolor{impgreen1} 40.7 & \cellcolor{impgreen1} 129.66 & \cellcolor{impgreen3} \textbf{22.47} & \cellcolor{impgreen2} 50.00 & 35.29 & 25.00 & 50.00 & 54.55 & 42.97 & \cellcolor{impgreen3} \textbf{39.98} & \cellcolor{impgreen2} 73.15 & \cellcolor{impgreen3} \textbf{1.61} & \cellcolor{impgreen3} \textbf{11.91} & \cellcolor{impgreen2} 77.2 & 0.88 & 81.14 & \cellcolor{impgreen1} 9.91 & 90 & \cellcolor{impgreen1} 1.97 \\
        \addlinespace[2.5pt]

        & Passenger
        & 63.88 & \cellcolor{impgreen1} 25.9 & \cellcolor{impgreen1} 142.32 & 20.42 & 30.00 & \cellcolor{impgreen3} 5.88 & 31.25 & 50.00 & \cellcolor{impgreen3} 45.45 & \cellcolor{impgreen1} 32.52 & \cellcolor{impgreen3} 68.12 & \cellcolor{impgreen3} 83.60 & \cellcolor{impgreen3} 4.37 & \cellcolor{impgreen3} 18.64 & \cellcolor{impgreen3} 91.6 & 0.10 & \cellcolor{impgreen1} 65.19 & 20.00 & \cellcolor{impgreen1} 85 & \cellcolor{impgreen1} 2.36 \\
        & \quad + PACR
        & 57.33 & \cellcolor{impgreen1} 27.8 & \cellcolor{impgreen1} 150.05 & 19.80 & 20.00 & \cellcolor{impgreen3} \textbf{29.41} & 25.00 & 25.00 & \cellcolor{impgreen3} \textbf{63.64} & \cellcolor{impgreen1} 32.61 & \cellcolor{impgreen3} \textbf{35.51} & \cellcolor{impgreen3} \textbf{50.43} & \cellcolor{impgreen3} \textbf{1.60} & \cellcolor{impgreen3} \textbf{7.41} & \cellcolor{impgreen3} \textbf{59.8} & 0.32 & \cellcolor{impgreen1} 62.83 & 21.92 & \cellcolor{impgreen1} 84 & \cellcolor{impgreen1} 2.32 \\
        \addlinespace[2.5pt]

        & Performance
        & 59.76 & \cellcolor{impgreen2} 24.1 & 148.66 & 23.62 & 20.00 & \cellcolor{impgreen3} 17.65 & \cellcolor{impgreen2} 25.00 & 50.00 & \cellcolor{impgreen1} 54.55 & 33.44 & \cellcolor{impgreen3} 69.13 & \cellcolor{impgreen3} 68.20 & \cellcolor{impgreen3} 2.57 & \cellcolor{impgreen3} 10.91 & \cellcolor{impgreen3} 84.2 & 0.18 & 62.24 & 20.69 & 83 & \cellcolor{impgreen1} 2.43 \\
        & \quad + PACR
        & 55.57 & \cellcolor{impgreen2} 27.8 & 144.71 & 22.39 & 0.00 & \cellcolor{impgreen3} \textbf{41.18} & \cellcolor{impgreen2} 31.25 & 25.00 & \cellcolor{impgreen1} 59.09 & 31.30 & \cellcolor{impgreen3} \textbf{37.61} & \cellcolor{impgreen3} \textbf{27.80} & \cellcolor{impgreen3} \textbf{1.30} & \cellcolor{impgreen3} \textbf{4.44} & \cellcolor{impgreen3} \textbf{46.1} & 0.54 & 64.29 & 21.13 & 84 & \cellcolor{impgreen1} 2.36 \\
        \addlinespace[2.5pt]

        & Van
        & \cellcolor{impgreen2} 35.27 & \cellcolor{impgreen3} 7.4 & \cellcolor{impgreen2} 120.37 & 56.12 & 0.00 & \cellcolor{impgreen3} 0.00 & \cellcolor{impgreen3} 0.00 & \cellcolor{impgreen3} 0.00 & \cellcolor{impgreen3} 40.91 & \cellcolor{impgreen3} 8.18 & \cellcolor{impgreen3} 85.14 & \cellcolor{impgreen2} 97.07 & \cellcolor{impgreen2} 9.55 & \cellcolor{impgreen3} 40.63 & \cellcolor{impgreen2} 99.0 & 0.00 & 60.38 & \cellcolor{impgreen2} 33.25 & \cellcolor{impgreen1} 94 & \cellcolor{impgreen1} 2.06 \\
        & \quad + PACR
        & \cellcolor{impgreen2} 41.38 & \cellcolor{impgreen3} \textbf{16.7} & \cellcolor{impgreen2} 134.73 & 34.10 & 0.00 & \cellcolor{impgreen3} \textbf{17.65} & \cellcolor{impgreen3} \textbf{12.50} & \cellcolor{impgreen3} \textbf{25.00} & \cellcolor{impgreen3} \textbf{59.09} & \cellcolor{impgreen3} \textbf{22.85} & \cellcolor{impgreen3} \textbf{52.99} & \cellcolor{impgreen2} 77.40 & \cellcolor{impgreen2} 7.07 & \cellcolor{impgreen3} \textbf{25.17} & \cellcolor{impgreen2} 82.9 & 0.07 & 65.50 & \cellcolor{impgreen2} 23.54 & \cellcolor{impgreen1} 86 & \cellcolor{impgreen1} 2.02 \\
        \bottomrule
    \end{tabular}
    }
    \vspace{\tabbottomgap}
\end{table*}

\subsubsection{Cross-Vehicle Evaluation}
\label{sec:supp_b2d_cross_vehicle_results}

\cref{tab:official_full_metrics} expands the cross-vehicle evaluation in \cref{tab:cross_configuration_results} by reporting the complete set of official closed-loop metrics, including Driving Score (DS), Success Rate (SR), Efficiency (Eff., a speed score relative to surrounding traffic that can exceed 100), and Comfort (Cmf., a score in [0, 100]), alongside five Multi-Ability scenario metrics (scores in [0, 100]): Overtaking (Ovt.), Merging (Mrg.), Emergency Braking (EB), Give Way (GW), Traffic Signs (TS), and their average (Mean) \cite{bench2drive__jia2024bench2drive}. For our physics-aware metrics, in addition to the overall Physical Violation Rate (PVR), Controller Saturation Rate (CSR), and Plan Tracking Residual (PTR), we decompose PVR into per-channel violation rates across acceleration ($\mathrm{VR}_a$), jerk ($\mathrm{VR}_j$), steering angle ($\mathrm{VR}_\delta$), and steering rate ($\mathrm{VR}_{\dot\delta}$), and decompose CSR into per-channel saturation rates across the steering (Str.), throttle (Thr.), and brake (Brk.) actuators.

\textbf{Role of PACR and execution-driven performance gains.}
When interpreting these fine-grained results, it is essential to note that PACR acts as a physics-aware constraint regularizer: it optimizes only the physical executability of the planner's predicted trajectory by penalizing above-boundary demands ($\rho > 1$, \cref{eq:L_phys}), without altering the model's high-level driving intent or imposing extra smoothing inside the feasible region ($\rho \le 1$). 
Under this mechanism, integrating \texttt{+ PACR} consistently lowers PTR across nearly all platforms, reducing execution drift so that planned trajectories are realized more promptly and accurately by the ego vehicle. This improved trackability directly translates into a widespread increase in driving efficiency (Eff.) across baselines and vehicle platforms (e.g., boosting Eff.\ from $116.62$ to $139.71$ for DiffAD on the constrained \emph{Van}). In turn, more responsive trajectory execution drives consistent improvements in SR and overall gains in DS and Multi-Ability Mean across the vast majority of settings, enabling substantial breakthroughs ($>30\%$ relative gains, highlighted in \textcolor{impgreen3}{\rule[-0.1em]{0.72em}{0.72em}} dark green with the \texttt{+ PACR} value in bold) across diverse interactive scenarios, such as GW and TS for VAD across platforms.

\textbf{Exposing intrinsic model limitations via faithful execution.}
Conversely, because \texttt{+ PACR} reduces execution drift and enables the downstream controller to follow the planner's output more faithfully at higher operating efficiency (Eff.), it also directly exposes imperfections inherent to the base planners. First, when a baseline model produces suboptimal high-level decisions in specific interactive scenarios, more faithful trajectory realization can more directly expose these flawed intents, contributing to localized fluctuations on certain Multi-Ability sub-metrics. Second, because PACR maintains a zero-gradient zone within the feasible boundary ($\rho \le 1$) and the vehicle tracks the planned profile more closely at higher speeds (Eff.), any feasible-range motion variations generated by the base planner are more likely to be reflected in the realized vehicle motion, leading to lower Cmf.\ scores. 

\textbf{Per-channel physics-aware metrics analysis.}
Decomposing the physics-aware metrics further verifies our demand--supply formulation and controller analysis:
(i) Per-channel PVR ($\mathrm{VR}_a, \mathrm{VR}_j, \mathrm{VR}_\delta, \mathrm{VR}_{\dot\delta}$): Across all baseline models, physical violations are predominantly concentrated in the higher-order derivative channels: jerk ($\mathrm{VR}_j$), acceleration ($\mathrm{VR}_a$), and steering rate ($\mathrm{VR}_{\dot\delta}$), whereas static steering-angle violations ($\mathrm{VR}_\delta$) remain relatively low. This confirms that while pure geometric imitation can align discrete waypoint positions, it is highly prone to inducing severe higher-order derivative spikes (such as high-frequency coordinate jitter or abrupt curvature transitions). Integrating \texttt{+ PACR} systematically suppresses these dominant channels across platforms (achieving $>30\%$ relative reductions in the majority of settings, such as cutting $\mathrm{VR}_a$, $\mathrm{VR}_j$, and $\mathrm{VR}_{\dot\delta}$ by more than half for VAD and DiffAD), which directly drives the substantial reductions in overall PVR.
(ii) Per-channel CSR (Str., Thr., Brk.): The actuator breakdown directly corroborates our analysis of the default PID controller in \cref{sec:supp_pid_controller}. Specifically, the persistently high overall CSR ($58\%\text{--}94\%$) is almost entirely dominated by throttle saturation (Thr., reaching $51\%\text{--}84\%$), while steering saturation (Str.) remains below $1\%$. As formulated in \cref{eq:supp_pid_law}, this behavior is dictated by the heuristic PID structure, where the high proportional longitudinal gain ($K_P^{\mathrm{lon}} = 5.0$) saturates the throttle cap whenever the speed error reaches $0.15\,\mathrm{m/s}$, and the binary braking law ($u_{\mathrm{brk}} \in \{0, 1.0\}$) forces full brake saturation whenever braking is triggered. While this native PID clipping keeps nominal Thr.\ and Brk.\ saturation high across all models, \texttt{+ PACR} still substantially relieves braking saturation in severely over-demanding cases (e.g., reducing Brk.\ on the \emph{Van} from $34.69\%$ to $22.93\%$ for DiffAD and from $4.01\%$ to $2.44\%$ for DT$^\dagger$), contributing to lower overall CSR and tighter tracking consistency (PTR).

\begin{table*}[t]
    \centering
    \caption{Full results on NAVSIM-v2 \textit{navhard-two-stage}.
    Shaded cells mark the relative improvement of \texttt{+ PACR} over each baseline. Color coding follows \cref{tab:official_full_metrics}.
    }
    \label{tab:navsim_full_metrics}
    \vspace{\tabcapgap}
    \small
    \setlength{\tabcolsep}{3pt}
    \resizebox{\textwidth}{!}{
    \begin{tabular}{lccccccccc|ccccccccc|c|ccccc|c}
        \toprule
        Model
        & \multicolumn{9}{c}{Stage One}
        & \multicolumn{9}{c}{Stage Two}
        & 
        & \multicolumn{6}{c}{Physics-Aware Metrics $\downarrow$} \\
        \cmidrule(lr){2-10} \cmidrule(lr){11-19} \cmidrule(lr){21-26}
        & NC $\uparrow$ & DAC $\uparrow$ & DDC $\uparrow$ & TLC $\uparrow$ & EP $\uparrow$ & TTC $\uparrow$ & LK $\uparrow$ & HC $\uparrow$ & EC $\uparrow$
        & NC $\uparrow$ & DAC $\uparrow$ & DDC $\uparrow$ & TLC $\uparrow$ & EP $\uparrow$ & TTC $\uparrow$ & LK $\uparrow$ & HC $\uparrow$ & EC $\uparrow$
        & EPDMS $\uparrow$
        & VR$_a$ $\downarrow$ & VR$_j$ $\downarrow$ & VR$_\delta$ $\downarrow$ & VR$_{\dot\delta}$ $\downarrow$ & PVR $\downarrow$ & PTR $\downarrow$ \\
        \midrule

        MeanFuser \cite{meanfuser__wang2026meanfuser}
        & \cellcolor{impgreen1} 96.78 & \cellcolor{impgreen1} 92.44 & \cellcolor{impgreen1} 99.78 & 99.33 & \cellcolor{impgreen1} 84.19 & \cellcolor{impgreen1} 95.78 & 97.78 & 97.56 & 80.00 & \cellcolor{impgreen1} 85.62 & \cellcolor{impgreen1} 80.51 & 88.03 & \cellcolor{impgreen1} 98.27 & \cellcolor{impgreen1} 86.81 & \cellcolor{impgreen1} 81.39 & \cellcolor{impgreen1} 52.35 & 95.80 & \cellcolor{impgreen1} 69.26 & \cellcolor{impgreen1} 39.79 & \cellcolor{impgreen2} 19.1 & \cellcolor{impgreen1} 11.2 & \cellcolor{impgreen2} 12.8 & \cellcolor{impgreen3} 7.4 & \cellcolor{impgreen2} 23.9 & \cellcolor{impgreen2} 0.18 \\
        \quad + PACR
        & \cellcolor{impgreen1} 97.33 & \cellcolor{impgreen1} 93.11 & \cellcolor{impgreen1} 99.89 & 99.33 & \cellcolor{impgreen1} 84.28 & \cellcolor{impgreen1} 96.44 & 97.56 & 97.56 & 78.22 & \cellcolor{impgreen1} 86.48 & \cellcolor{impgreen1} 82.15 & 88.02 & \cellcolor{impgreen1} 98.35 & \cellcolor{impgreen1} 87.20 & \cellcolor{impgreen1} 83.30 & \cellcolor{impgreen1} 55.96 & 95.02 & \cellcolor{impgreen1} 71.51 & \cellcolor{impgreen1} 41.26 & \cellcolor{impgreen2} 15.1 & \cellcolor{impgreen1} 10.1 & \cellcolor{impgreen2} 9.6 & \cellcolor{impgreen3} \textbf{4.2} & \cellcolor{impgreen2} 18.1 & \cellcolor{impgreen2} 0.15 \\
        \midrule

        DrivoR \cite{drivoR__kirby2026driving}
        & 97.78 & \cellcolor{impgreen1} 97.56 & \cellcolor{impgreen1} 96.56 & 99.56 & 86.91 & 97.78 & \cellcolor{impgreen1} 94.44 & \cellcolor{impgreen1} 96.44 & \cellcolor{impgreen1} 64.89 & 90.95 & \cellcolor{impgreen1} 86.71 & \cellcolor{impgreen1} 90.06 & 99.08 & 88.39 & \cellcolor{impgreen1} 87.18 & \cellcolor{impgreen1} 55.04 & \cellcolor{impgreen1} 94.76 & 37.26 & \cellcolor{impgreen1} 46.91 & \cellcolor{impgreen2} 32.0 & \cellcolor{impgreen2} 25.2 & \cellcolor{impgreen2} 26.3 & \cellcolor{impgreen2} 23.5 & \cellcolor{impgreen2} 43.9 & \cellcolor{impgreen2} 0.23 \\
        \quad + PACR
        & 97.56 & \cellcolor{impgreen1} 97.78 & \cellcolor{impgreen1} 97.67 & 99.56 & 86.61 & 97.11 & \cellcolor{impgreen1} 94.67 & \cellcolor{impgreen1} 96.67 & \cellcolor{impgreen1} 69.33 & 90.78 & \cellcolor{impgreen1} 88.97 & \cellcolor{impgreen1} 90.33 & 98.68 & 87.12 & \cellcolor{impgreen1} 88.46 & \cellcolor{impgreen1} 57.06 & \cellcolor{impgreen1} 95.72 & 37.24 & \cellcolor{impgreen1} 49.30 & \cellcolor{impgreen2} 23.6 & \cellcolor{impgreen2} 21.5 & \cellcolor{impgreen2} 21.5 & \cellcolor{impgreen2} 19.0 & \cellcolor{impgreen2} 35.3 & \cellcolor{impgreen2} 0.18 \\
        \bottomrule
    \end{tabular}
    }
    \vspace{\tabbottomgap}
\end{table*}

\subsubsection{Results across Road-Friction}
\label{sec:supp_b2d_road_friction_results}

\cref{tab:weather_full_metrics} expands the road-friction evaluation of DiffAD~\cite{diffad__wang2025diffad} in \cref{tab:road_friction_results} across all closed-loop, multi-ability, and per-channel physics-aware metrics, exhibiting overall trends consistent with the cross-vehicle evaluation in \cref{sec:supp_b2d_cross_vehicle_results}. 
Specifically, as precipitation intensifies from \emph{Clear} to \emph{Heavy Rain} and contracts the friction-limited acceleration supply boundary (\cref{eq:acceleration_supply}), the baseline planner suffers from a marked surge in acceleration violations ($\mathrm{VR}_a$, e.g., rising from $32.13\%$ to $69.13\%$ on \emph{Performance} and from $51.08\%$ to $68.12\%$ on \emph{Passenger}). 
Across all precipitation levels and vehicle platforms, integrating \texttt{+ PACR} consistently suppresses all four physical violation channels ($\mathrm{VR}_a, \mathrm{VR}_j, \mathrm{VR}_\delta, \mathrm{VR}_{\dot\delta}$ by $>30\%$ in nearly all settings), relieves severe braking saturation on the capability-constrained \emph{Van} (e.g., cutting Brk.\ from $42.64\%$ to $24.83\%$ under \emph{Light / Light-Mod.\ Rain}), and maintains lower tracking residuals (PTR). 
These execution improvements translate into widespread gains in driving efficiency (Eff.), SR, and Multi-Ability metrics across weather conditions (such as boosting Multi-Ability Mean by $>30\%$ on \emph{Van} across almost all rainy splits), while localized fluctuations on small-sample rainy subsets (e.g., \emph{Moderate Rain}) similarly reflect the faithful realization of the base planner's suboptimal high-level decisions at higher operating speeds, as analyzed in \cref{sec:supp_b2d_cross_vehicle_results}.

\subsection{Results on NAVSIM}
\label{sec:supp_navsim_results}

\cref{tab:navsim_full_metrics} expands the NAVSIM-v2 \textit{navhard-two-stage} \cite{navsim__cao2025pseudo} evaluation in \cref{tab:navsim_generalization} by reporting the official sub-metrics across both evaluation stages alongside our per-channel physics-aware metrics. 
Specifically, the official sub-metrics (all in $[0, 100]$) comprise No at-fault Collisions (NC), Drivable Area Compliance (DAC), Driving Direction Compliance (DDC), Traffic Light Compliance (TLC), Ego Progress (EP), Time-to-Collision (TTC), Lane Keeping (LK), History Comfort (HC), and Extended Comfort (EC), which are aggregated into the overall Extended Predictive Driver Model Score (EPDMS). 
For our physics-aware metrics, we report the per-channel violation rates ($\mathrm{VR}_a$, $\mathrm{VR}_j$, $\mathrm{VR}_\delta$, and $\mathrm{VR}_{\dot\delta}$), overall Physical Violation Rate (PVR), and Plan Tracking Residual (PTR), while omitting CSR due to the absence of a bounded low-level actuator loop in pseudo-simulation (\cref{sec:supp_ptr}). Note that due to known numerical sensitivities across NumPy versions in the official NAVSIM evaluation pipeline\footnote{\url{https://github.com/autonomousvision/navsim/issues/136}}, all baseline models and their \texttt{+ PACR} counterparts are reproduced and evaluated locally under an identical software and hardware environment to ensure a strictly fair comparison.

\textbf{Consistent improvements in physical feasibility and tracking consistency.}
Across both the flow-matching planner MeanFuser~\cite{meanfuser__wang2026meanfuser} and the proposal-refinement planner DrivoR~\cite{drivoR__kirby2026driving}, integrating \texttt{+ PACR} yields substantial reductions across all four physical violation channels ($\mathrm{VR}_a$, $\mathrm{VR}_j$, $\mathrm{VR}_\delta$, and $\mathrm{VR}_{\dot\delta}$).
Under NAVSIM's LQR-based kinematic bicycle rollout (\cref{sec:supp_ptr}), suppressing these out-of-bound acceleration, jerk, and steering demands directly mitigates execution drift between the planned poses and the LQR-tracked trajectory. Consequently, PTR is consistently tightened from $0.18\,\mathrm{m}$ to $0.15\,\mathrm{m}$ on MeanFuser and from $0.23\,\mathrm{m}$ to $0.18\,\mathrm{m}$ on DrivoR.

\textbf{Translating physical trackability into driving compliance and EPDMS gains.}
The improved plan--motion consistency (lower PTR) directly benefits downstream driving performance across the two-stage evaluation, boosting the overall EPDMS from $39.79$ to $41.26$ ($+1.47$) for MeanFuser and from $46.91$ to $49.30$ ($+2.39$) for DrivoR. Examining the sub-metrics across the evaluation stages reveals that \texttt{+ PACR} brings the most consistent gains to geometric and safety compliance metrics, particularly Drivable Area Compliance (DAC, up to $+1.64$ for MeanFuser and $+2.26$ for DrivoR), Lane Keeping (LK, up to $+3.61$ for MeanFuser and $+2.02$ for DrivoR), and Time-to-Collision (TTC, up to $+1.91$ for MeanFuser and $+1.28$ for DrivoR). 
By constraining trajectory demands within the physical supply boundary while preserving in-bound maneuverability ($\rho \le 1$), PACR ensures that planned maneuvers are accurately realized during rollout, thereby improving overall driving compliance and safety on real-world scenarios.

\subsection{Ablation Studies}
\label{sec:supp_ablations}

\subsubsection{Downstream Controller Ablation}

As noted in \cref{sec:b2d_results} and analyzed in \cref{sec:supp_pid_controller,sec:supp_b2d_cross_vehicle_results}, the default PID controller in Bench2Drive relies on high-gain proportional throttle and binary braking heuristics (\cref{eq:supp_pid_law}), which frequently trigger actuator clipping even during nominal driving and keep CSR persistently high. To eliminate these heuristic saturation artifacts and fully unlock the execution benefits of physically feasible plans, we replace the downstream PID tracker with a kinematic bicycle model-based LTV-MPC (\cref{sec:supp_mpc_controller}) on top of \texttt{+ PACR}.

As shown in \cref{tab:controller_mpc_ablation}, coupling \texttt{+ PACR} with model-based tracking control (\texttt{+ PACR \& MPC}) yields substantial improvements across the entire planning-to-execution chain:
(i) Substantial relief in controller saturation and tracking drift: Free from bang-bang braking jumps and aggressive proportional throttle clipping, MPC translates PACR's physically feasible trajectories into smooth, bounded actuation commands. Consequently, CSR drops precipitously across all four vehicle platforms: falling from $90\%$ to $64\%$ on \emph{Micro}, from $88\%$ to $55\%$ on the constrained \emph{Van}, from $84\%$ to $42\%$ on \emph{Passenger}, and plunging by over $84\%$ relative (from $84\%$ to $13\%$) on \emph{Performance}. In turn, avoiding frequent actuator saturation allows the vehicle to track the planned trajectory much more faithfully, consistently tightening PTR further across all platforms (e.g., from $2.04\,\mathrm{m}$ to $1.87\,\mathrm{m}$ on \emph{Micro} and from $2.09\,\mathrm{m}$ to $1.91\,\mathrm{m}$ on \emph{Van}).
(ii) Synergistic gains in closed-loop driving: The tightened plan--motion consistency directly translates into superior task-level driving performance, further elevating closed-loop scores beyond \texttt{+ PACR} alone: boosting DS to $72.75$ on \emph{Micro}, $65.64$ on \emph{Performance}, and $44.37$ on \emph{Van}, while raising SR to $32.3\%$ on \emph{Passenger}, $30.0\%$ on \emph{Performance}, and $16.8\%$ on \emph{Van}. These results confirm that upstream physics-aware constraint regularization and downstream model-based control are mutually reinforcing: PACR supplies feasible reference trajectories within vehicle capability limits, while MPC fully realizes their tracking potential in closed-loop execution.

\begin{table}[t]
    \centering
    \caption{
    Controller ablation on DiffAD \cite{diffad__wang2025diffad}: the PID tracker is replaced with an MPC controller under \texttt{+ PACR}. Changes are computed with respect to the \emph{DiffAD} baseline (PID): \textcolor{impgreen1}{\rule[-0.1em]{0.72em}{0.72em}} light green: $<10\%$; \textcolor{impgreen2}{\rule[-0.1em]{0.72em}{0.72em}} medium green: $10\%$--$30\%$; \textcolor{impgreen3}{\rule[-0.1em]{0.72em}{0.72em}} dark green: $>30\%$ with the value in bold. 
    }
    \label{tab:controller_mpc_ablation}
    \vspace{\tabcapgap}
    \small
    \setlength{\tabcolsep}{4pt}
    \resizebox{\linewidth}{!}{
        \begin{tabular}{llcc|ccc}
        \toprule
        Vehicle & Objective
        & DS $\uparrow$
        & SR $\uparrow$
        & PVR $\downarrow$
        & CSR $\downarrow$
        & PTR $\downarrow$ \\
        \midrule

        \multirow{3}{*}{Micro}
        & DiffAD
        & 68.09 & 38.6 & 95.3 & 89 & 2.18 \\
        & \quad + PACR
        & \cellcolor{impgreen1} 70.36 & \cellcolor{impgreen1} 42.3 & \cellcolor{impgreen2} 75.6 & 90 & \cellcolor{impgreen1} 2.04 \\
        & \quad + PACR \& MPC
        & \cellcolor{impgreen1} 72.75 & \cellcolor{impgreen1} 42.3 & \cellcolor{impgreen2} 73.8 & \cellcolor{impgreen2} 64 & \cellcolor{impgreen2} 1.87 \\
        \midrule

        \multirow{3}{*}{Passenger}
        & DiffAD
        & 64.08 & 29.5 & 90.0 & 85 & 2.45 \\
        & \quad + PACR
        & \cellcolor{impgreen1} 64.99 & \cellcolor{impgreen1} 31.4 & \cellcolor{impgreen3} \textbf{58.0} & \cellcolor{impgreen1} 84 & \cellcolor{impgreen1} 2.35 \\
        & \quad + PACR \& MPC
        & \cellcolor{impgreen1} 64.32 & \cellcolor{impgreen1} 32.3 & \cellcolor{impgreen3} \textbf{58.8} & \cellcolor{impgreen3} \textbf{42} & \cellcolor{impgreen1} 2.23 \\
        \midrule

        \multirow{3}{*}{Performance}
        & DiffAD
        & 61.72 & 25.0 & 75.5 & 84 & 2.45 \\
        & \quad + PACR
        & \cellcolor{impgreen1} 62.25 & \cellcolor{impgreen2} 29.5 & \cellcolor{impgreen3} \textbf{36.0} & 84 & \cellcolor{impgreen1} 2.38 \\
        & \quad + PACR \& MPC
        & \cellcolor{impgreen1} 65.64 & \cellcolor{impgreen2} 30.0 & \cellcolor{impgreen3} \textbf{34.7} & \cellcolor{impgreen3} \textbf{13} & \cellcolor{impgreen1} 2.31 \\
        \midrule

        \multirow{3}{*}{Van}
        & DiffAD
        & 38.11 & 8.2 & 98.8 & 94 & 2.18 \\
        & \quad + PACR
        & \cellcolor{impgreen2} 43.33 & \cellcolor{impgreen3} \textbf{16.4} & \cellcolor{impgreen2} 81.6 & \cellcolor{impgreen1} 88 & \cellcolor{impgreen1} 2.09 \\
        & \quad + PACR \& MPC
        & \cellcolor{impgreen2} 44.37 & \cellcolor{impgreen3} \textbf{16.8} & \cellcolor{impgreen2} 82.7 & \cellcolor{impgreen3} \textbf{55} & \cellcolor{impgreen2} 1.91 \\
        \bottomrule
    \end{tabular}
    }
    \vspace{\tabbottomgap}
\end{table}

\subsubsection{Training Anchor Selection}
\label{sec:supp_anchor_ablation}

\begin{table}[t]
    \centering
    \caption{Training-anchor ablation on DiffAD \cite{diffad__wang2025diffad}: the PACR anchor configuration $c_\star$ is moved from the natural \textit{(Passenger, Clear)} anchor, aligned with the Bench2Drive collection setting \cite{bench2drive__jia2024bench2drive}, to \textit{(Van, Clear)} and \textit{(Passenger, Heavy Rain)}. The best result is shown in \textbf{bold} and the second best is \underline{underlined}.}
    \label{tab:training_anchor_ablation_best}
    \vspace{\tabcapgap}
    \small
    \setlength{\tabcolsep}{4pt}
    \resizebox{\linewidth}{!}{
    \begin{tabular}{llcc|ccc}
        \toprule
        Vehicle & Objective
        & DS $\uparrow$
        & SR $\uparrow$
        & PVR $\downarrow$
        & CSR $\downarrow$
        & PTR $\downarrow$ \\
        \midrule

        \multirow{4}{*}{Micro}
        & DiffAD
        & 68.09 & 38.6 & 95.3 & \textbf{89} & 2.18 \\
        & + PACR ($c_\star$: Pass., Clear)
        & \textbf{70.36} & \textbf{42.3} & 75.6 & \underline{90} & \underline{2.04} \\
        & + PACR ($c_\star$: Van, Clear)
        & 68.95 & 36.4 & \textbf{51.0} & \underline{90} & \textbf{1.90} \\
        & + PACR ($c_\star$: Pass., Heavy Rain)
        & \underline{69.60} & \underline{40.9} & \underline{67.2} & 91 & 2.15 \\
        \midrule

        \multirow{4}{*}{Passenger}
        & DiffAD
        & \underline{64.08} & 29.5 & 90.0 & \underline{85} & 2.45 \\
        & + PACR ($c_\star$: Pass., Clear)
        & \textbf{64.99} & \textbf{31.4} & 58.0 & \textbf{84} & \underline{2.35} \\
        & + PACR ($c_\star$: Van, Clear)
        & 61.28 & 30.5 & \textbf{37.3} & \textbf{84} & \textbf{2.21} \\
        & + PACR ($c_\star$: Pass., Heavy Rain)
        & 61.96 & \underline{30.9} & \underline{49.4} & \underline{85} & 2.40 \\
        \midrule

        \multirow{4}{*}{Performance}
        & DiffAD
        & 61.72 & 25.0 & 75.5 & \underline{84} & 2.45 \\
        & + PACR ($c_\star$: Pass., Clear)
        & \underline{62.25} & \underline{29.5} & 36.0 & \underline{84} & \underline{2.38} \\
        & + PACR ($c_\star$: Van, Clear)
        & 60.09 & 27.3 & \textbf{22.7} & \underline{84} & \textbf{2.32} \\
        & + PACR ($c_\star$: Pass., Heavy Rain)
        & \textbf{65.15} & \textbf{30.5} & \underline{29.6} & \textbf{83} & 2.43 \\
        \midrule

        \multirow{4}{*}{Van}
        & DiffAD
        & 38.11 & 8.2 & 98.8 & 94 & 2.18 \\
        & + PACR ($c_\star$: Pass., Clear)
        & \underline{43.33} & \underline{16.4} & 81.6 & \textbf{88} & \underline{2.09} \\
        & + PACR ($c_\star$: Van, Clear)
        & \textbf{49.02} & \textbf{20.0} & \textbf{65.3} & \textbf{88} & \textbf{1.88} \\
        & + PACR ($c_\star$: Pass., Heavy Rain)
        & 42.98 & \underline{16.4} & \underline{79.3} & \underline{89} & 2.15 \\
        \bottomrule
    \end{tabular}
    }
    \vspace{\tabbottomgap}
\end{table}

\begin{figure*}[t]
    \centering
    \vspace{16pt}
    \includegraphics[width=1\linewidth]{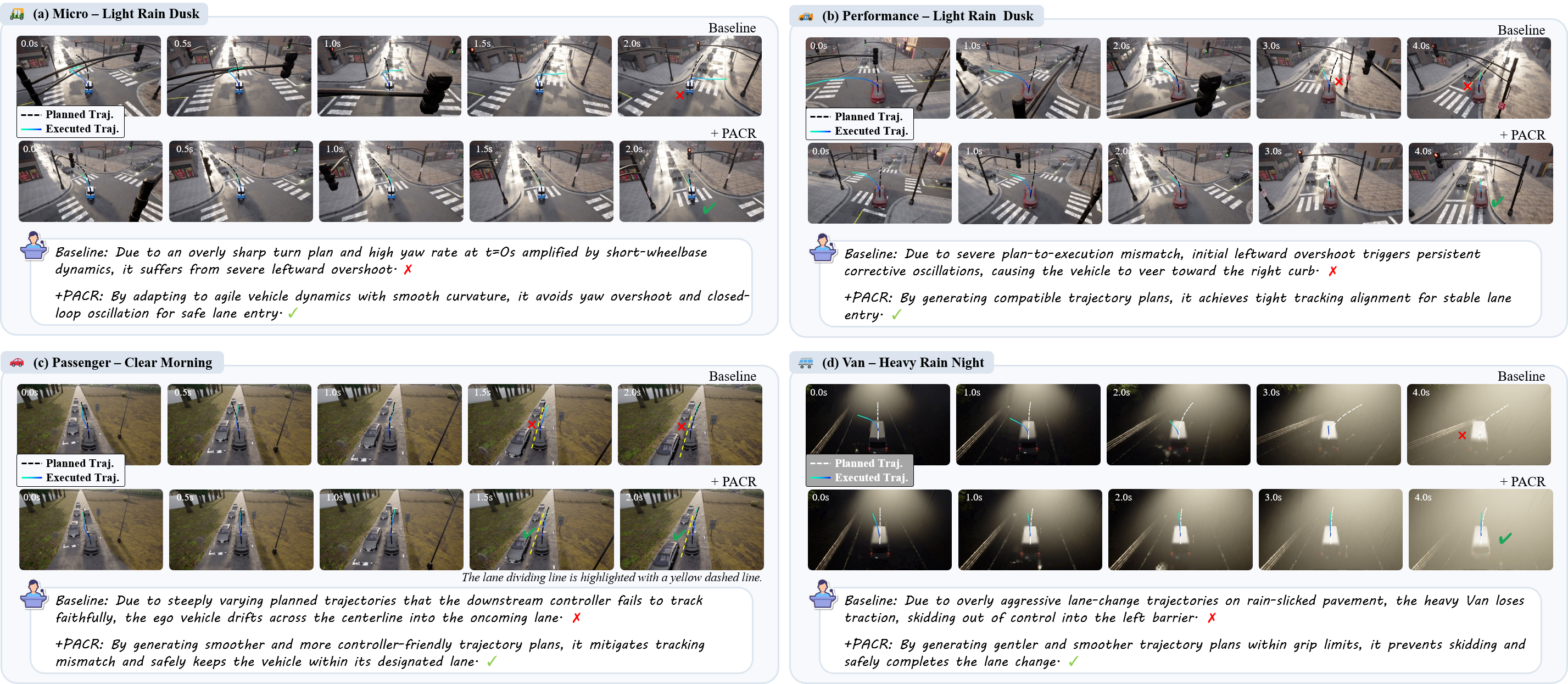}
    \vspace{\figcapgap}
    \caption{
    Qualitative comparison between the baseline planner and \texttt{+ PACR} on Bench2Drive-PACR across all four vehicle platforms (\emph{Micro}, \emph{Passenger}, \emph{Performance}, and \emph{Van}) and diverse weather-coupled friction conditions. 
    In each scenario, black (white for van) dashed curves denote the planner's predicted trajectory (Planned Traj.), and cyan solid curves denote the realized vehicle trajectory (Executed Traj.). 
    By suppressing above-boundary physical violations ($\rho > 1$), \texttt{+ PACR} eliminates severe plan-to-execution mismatch and maintains stable closed-loop tracking across diverse vehicle--road dynamics.
    }
    \label{fig:supp_qualitative}
    \vspace{\figbottomgap}
\end{figure*}

As described in \cref{sec:experimental_setup}, our default training configuration sets the anchor $c_\star$ to $(\textit{Passenger}, \textit{Clear})$ in accordance with the Bench2Drive data-collection setting~\cite{bench2drive__jia2024bench2drive}. To examine how shifting the training anchor affects cross-environment performance, we replace $c_\star$ on DiffAD~\cite{diffad__wang2025diffad} with a platform-constrained anchor $(\textit{Van}, \textit{Clear})$ and a friction-constrained anchor $(\textit{Passenger}, \textit{Heavy Rain})$, and evaluate all variants across the four vehicle platforms in \cref{tab:training_anchor_ablation_best}.

\textbf{Trade-offs of anchor shifting and optimality of data-collection alignment.}
Across all evaluated platforms, switching $c_\star$ to tighter capability boundaries further reduces PVR (with $(\textit{Van}, \textit{Clear})$ achieving the lowest PVR and PTR throughout), confirming that PACR faithfully shapes trajectory demands according to the specified supply limits. 
In closed-loop driving, shifting $c_\star$ benefits specific configurations that favor tighter regularization: for example, $(\textit{Van}, \textit{Clear})$ elevates DS to $49.02$ and SR to $20.0\%$ on the target \emph{Van} platform, while $(\textit{Passenger}, \textit{Heavy Rain})$ achieves $65.15$ DS and $30.5\%$ SR on \emph{Performance} across the weather-diverse evaluation routes. 
However, these localized gains come at the expense of degraded performance on other configurations. Specifically, $(\textit{Van}, \textit{Clear})$ causes DS to drop even below the unregularized DiffAD baseline on \emph{Passenger} ($61.28$ vs.\ $64.08$) and \emph{Performance} ($60.09$ vs.\ $61.72$), alongside a lower SR on \emph{Micro} ($36.4\%$ vs.\ $38.6\%$), while $(\textit{Passenger}, \textit{Heavy Rain})$ similarly degrades DS on \emph{Passenger} ($61.96$ vs.\ $64.08$). Because all expert demonstrations supervised by $\mathcal L_{\mathrm{task}}$ were collected exclusively under $(\textit{Passenger}, \textit{Clear})$, imposing a mismatched, overly restrictive anchor penalizes maneuvers that are physically valid in the training data, inducing optimization conflict between imitation learning and constraint regularization. Consequently, $(\textit{Passenger}, \textit{Clear})$ remains the optimal overall choice: as the anchor aligned with the data-collection setting, it suppresses spurious boundary violations without conflicting with expert demonstrations, making it the only configuration that consistently improves both DS and SR over the baseline across all four platforms ($2$ best and $2$ second-best results).

\textbf{Toward dynamic anchor binding in multi-environment training.}
Beyond single-anchor evaluation, these results clarify the broader training paradigm of PACR. Fixing $c_\star = (\textit{Passenger}, \textit{Clear})$ in the main experiments is a design choice tailored to single-environment datasets to align with data collection and verify zero-shot generalization, rather than an inherent limitation of the formulation. In a heterogeneous multi-vehicle, multi-weather data-collection paradigm, PACR naturally generalizes to sample-wise dynamic conditioning, where each training sample is paired with its true vehicle--road state $c_\star$ recorded at collection time (e.g., binding rainy visual inputs to low-friction road parameters, or platform-specific sensor views to the corresponding vehicle limits). Coupled with matched sensory observations and expert demonstrations, dynamically binding $c_\star$ per sample allows the planner to associate visual cues directly with shifting physical capability boundaries during training. While preserving zero inference overhead without privileged runtime inputs, this enables end-to-end planners to naturally adapt their driving conservatism or agility to the operating environment.

\section{Additional Qualitative Results}
\label{sec:supp_qualitative}

To visually complement the quantitative findings in \cref{sec:experiments}, we present closed-loop trajectory rollouts comparing the baseline planner and its \texttt{+ PACR} counterpart across all four vehicle platforms and varying road-friction regimes on Bench2Drive-PACR. By juxtaposing the predicted reference (\emph{Planned Traj.}) against the realized vehicle motion (\emph{Executed Traj.}), these examples directly illustrate how unregularized geometric plans trigger distinct physical failure modes across environments, and how \texttt{+ PACR} bridges the planning-to-execution gap:

\textbf{Short-wheelbase yaw amplification (\cref{fig:supp_qualitative}(a), \emph{Micro -- Light Rain Dusk}).}
With an ultra-short wheelbase and tight steering-rate ceiling, the \emph{Micro} platform is highly sensitive to curvature spikes. At $t = 0.0\,\mathrm{s}$, the baseline predicts an overly sharp left-turn trajectory, whose excessive curvature and steering-rate demands ($\rho_\delta, \rho_{\dot\delta} > 1$) induce an abrupt yaw rate spike and severe leftward overshoot across $t \in [1.0, 2.0]\,\mathrm{s}$. In contrast, \texttt{+ PACR} regularizes the turn-in curvature within the physical boundary, aligning the planned and executed paths for a stable lane entry.

\textbf{Closed-loop corrective oscillation (\cref{fig:supp_qualitative}(b), \emph{Performance -- Light Rain Dusk}).}
In the same intersection turn on wet pavement, the baseline's aggressive initial turn plan ($t = 0.0\text{--}1.0\,\mathrm{s}$) causes a large divergence between the planned and executed trajectories. Under continuous closed-loop replanning, this initial leftward overshoot triggers over-corrective right-steering commands at $t = 2.0\text{--}3.0\,\mathrm{s}$, eventually driving the vehicle toward the curb at $t = 4.0\,\mathrm{s}$. By generating physically trackable curvature transitions from the outset, \texttt{+ PACR} maintains tight plan--motion consistency throughout the $4.0\,\mathrm{s}$ horizon and prevents closed-loop oscillation.

\textbf{High-order derivative jitter on nominal roads (\cref{fig:supp_qualitative}(c), \emph{Passenger -- Clear Morning}).}
Even under the nominal training configuration, pure geometric imitation is prone to localized higher-order derivative spikes ($\mathrm{VR}_j, \mathrm{VR}_{\dot\delta}$), as analyzed in \cref{sec:supp_b2d_cross_vehicle_results}. Here, the baseline produces steeply varying lateral plans ($t = 0.5\text{--}1.5\,\mathrm{s}$) that exceed the downstream controller's tracking bandwidth, causing the ego vehicle to lag behind the reference and drift across the centerline into the oncoming lane ($t = 1.5\text{--}2.0\,\mathrm{s}$). \texttt{+ PACR} suppresses these spurious jerk and steering-rate demands, yielding a controller-friendly plan that keeps the vehicle safely centered within its designated lane.

\textbf{Traction loss under severe friction limits (\cref{fig:supp_qualitative}(d), \emph{Van -- Heavy Rain Night}).}
Combining the heavy, long-wheelbase \emph{Van} with \emph{Heavy Rain} severely contracts the lateral acceleration supply boundary (\cref{eq:acceleration_supply}). Unaware of the reduced tire--road grip, the baseline commands an abrupt leftward lane change ($t = 0.0\text{--}2.0\,\mathrm{s}$) whose lateral demand far exceeds the friction ellipse ($\rho_a > 1$). Consequently, the vehicle loses traction and skids uncontrollably into the left barrier ($t = 3.0\text{--}4.0\,\mathrm{s}$). Conversely, \texttt{+ PACR} constrains the lateral acceleration and steering profiles into a gentler, prolonged transition, preserving tire grip and safely completing the lane change.

\section{Limitations and Future Works}
\label{sec:supp_limitations}

In this section, we discuss two primary limitations of our current framework and evaluation setup, along with the corresponding directions for future research: transitioning from static single-anchor regularization to dynamic environment-conditioned planning (\cref{sec:supp_lim_conditioning}), and addressing physical surrogate approximations and the sim-to-real gap (\cref{sec:supp_lim_sim2real}).

\subsection{From Static Anchor Regularization to Dynamic Conditioning}
\label{sec:supp_lim_conditioning}

\textbf{Static single-anchor training and environment-agnostic inference.}
Because mainstream end-to-end driving datasets (e.g., Bench2Drive~\cite{bench2drive__jia2024bench2drive}) collect expert demonstrations exclusively under a single nominal setting, PACR employs a fixed training anchor $c_\star$ to avoid optimization conflicts with valid expert maneuvers (\cref{sec:experimental_setup}, \cref{sec:supp_anchor_ablation}). While this training-only design instills a generalizable physical motion prior with zero inference overhead, the resulting planner remains unconditioned on explicit vehicle--road states at runtime. Consequently, when deployed zero-shot onto constrained platforms (e.g., \emph{Van}) or low-friction surfaces (e.g., \emph{Heavy Rain}), the model cannot actively adapt its trajectory profile to the shrinking capability envelope.

\textbf{Multi-environment dynamic binding and embodiment-aware planning.}
Building upon our anchor analysis in \cref{sec:supp_anchor_ablation}, scaling PACR to heterogeneous multi-vehicle, multi-weather datasets naturally enables sample-wise dynamic conditioning during training, allowing planners to implicitly associate visual cues (e.g., wet road reflections or camera mounting geometry) with shifting physical supply limits. Beyond implicit visual adaptation, a promising direction is to explicitly condition the planning head on target vehicle parameters $\boldsymbol\theta_V$, supply bounds $\mathbf B_c$, and online-estimated road friction $\hat\mu(\mathcal R)$ via lightweight physical context tokens. Such embodiment- and friction-conditioned architectures would allow a single unified planner to dynamically modulate its driving agility or conservatism on the fly according to the exact operating envelope.

\subsection{Physical Approximations and the Sim-to-Real Gap}
\label{sec:supp_lim_sim2real}

\textbf{Idealized physical surrogates in analytical modeling and simulation.}
Fundamentally, both PACR's analytical formulation and current benchmark simulators serve as tractable approximations rather than exact replicas of real-world vehicle dynamics. 
On the modeling side, to preserve closed-form differentiability and negligible training overhead (\cref{sec:supp_runtime_overhead}), PACR adopts a planar, quasi-static friction-ellipse and linear understeer formulation. This omits 3D road geometry (e.g., longitudinal grade and lateral banking), transient load transfer, nonlinear tire saturation at large slip angles, spatially localized grip variations (e.g., puddles or $\mu$-split surfaces), and low-level actuator lag; thus, satisfying $\rho(t;c) \le 1$ is a first-order feasibility surrogate rather than an absolute guarantee of real-world trackability. 
On the evaluation side, neither CARLA's rigid-body tire physics nor NAVSIM's non-reactive LQR kinematic bicycle rollout (\cref{sec:supp_ptr}) constitutes a definitive gold standard for real-world closed-loop execution at the handling limits.

\textbf{Higher-fidelity physics integration and real-vehicle validation.}
Future research can narrow this physical reality gap across both modeling and deployment. 
On the modeling front, the demand--supply formulation can be extended to account for 3D terrain geometry (incorporating road pitch and roll into effective acceleration bounds) and augmented with differentiable learned residual dynamics to capture nonlinear tire--road interactions. 
On the evaluation front, moving beyond simulation surrogates to deploy and validate PACR on physical autonomous vehicles, across heterogeneous chassis platforms and low-friction proving grounds, remains an essential next step toward reliable real-world execution.

{\small
\renewcommand{\bibsection}{%
    \section*{\refname}%
    \phantomsection\addcontentsline{toc}{section}{\refname}}%
\bibliographystyle{ieeenat_fullname}
\bibliography{suppl/references}}

\end{document}